\ifdefined\pdftexversion\pdfoutput=1\fi
\documentclass[10pt,twocolumn,letterpaper]{article}
\usepackage[pagenumbers]{paper}
\usepackage{booktabs}
\usepackage{graphicx}
\usepackage{pifont}
\usepackage{colortbl}
\newcommand{\cmark}{\textcolor[HTML]{00876A}{\ding{51}}}
\newcommand{\xmark}{\textcolor[HTML]{C4441C}{\ding{55}}}
\definecolor{linkblue}{rgb}{0.21,0.49,0.74}
\definecolor{oursbg}{RGB}{226,238,250} %
\newcommand{\oursrow}{\rowcolor{oursbg}}
\usepackage[pagebackref,breaklinks,colorlinks,allcolors=linkblue]{hyperref}

\def\buildmode{all} %
\usepackage{atbegshi}
\newif\ifdiscardpages
\makeatletter
\def\avola@modemain{main}\def\avola@modesupp{supp}
\long\def\avola@immwrite#1#2#3{\begingroup#2\let\protect\@unexpandable@protect
  \edef\reserved@a{\immediate\write#1{#3}}\reserved@a\endgroup\if@nobreak\ifvmode\nobreak\fi\fi}
\let\avola@origwrite\protected@write
\newcommand{\startdiscard}{\global\discardpagestrue\global\let\protected@write\avola@immwrite}
\newcommand{\stopdiscard}{\global\discardpagesfalse\global\let\protected@write\avola@origwrite}
\newcommand{\ifmainmode}{\ifx\buildmode\avola@modemain}
\newcommand{\ifsuppmode}{\ifx\buildmode\avola@modesupp}
\makeatother
\AtBeginShipout{\ifdiscardpages\AtBeginShipoutDiscard\fi}

\title{Beyond Intelligibility: Minute-Long Lip-to-Speech}
\author{
Hayata Yuasa$^{1*\dagger}$\quad
Hiroki Nishizawa$^{1,2*\ddagger}$\quad
Hirokatsu Kataoka$^{2,3}$\quad
Shigeo Morishima$^{1}$\\[4pt]
$^{1}$Waseda University\\
$^{2}$National Institute of Advanced Industrial Science and Technology (AIST)\\
$^{3}$Visual Geometry Group (VGG), University of Oxford\\
}

\begin{document}
\ifsuppmode\startdiscard\fi
\twocolumn[{%
\renewcommand\twocolumn[1][]{#1}%
\maketitle
\begin{center}
  \centering
  \includegraphics[width=\textwidth]{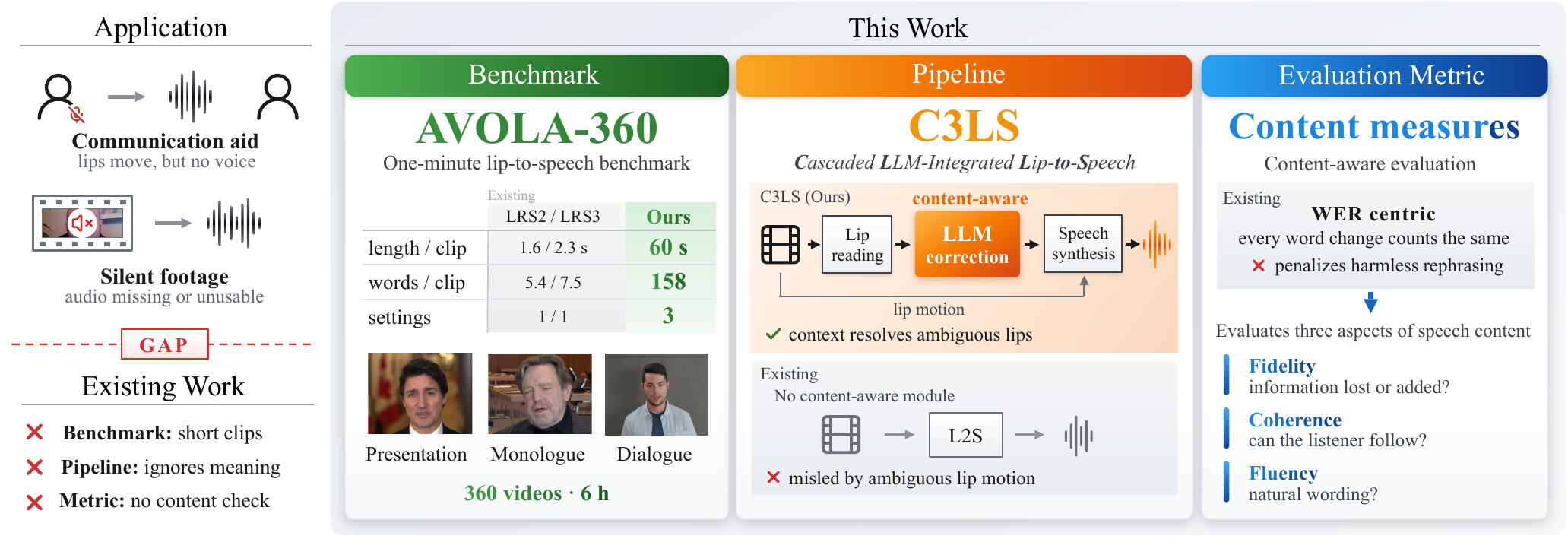}
  \captionof{figure}{L2S can support communication when the voice is unavailable, for example for people who cannot phonate, and can add speech to silent footage, but existing benchmarks, pipelines, and metrics leave a gap to these uses. To close this gap, we build AVOLA-360, a benchmark of one-minute videos in three settings, and propose C3LS, an L2S pipeline with a content-aware LLM module. We also define content metrics for fidelity, coherence, and fluency. Comparisons with existing benchmarks and methods, controlled tests of the metrics, and a user study show the effectiveness of all three. Image credits are in Sec.~\ref{sec:supp-credits}.}
  \label{fig:teaser}
\end{center}
}]
{\renewcommand{\thefootnote}{}%
\footnotetext{\makebox[0.8em][l]{$^{*}$}Equal contribution.}%
\footnotetext{\makebox[0.8em][l]{$^{\dagger}$}Benchmark \& Implementation lead.}%
\footnotetext{\makebox[0.8em][l]{$^{\ddagger}$}Project lead.}}
\begin{abstract}
Lip-to-speech (L2S), which synthesizes synchronized speech from lip movements, plays a crucial role in assistive communication and audio reconstruction for silent video.
While large-scale datasets and generative models have pushed L2S toward lower WER (Word Error Rates) and tighter lip synchronization, evaluation benchmarks remain limited to short utterances and constrained scenarios, obscuring semantic drift and cross-utterance contradictions in longer speech.
In practice, however, clear, synchronized audio is insufficient without preserving the speaker's message across continuous speech, making content-level evaluation essential.
To address this, we introduce \textbf{AVOLA-360} (\textbf{A}udio-\textbf{V}isual \textbf{O}ne-minute \textbf{L}ip-to-speech \textbf{A}ssessment), a benchmark of \textbf{360} one-minute videos across three scenarios: presentations, monologues, and dialogues. It also defines three content metrics: semantic fidelity, discourse coherence, and linguistic fluency.
To improve content quality, we introduce \textbf{C3LS} (\textbf{C}ascaded \textbf{LL}M-Integrated \textbf{L}ip-to-\textbf{S}peech), an L2S pipeline combining Visual Speech Recognition (VSR), context-aware LLM refinement, and \textbf{LTTS} (\textbf{L}ip and \textbf{T}ext-\textbf{t}o-\textbf{S}peech) for lip-synchronized speech generation, along with its streaming mode, \textbf{C3LS-stream}, which mitigates API latency for real-time applications.
Experiments show that \textbf{AVOLA-360} exposes model errors hidden by short, constrained benchmarks. Meanwhile, \textbf{C3LS} achieves a state-of-the-art VSR WER of 15.53\% on LRS3 among methods using only public labeled video, and outperforms prior methods in speech quality, naturalness, and content preservation, even under real-time inference with \textbf{C3LS-stream}.
\end{abstract}

\section{Introduction}
\label{sec:introduction}
Lip-to-speech (L2S) synthesizes speech from lip movements, with applications in assistive communication for people who cannot phonate~\cite{gonzalezlopez2020ssi} and audio reconstruction for silent or corrupted video~\cite{ephrat2017vid2speech,prajwal2020lip2wav}. These applications need more than human-like, lip-synchronized audio. Synthesized speech becomes harder to understand when its wording loses grammatical and semantic structure, even with the same voice~\cite{tomokiyo2006intelligibility}, and assistive-communication users object to content they did not intend~\cite{mao2025aac}. The speech must therefore convey the speaker's intended content across connected sentences~\cite{graesser1997discourse,higginbotham1994discourse}, and interactive use requires it in real time~\cite{higginbotham1999timestream}.

L2S has progressed from early regression and adversarial models~\cite{ephrat2017vid2speech,vougioukas2019video,kim2021vcagan,prajwal2020lip2wav,mira2022svts,kim2023wild,hegde2023accurate,kefalas2024pretrain} to diffusion, flow-matching, and other generative models~\cite{choi2023units,choi2023diffv2s,yemini2023lipvoicer,v2sflow2024,liu2025divise,kim2025faces2voices,richter2025lipdiffuser,choi2025aligndit,kwon2025jamflow,liang2025lightl2s,liang2026naturall2s,liang2026sld,lee2026lipsody,ye2026hicodit}, lowering word error rate (WER) and improving acoustic quality and lip synchronization. Their evaluation, however, remains limited to short, segmented utterances, as in LRS2, LRS3, and other audio-visual test sets~\cite{afouras2018deep,afouras2018lrs3,prajwal2025multivsr,kwak2026lrsvoxmm,jain2026avsrbench}, and judges what the speech conveys mainly by WER, which compares only the surface form of words. Scoring isolated clips hides semantic drift, contradictions across utterances, and spontaneous-speech phenomena such as fillers, leaving a gap between current evaluation and how L2S is actually used.

On the modeling side, existing L2S methods map lip motion directly to speech despite the inherent ambiguity of lip cues~\cite{afouras2018deep}. Their outputs can therefore sound plausible while losing how words connect in meaning, because recovering what was said requires inferring words from ambiguous lip motion with the surrounding discourse in mind. These methods also process whole clips offline, leaving streaming L2S, which generates audio as the video arrives, largely unexplored.

To address this, we introduce \textbf{AVOLA-360} (\textbf{A}udio-\textbf{V}isual \textbf{O}ne-minute \textbf{L}ip-to-speech \textbf{A}ssessment), a benchmark of \textbf{360} one-minute videos across three scenarios: presentations, monologues, and dialogues. It totals six hours of English speech with human-corrected reference transcripts. AVOLA-360 scores content with three measures, \emph{semantic fidelity} (Fi) for whether information is lost or added, \emph{discourse coherence} (C) for whether a listener can still follow the passage, and \emph{linguistic fluency} (Fl) for whether the wording is grammatical and natural. Each measure ignores harmless differences such as fillers and repairs. We test each with controlled errors in comparison with existing metrics, and relate the measures to listener ratings.

To improve content quality, we introduce \textbf{C3LS} (\textbf{C}ascaded \textbf{LL}M-Integrated \textbf{L}ip-to-\textbf{S}peech), an L2S pipeline that combines Visual Speech Recognition (VSR), context-aware LLM refinement, and \textbf{LTTS} (\textbf{L}ip and \textbf{T}ext-\textbf{t}o-\textbf{S}peech) for lip-synchronized speech generation. Language models already correct speech recognition output using linguistic knowledge and context~\cite{chen2023hyporadise,yang2023tap,ma2023canllm,liu2025contextvsr}. Inspired by this, C3LS uses text as the interface between stages, enabling an LLM to infer the intended words from ambiguous lip motion while accounting for the meaning of the preceding passage. Specifically, a VSR model~\cite{haliassos2026usr2} reads each passage in overlapping windows, the LLM corrects the transcript with these window decodes as evidence, and LTTS speaks the corrected text, timed by the lip motion. We also propose \textbf{C3LS-stream} for real-time use, which commits text and audio in 2-s chunks as the video arrives and offsets the latency of LLM API calls by accelerating VSR and LTTS.

In our experiments, each content measure tracks its own kind of error more closely than existing metrics, and together they explain listener-rated naturalness 1.6 times as well as WER on one-minute presentations and monologues. AVOLA-360 also shows that short clips understate the gain of context-aware correction, as LLM correction lowers C by 70\% on one-minute passages but by 47\% on short segments of the same clips. On this benchmark, the Fi-loss of C3LS is about half that of the best existing system in streaming (9.9\% vs.\ 18.4\%) and a third offline (5.3\% vs.\ 16.1\%), and listeners rate it more natural, especially in dialogues. Together, AVOLA-360, its content measures, and C3LS provide an evaluation setting and a pipeline foundation for L2S under the conditions its applications demand, long connected speech delivered in real time.

Our contributions are threefold:
\begin{itemize}
  \item \textbf{AVOLA-360}, a long-form L2S benchmark of 360 one-minute videos across presentations, monologues, and dialogues with human-corrected transcripts, exposing performance gaps that short-utterance benchmarks obscure and enabling application-motivated evaluation.
  \item \textbf{Three content measures} for semantic fidelity (Fi), discourse coherence (C), and linguistic fluency (Fl) that jointly provide additional explanatory power beyond WER for listener-rated naturalness on AVOLA-360.
  \item \textbf{C3LS}, a streaming-capable cascade L2S pipeline that leverages passage-level LLM context to substantially reduce content errors, with significant gains in listener-rated naturalness over all evaluated baselines in dialogues.
\end{itemize}
\section{Related Work}
\label{sec:related}

\subsection{Lip-to-Speech and Visual Speech Recognition}
Lip-to-speech (L2S) generates speech from silent video, for example to give a voice to people who cannot phonate~\cite{gonzalezlopez2020ssi} or to restore the audio of silent footage~\cite{ephrat2017vid2speech,prajwal2020lip2wav}.
It has moved from regression and adversarial models~\cite{ephrat2017vid2speech,akbari2018lip2audspec,vougioukas2019video,prajwal2020lip2wav,hong2022visagesyntalk,mira2022svts} to diffusion and flow-based synthesis~\cite{yemini2023lipvoicer,liu2025divise,v2sflow2024,liu2026flexlts}.
Since words are the hardest to recover, visual speech recognition (VSR) serves as an auxiliary task such as a training objective~\cite{kim2023wild}, sampling guidance~\cite{yemini2023lipvoicer}, or text input~\cite{liu2026flexlts}, and VSR has scaled through audiovisual self-supervision and automatic labeling~\cite{assael2016lipnet,chung2017sentences,afouras2018deep,shi2022avhubert,ma2023autoavsr}.
Both infer words within few-second utterances, where ambiguous lip motion gets no help from the surrounding passage.

\begin{table*}[t]
\centering
\caption{Evaluation dimensions reported by L2S studies and by ours. \xmark{} means not reported in the original paper. For Fidelity, Coherence, and Fluency, \cmark{} means that some measure of that aspect of the content is explicitly reported (ours in Sec.~\ref{sec:evaluation}).}
\label{tab:prior-evaluation}
\resizebox{\textwidth}{!}{%
\begin{tabular}{llcccccccc}
\toprule
Study & Test corpus & WER & Acoustic / MOS & Speaker & AV sync & Fidelity & Coherence & Fluency & Streaming\\
\midrule
LipVoicer~\cite{yemini2023lipvoicer} & LRS2, LRS3 & \cmark & \cmark & \xmark & \cmark & \xmark & \xmark & \xmark & \xmark\\
DiVISe~\cite{liu2025divise} & LRS2, LRS3 & \cmark & \cmark & \cmark & \cmark & \xmark & \xmark & \xmark & \xmark\\
V2SFlow~\cite{v2sflow2024} & LRS2, LRS3 & \cmark & \cmark & \cmark & \cmark & \xmark & \xmark & \xmark & \xmark\\
\midrule
Ours & AVOLA-360 & \cmark & \cmark & \cmark & \cmark & \cmark & \cmark & \cmark & \cmark\\
\bottomrule
\end{tabular}}
\end{table*}

\subsection{Benchmarks and Evaluation}
L2S and VSR are evaluated on LRS2 and LRS3~\cite{afouras2018deep,afouras2018lrs3}, and newer audio-visual test sets add languages, conversations, and recording conditions~\cite{prajwal2025multivsr,kwak2026lrsvoxmm,jain2026avsrbench}, but all of them consist of segments of a few seconds (Table~\ref{tab:benchmark-landscape}).
L2S studies score content by the WER of an ASR transcript (Table~\ref{tab:prior-evaluation}), and some also run listening tests on whether the words can be recognized~\cite{akbari2018lip2audspec,hong2022visagesyntalk,liu2026flexlts}.
Both judge words rather than meaning. Because lip motion is ambiguous, a different word with the same meaning can be acceptable, whereas one wrong word can change what the speaker said.
Semantic similarity~\cite{kim2021semdist,saeki2024speechbertscore,phukon2025nli} and language-model judgments~\cite{park2025speechssm,pan2026lfsbench,deoliveira2026gibberish} move toward meaning but give one overall score, without separating lost or added information from broken discourse or wording.
The applications above, however, depend on whether the meaning of continuous speech is conveyed.
We therefore propose AVOLA-360, a benchmark of one-minute passages in three communicative settings, with measures of fidelity, coherence, and fluency (Sec.~\ref{sec:evaluation}).

\begin{table}[t]
\centering
\caption{Audio-visual (A+V) speech benchmarks. Long-form means that every item lasts at least 30\,s. $\triangle$ marks transcripts partly derived from subtitles. Durations not measured by us are taken from the cited papers or metadata, with $\le$ for an upper bound and n/r for not reported.}
\label{tab:benchmark-landscape}
\resizebox{\columnwidth}{!}{%
\begin{tabular}{lcccc}
\toprule
Test set & \shortstack{Scenario\\split} & \shortstack{Human-\\checked ref.} & Long-form & \shortstack{Duration\\mean / max}\\
\midrule
\multicolumn{5}{l}{\emph{Used for L2S evaluation}}\\
LRS2~\cite{afouras2018deep} & \xmark & $\triangle$ & \xmark & 1.6 / 5.8\,s\\
LRS3~\cite{afouras2018lrs3} & \xmark & $\triangle$ & \xmark & 2.3 / 6.2\,s\\
\midrule
\multicolumn{5}{l}{\emph{Other A+V benchmarks}}\\
MultiVSR~\cite{prajwal2025multivsr} & \xmark & \cmark & \xmark & 5.1 / $\le$14\,s\\
LRS-VoxMM~\cite{kwak2026lrsvoxmm} & \xmark & \cmark & \xmark & 3.0 / $\le$25\,s\\
AVSRBench~\cite{jain2026avsrbench} & \cmark & $\triangle$ & \xmark & 3.1\,s / n/r\\
\midrule
\multicolumn{5}{l}{\emph{Ours}}\\
AVOLA-360 & \cmark & \cmark & \cmark & 60 / 60\,s\\
\bottomrule
\end{tabular}}
\end{table}

\subsection{Language-Model Correction and Streaming}
Language models correct ASR hypotheses~\cite{chen2023hyporadise,ma2023canllm,yang2023tap,hu2024listen} and VSR output~\cite{liu2025contextvsr,yeo2026dllmvsr,thomas2025vallr} with linguistic knowledge and context, although corrections that read better can contradict the source signal~\cite{hu2024listen}.
Separately, streaming processing, which commits output before later input arrives, has been studied for audio-visual speech recognition~\cite{ma2023streamingavsr} and text-to-speech~\cite{ma2020incrementaltts}.
In L2S, however, neither language-model correction nor streaming has been examined to our knowledge.
We therefore integrate a language model into an L2S pipeline and evaluate it offline and in streaming on AVOLA-360, a long-form benchmark close to the applications.

\section{AVOLA-360: A Long-form L2S Benchmark}
\label{sec:benchmark}

\begin{table*}[t]
\centering
\caption{Existing L2S benchmarks (LRS2, LRS3) versus AVOLA-360. Duration, words, and Speaking are medians per item. Speaking is the share of a passage in which the target speaks, Fillers counts \emph{um}, \emph{uh}, and \emph{ah} per 100 words, and Types@6k counts distinct words in 6,000 tokens. $^\ast$LRS2 and LRS3 do not annotate speakers, so we count them by face clustering. Further details are in Sec.~\ref{sec:supp-stats}.}
\label{tab:benchmark}\label{tab:benchmark-comparison}
\resizebox{\textwidth}{!}{%
\begin{tabular}{lllrrrrrrrrr}
\toprule
& Setting (examples) & Source & Items & Videos & Speakers & Total & Duration/item & Words/item & Speaking & Fillers & Types@6k\\
\midrule
\multicolumn{12}{l}{\emph{Existing: one segmented utterance per test item}}\\
LRS2 test~\cite{afouras2018deep} & Mixed (drama, factual, entertainment) & BBC TV & 1,243 & 354 & 449$^\ast$ & 34 min & 1.4 s & 5 & -- & 0 & 1,583\\
LRS3 test~\cite{afouras2018lrs3} & Mixed (speeches, lectures) & YouTube (TED) & 1,321 & 412 & 401$^\ast$ & 50 min & 1.9 s & 6 & -- & 0 & 1,461\\
\midrule
\multicolumn{12}{l}{\emph{AVOLA-360 (ours): one 60-s continuous passage per test item}}\\
S1 & Presentation (speeches, broadcasts) & YouTube, archives & 120 & 120 & 120 & 2 h & \textbf{60 s} & \textbf{154.5} & 83\% & 0.0 & 1,868\\
S2 & Monologue (opinion vlogs, lectures) & YouTube, archives & 120 & 120 & 120 & 2 h & \textbf{60 s} & \textbf{172.5} & 84\% & 1.0 & 1,515\\
S3 & Dialogue (one side of a conversation) & Seamless Interaction & 120 & 120 & 120 & 2 h & \textbf{60 s} & \textbf{143.5} & 58\% & 1.2 & 1,161\\
\cmidrule{2-12}
& All & & 360 & 360 & 360 & 6 h & \textbf{60 s} & \textbf{158} & 80\% & 0.7 & 1,654\\
\bottomrule
\end{tabular}}
\end{table*}

AVOLA-360 is an audio-visual dataset of 360 one-minute English videos (six hours) that show the speaker's face, with 360 different speakers and 120 videos in each of three communicative settings. S1 (presentation) shows a single camera-facing speaker in speeches and broadcasts, S2 (monologue) shows spontaneous single-speaker speech with hesitations and repairs, such as opinion videos and lectures, and S3 (dialogue) shows one target speaker in an in-person two-person conversation. S1 and S2 thus approximate silent footage whose audio is to be restored, and S3 approximates conversation through a communication aid. Every clip passed the same automatic gates on language, speaker, identity, and visual quality and a human review that also confirmed its setting (Sec.~\ref{sec:supp-construction}). S1 and S2 are YouTube videos drawn mainly from HDTF~\cite{hdtf2021} and CMU-MOSEI~\cite{zadeh2018mosei} (all sources in Table~\ref{tab:supp-sources}), and S3 comes from Seamless Interaction~\cite{agrawal2025seamless}. We confirmed that none of the recordings appears in common VSR and L2S training corpora (Sec.~\ref{sec:supp-independence}). Human annotators checked and corrected the reference transcripts of all clips, keeping spoken fillers and repairs. All systems receive the same standardized 512\,$\times$\,512 face view and 96\,$\times$\,96 mouth stream at 25\,fps.

Each item is a passage with a median of 158 words, about 25--30 times a median LRS2 or LRS3 test item (Table~\ref{tab:benchmark}). LRS3 mixes speeches and lectures from YouTube as S1 and S2 do, so these sets differ mainly in the length of the test unit. The settings also add properties absent from LRS2 and LRS3. S2 and S3 contain transcribed fillers (1.0 and 1.2 per 100 words), and in S3 the target speaks for a median of only 58\% of the minute, so a system must also stay silent while the partner speaks. Further details are in Sec.~\ref{sec:supp-benchmark}.

\section{Evaluation Framework}
\label{sec:evaluation}

\begin{table}[t]
\centering
\caption{Content measures from L2S, ASR, and NLP compared in Fig.~\ref{fig:content-validity} and the error class of Fig.~\ref{fig:evaluation}a that each approximates. gen.\ and ref.\ are the generated and reference transcripts. Disfl.\ marks measures that ignore fillers and restarts. Full list in Table~\ref{tab:supp-content-metrics}.}
\label{tab:content-metrics}
\footnotesize
\setlength{\tabcolsep}{3.5pt}
\resizebox{\columnwidth}{!}{%
\begin{tabular}{@{}llccc@{}}
\toprule
Measure & Compares & Approximates & Unit & Disfl.\\
\midrule
\multicolumn{5}{@{}l}{\emph{L2S}}\\
WER, CER~\cite{yemini2023lipvoicer,liu2025divise,v2sflow2024} & gen.\ vs.\ ref. & Fi & word & \xmark\\
\midrule
\multicolumn{5}{@{}l}{\emph{ASR and NLP}}\\
SemDist~\cite{kim2021semdist} & gen.\ vs.\ ref. & Fi & whole & \xmark\\
Sentence embedding~\cite{park2025speechssm} & gen.\ vs.\ ref. & Fi & whole & \cmark\\
NLI consistency~\cite{laban2022summac,phukon2025nli} & gen.\ vs.\ ref. & Fi & sentence & \cmark\\
Transcript perplexity~\cite{park2025speechssm,deoliveira2026gibberish} & gen.\ only & Fl & whole & \xmark\\
Acceptability (CoLA)~\cite{warstadt2019cola} & gen.\ only & Fl & sentence & \xmark\\
\midrule
Ours: Fi & gen.\ vs.\ ref. & Fi & word & \cmark\\
Ours: C & gen.\ (ref.) & C & word & \cmark\\
Ours: Fl & gen.\ only & Fl & utterance & \cmark\\
\bottomrule
\end{tabular}}
\vspace{-2mm}
\end{table}

\begin{figure*}[t]
  \centering
  \includegraphics[width=\textwidth]{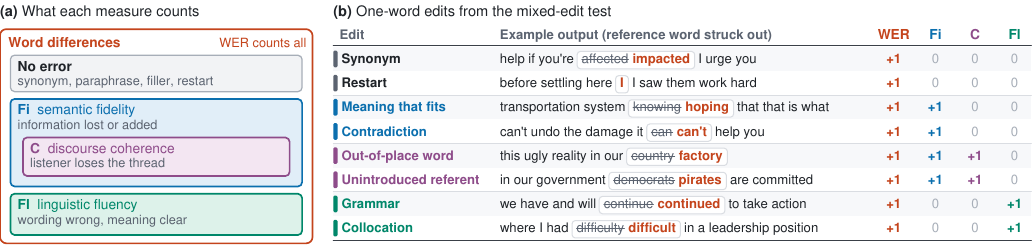}
  \caption{What the content measures count. (a)~WER counts every word difference. Fi counts those that change the information, C the subset of these that a listener cannot follow, and Fl wording errors whose meaning stays clear. (b)~One-word edits of human references from the mixed-edit test (Sec.~\ref{sec:exp-metrics}). Every edit costs one word in WER, but each measure responds only to the edits it targets.}
  \label{fig:evaluation}
\end{figure*}

WER counts every word that differs from the reference, but because lip motion is ambiguous, a different word can keep the meaning while one wrong word can change it (Fig.~\ref{fig:evaluation}). Existing measures from L2S, ASR, and NLP are not designed to tell these kinds of errors apart (Table~\ref{tab:content-metrics}). We instead separate errors by what they do to a listener, as NLP separates adequacy, fluency, and coherence~\cite{koehn2006manual,freitag2021experts,fabbri2021summeval,barzilay2008entity}, and define each measure as a count of located errors.

\emph{Semantic fidelity} (Fi) counts information that is lost or added. A listener may sense that something is off, but cannot verify such an error without the reference, so Fi errors are the most severe. \emph{Discourse coherence} (C) counts the Fi errors that a listener notices while listening because the passage can no longer be followed, such as a word that does not fit the topic or a referent that was never introduced. \emph{Linguistic fluency} (Fl) counts errors after which the passage can still be followed and understood but sounds unnatural, such as wrong agreement, verb form, preposition, or collocation. A contradiction of an earlier statement counts for Fi but not for C, because the reference itself can contradict itself when a speaker changes their mind. Fillers and restarts, normal in spontaneous speech~\cite{clark2002using,levelt1983monitoring}, count for none.
\begin{figure*}[t]
  \centering
  \includegraphics[width=\textwidth]{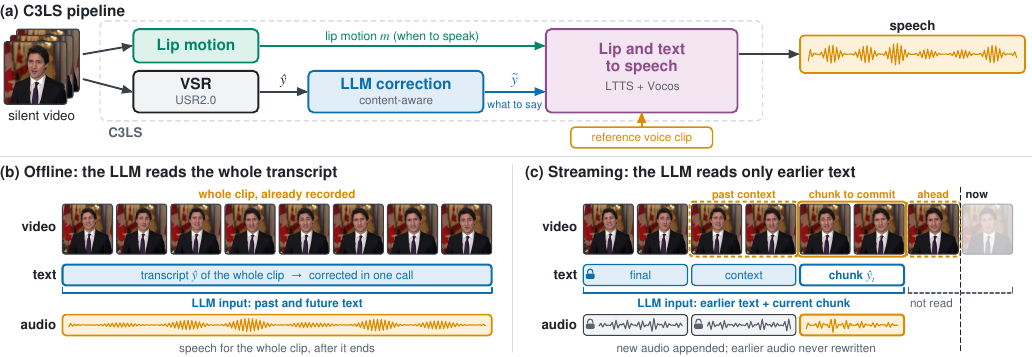}
  \caption{C3LS, our cascade.
  (a)~The LLM corrects the VSR transcript $\hat{y}$, and LTTS speaks the corrected text $\tilde{y}$ in the reference voice, timed by the lip motion $m$.
  (b)~Offline, the LLM corrects the whole transcript in one call, reading past and future text.
  (c)~In streaming, each step reads only frames that have arrived, and the LLM corrects the current chunk from earlier text and the chunk itself. Its audio is appended without revising earlier audio. Windows are not to scale (6--2--1\,s in our experiments).}
  \label{fig:pipeline}\label{fig:overview}
\end{figure*}
All three measures score a fixed ASR transcript $h$ of the generated audio (Parakeet-TDT) against the human reference $r$ with an open-weight LLM judge (Qwen3.6-35B-A3B), and details are in Sec.~\ref{sec:supp-eval}. For Fi, we align $r$ and $h$ word by word and judge each non-matching region $s$, with reference words $s_r$ and output words $s_h$, separately, with the surrounding reference words as context, by the mean of an NLI model~\cite{he2021deberta} and the LLM as to whether replacing it in the reference changes the information. With $c(\cdot)$ the number of content words, in percent, $\mathrm{Fi\mbox{-}loss}=100\sum_{s\ \mathrm{changed}}c(s_r)/c(r)$ and $\mathrm{Fi\mbox{-}add}=100\sum_{s\ \mathrm{changed}}c(s_h)/c(h)$.
For C, the LLM re-judges the output words of regions it judges as changed, with a prompt that sees only the output up to them and the next few words, never the reference, and asks whether a listener hearing it in real time loses the thread. Then $\mathrm{C}=100\sum_{s\ \mathrm{lost}}c(s_h)/|h|$ in words per 100 words, with $|h|$ the number of words in $h$. For Fl, which uses no reference, the LLM rates each utterance $u$ of $h$, split at punctuation, in context on a 1--5 wording rubric that accepts fillers and repairs, following G-Eval~\cite{liu2023geval}. With $p_u(5)$ the probability of the top rating, so that $1-p_u(5)$ is the probability that $u$ has a wording error, $\mathrm{Fl}=100\sum_u\bigl(1-p_u(5)\bigr)/|h|$, the expected number of utterances with a wording error per 100 words. Fi is relative to content words because it measures how much information is kept, whereas C and Fl count error events per 100 output words. All three are lower-is-better, and Sec.~\ref{sec:exp-metrics} validates them with controlled errors.

\section{C3LS: Cascaded LLM-Integrated L2S}
\label{sec:method}

C3LS is a cascade with text as the interface between stages (Fig.~\ref{fig:pipeline}). A visual speech recognizer (VSR) reads the lip region, a large language model (LLM) corrects the recognized text, and a lip and text-to-speech model (LTTS) speaks the corrected text, timed by the lip motion. Text as the interface lets the LLM use the context of the passage, which end-to-end L2S models trained on short utterances do not see, and lets each stage be measured on its own. Conditioning synthesis on the lip motion as well as the text keeps the speech timed to the video when the LLM changes words.

\textbf{Recognition and lip motion.} The VSR is USR2.0~\cite{haliassos2026usr2}. It decodes windows that extend before and after the part being committed, so that each word is recognized with visual context on both sides. Offline, windows of about 16\,s are shifted by 2\,s, so each passage is read about eight times in different contexts (the \emph{window decodes}). The lip motion $m$ consists of per-frame mouth landmarks from an extractor distilled from Sapiens2~\cite{khirodkar2026sapiens2} (Sec.~\ref{sec:supp-lipdit}).

\textbf{LLM correction.} Offline, the LLM corrects the whole transcript in one call, with the window decodes as evidence (Sec.~\ref{sec:exp-prompt}). In streaming mode, let $\hat{y}_t$ be the VSR text of the current chunk and $h_t$ the recognized text of the preceding 10\,s. The LLM returns
{\setlength{\abovedisplayskip}{4pt}%
 \setlength{\belowdisplayskip}{4pt}%
\begin{equation}
  \tilde{y}_t = f_{\mathrm{LLM}}(\hat{y}_t,h_t),\qquad
  h_t \subseteq \{\hat{y}_{<t}\},
  \label{eq:correction}
\end{equation}}
and never sees later text. In both modes the LLM is instructed to keep the observed meaning and not to add content, and it never sees the reference transcript. We use GPT-6.1-sol with low reasoning effort, and other LLMs reach similar WER (Sec.~\ref{sec:supp-prompt}).

\textbf{Lip and text-to-speech (LTTS).} LTTS is a flow-matching TTS model initialized from F5-TTS~\cite{chen2025f5tts}. It is conditioned on the corrected text, the lip motion $m$, and a reference voice clip (from a different speaker in our experiments, Sec.~\ref{sec:exp-setup}), and Vocos~\cite{siuzdak2024vocos} converts its Mel spectrogram to a waveform. The text decides what is said and the lip motion when it is said, so the speech can follow the video even where the LLM changes words (Sec.~\ref{sec:exp-l2s}). Architecture and training are in Secs.~\ref{sec:supp-cpre} and~\ref{sec:supp-nfe}.

\textbf{Streaming.} Each step reads 6\,s of past frames, the current 2-s chunk, and 1\,s of lookahead (6--2--1, ablation in Sec.~\ref{sec:supp-exp}), and commits the corrected text and audio of the chunk only, without revising earlier output (Fig.~\ref{fig:pipeline}c). The chunk keeps the decoded words whose CTC-aligned centers fall inside it. If the LLM reply would miss the chunk's deadline, the raw VSR text is committed. Recognition decodes greedily and synthesis is distilled to four steps (Sec.~\ref{sec:supp-accel}).

\section{Experiments}
\label{sec:experiments}
We first validate the content measures (Sec.~\ref{sec:exp-metrics}) and show what one-minute evaluation reveals (Sec.~\ref{sec:exp-long}). We then compare L2S systems (Sec.~\ref{sec:exp-l2s}), relate the content measures to listener ratings (Sec.~\ref{sec:exp-perception}), and analyze what the LLM correction relies on (Sec.~\ref{sec:exp-prompt}).
\begin{figure*}[t]
  \centering
  \includegraphics[width=\textwidth]{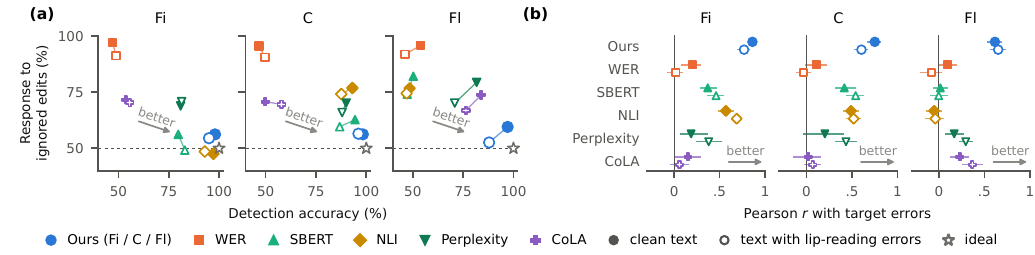}
  \caption{Content measures on the mixed-edit test (58 clips). Filled markers are edits on clean human references. Hollow markers are edits on text that already has lip-reading errors (21\% WER), as in actual use. (a)~Detection accuracy for candidates whose target errors differ by at least 2 per 100 words, against the strongest response to edits the measure should ignore (50 means ignored). (b)~Pearson $r$ with the target errors, with 95\% CIs. Our Fi, C, and Fl are each scored on their own target. Other comparators are in Fig.~\ref{fig:supp-content-validity}, examples of the edits in Table~\ref{tab:supp-mixed-examples}, and the same error types in real outputs in Table~\ref{tab:supp-real-errors}.}
  \label{fig:content-validity}
\end{figure*}
\subsection{Setup}
\label{sec:exp-setup}
We evaluate on all 360 clips of AVOLA-360 and the 1,321 utterances of LRS3 test. We compare C3LS with and without the LLM against LipVoicer~\cite{yemini2023lipvoicer}, DiVISe~\cite{liu2025divise}, and V2SFlow-V~\cite{v2sflow2024}, the recent L2S systems that release code and LRS3 checkpoints (others in Sec.~\ref{sec:supp-not-evaluated}). Mouth crops (96$\times$96, 25\,fps) and audio (16\,kHz) are common with LRS3. In the \emph{streaming} regime every system runs our windowed adaptation with the same 6--2--1 windows and 2-s commits that are never revised (a common condition, Sec.~\ref{sec:supp-exp}), and in the \emph{offline} regime each system uses its best setting. Content is scored with WER, CER, Fi, C, and Fl (Sec.~\ref{sec:evaluation}), audio quality with UTMOS~\cite{saeki2022utmos} and DNSMOS~\cite{reddy2022dnsmos}, and lip sync with LSE-D and LSE-C~\cite{chung2016outoftime}, and GT rows score the original audio (details in Sec.~\ref{sec:supp-eval}).

\subsection{Do Our Content Measures Follow the Errors They Target?}
\label{sec:exp-metrics}
\noindent\textbf{Answer: Yes, Fi, C, and Fl each detect their own kind of error, ignore the other kinds, and rise with its amount.}

\textbf{Evaluation protocol.}
We construct candidate texts that combine the edits in Fig.~\ref{fig:evaluation}b so that each error type varies independently at a fixed WER, using both clean human references and VSR outputs with lip-reading errors (21\% WER) on 58 held-out clips (Sec.~\ref{sec:supp-mixed}). For each error type, we compare candidate pairs whose target errors differ by at least 2 per 100 words.

\textbf{Results.}
Fi, C, and Fl identify the candidate with more target errors in 97--98\% of pairs on clean text and 88--96\% on VSR outputs, while responding to non-target edits and fillers only 53--60\% of the time (50\% = ignored; Fig.~\ref{fig:content-validity}a). They also correlate strongly with target error counts (Pearson $r=0.62$--$0.86$ on clean text; $0.60$--$0.77$ on VSR outputs; Fig.~\ref{fig:content-validity}b). None of the twelve existing measures tracks any error type as closely (Figs.~\ref{fig:content-validity},~\ref{fig:supp-content-validity}): NLI consistency ranks Fi errors similarly well but correlates more weakly with their count ($r=0.57$ vs.\ $0.86$ on clean text; $0.69$ vs.\ $0.77$ on VSR outputs), existing measures for C and Fl either miss target errors or overreact to non-target edits, and WER penalizes fillers. More details are discussed in Sec.~\ref{sec:supp-mixed}.

\label{sec:exp-long}
\begin{table}[t]
\centering
\caption{Effect of length with the data held fixed (offline). LRS3: 425 test utterances matched to AVOLA-short in length. AVOLA-short: 425 segments of 176 AVOLA-360 clips (S1 and S2, Sec.~\ref{sec:supp-short}). One minute: the same 176 clips. Fi-loss in \%, C per 100 words. Short $\to$ one minute: relative change from AVOLA-short to the same clips at one minute. LLM change: relative change from ours without the LLM.}
\label{tab:length}
\footnotesize
\setlength{\tabcolsep}{3pt}
\resizebox{\columnwidth}{!}{%
\begin{tabular}{lcccccccc}
\toprule
& \multicolumn{2}{c}{LRS3 (short)} & \multicolumn{2}{c}{AVOLA-short} & \multicolumn{2}{c}{AVOLA, one minute} & \multicolumn{2}{c}{Short $\to$ one minute}\\
\cmidrule(lr){2-3}\cmidrule(lr){4-5}\cmidrule(lr){6-7}\cmidrule(lr){8-9}
System & Fi-loss & C & Fi-loss & C & Fi-loss & C & Fi-loss & C\\
\midrule
LipVoicer & 23.3 & 3.96 & 21.8 & 3.84 & 13.4 & 3.11 & $-39\%$ & $-19\%$\\
DiVISe & 29.7 & 8.67 & 25.4 & 7.24 & 15.5 & 5.52 & $-39\%$ & $-24\%$\\
V2SFlow-V & 29.4 & 9.84 & 26.1 & 9.59 & 17.2 & 6.72 & $-34\%$ & $-30\%$\\
\oursrow Ours, no LLM & 17.0 & 3.69 & 16.0 & 4.20 & 8.0 & 2.32 & $-50\%$ & $-45\%$\\
\oursrow Ours, LLM & \textbf{12.2} & \textbf{1.67} & \textbf{11.2} & \textbf{2.22} & \textbf{3.6} & \textbf{0.69} & $\mathbf{-68\%}$ & $\mathbf{-69\%}$\\
\midrule
LLM change & $-28\%$ & $-55\%$ & $-30\%$ & $-47\%$ & $-55\%$ & $-70\%$ & & \\
\bottomrule
\end{tabular}}
\end{table}

\begin{table*}[t]
\centering
\caption{Results on AVOLA-360 (360 one-minute clips). 6--2--1 is streaming with 6-s context, a 2-s chunk, and 1-s lookahead, and Offline uses the best setting of each system (Tables~\ref{tab:supp-baseline-window} and~\ref{tab:supp-ours-offline}). Fi is in \% of content words, and C and Fl are per 100 words. Bold marks the best per block. $^\dagger$359/360 clips. $^\ddagger$341/360 clips (face not tracked). LipVoicer cannot keep pace (RTF 13.0), so its streaming row ignores the 2-s deadline.}
\label{tab:main-results}
\resizebox{\textwidth}{!}{%
\begin{tabular}{llccccccccccc}
\toprule
& & \multicolumn{2}{c}{Intelligibility} & \multicolumn{2}{c}{Audio} & \multicolumn{2}{c}{Lip sync} & \multicolumn{4}{c}{Content (errors)} & \\
\cmidrule(lr){3-4}\cmidrule(lr){5-6}\cmidrule(lr){7-8}\cmidrule(lr){9-12}
Regime & System & WER $\downarrow$ & CER $\downarrow$ & UTMOS $\uparrow$ & DNSMOS $\uparrow$ & LSE-D $\downarrow$ & LSE-C $\uparrow$ & Fi-loss $\downarrow$ & Fi-add $\downarrow$ & C $\downarrow$ & Fl $\downarrow$ & RTF $\downarrow$\\
\midrule
-- & GT audio & 3.56 & 2.30 & 2.916 & 3.144 & 7.491$^\ddagger$ & 7.343$^\ddagger$ & 0.6 & 0.7 & 0.08 & 0.85 & --\\
\midrule
6--2--1 & LipVoicer$^\dagger$~\cite{yemini2023lipvoicer} & 24.91 & 18.05 & 1.587 & 2.788 & 8.398 & 6.535 & 18.4 & 14.8 & 3.71 & 2.51 & 13.043\\
6--2--1 & DiVISe~\cite{liu2025divise} & 23.57 & 15.71 & 2.177 & 3.039 & \textbf{6.930} & 7.608 & 18.5 & 18.5 & 5.76 & 2.84 & \textbf{0.018}\\
6--2--1 & V2SFlow-V~\cite{v2sflow2024} & 26.20 & 17.24 & 2.857 & 3.125 & 7.258 & \textbf{7.712} & 20.4 & 20.6 & 7.33 & 3.37 & 0.194\\
\oursrow 6--2--1 & Ours, no LLM & 19.11 & 13.13 & \textbf{2.869} & \textbf{3.236} & 7.564$^\ddagger$ & 7.161$^\ddagger$ & 11.8 & 11.2 & 3.05 & 2.27 & 0.130\\
\oursrow 6--2--1 & Ours, causal LLM & \textbf{17.80} & \textbf{12.40} & 2.853 & 3.232 & 7.585$^\ddagger$ & 7.137$^\ddagger$ & \textbf{9.9} & \textbf{9.2} & \textbf{2.04} & \textbf{1.74} & 0.564\\
\midrule
Offline & LipVoicer$^\dagger$ & 23.11 & 16.46 & 1.635 & 2.806 & 8.406 & 6.579 & 16.1 & 14.1 & 3.35 & 2.28 & --\\
Offline & DiVISe & 22.99 & 15.38 & 2.211 & 3.046 & \textbf{6.929} & 7.629 & 18.0 & 17.8 & 5.42 & 2.81 & --\\
Offline & V2SFlow-V & 25.28 & 16.60 & 2.929 & 3.153 & 7.242 & \textbf{7.732} & 19.7 & 20.0 & 6.90 & 3.29 & --\\
\oursrow Offline & Ours, no LLM & 17.34 & 11.77 & \textbf{3.414} & 3.310 & 7.598$^\ddagger$ & 7.138$^\ddagger$ & 9.4 & 9.0 & 2.33 & 2.11 & --\\
\oursrow Offline & Ours, LLM & \textbf{13.44} & \textbf{9.38} & 3.409 & \textbf{3.312} & 7.596$^\ddagger$ & 7.142$^\ddagger$ & \textbf{5.3} & \textbf{5.0} & \textbf{0.97} & \textbf{1.20} & --\\
\bottomrule
\end{tabular}}
\end{table*}
\begin{table}[t]
\centering
\caption{Results on LRS3 test (1,321 utterances, offline). Measures as in Table~\ref{tab:main-results}, except LSE (Wav2Lip LRS protocol, not comparable). Bold: best system. $^\dagger$1,320/1,321.}
\label{tab:lrs3}
\resizebox{\columnwidth}{!}{%
\begin{tabular}{lcccccccccc}
\toprule
& \multicolumn{2}{c}{Intelligibility} & \multicolumn{2}{c}{Audio} & \multicolumn{2}{c}{Lip sync} & \multicolumn{4}{c}{Content (errors)}\\
\cmidrule(lr){2-3}\cmidrule(lr){4-5}\cmidrule(lr){6-7}\cmidrule(lr){8-11}
System & WER $\downarrow$ & CER $\downarrow$ & UTMOS $\uparrow$ & DNSMOS $\uparrow$ & LSE-D $\downarrow$ & LSE-C $\uparrow$ & Fi-loss $\downarrow$ & Fi-add $\downarrow$ & C $\downarrow$ & Fl $\downarrow$\\
\midrule
GT audio & 1.70 & 1.28 & 3.572 & 2.714 & 6.886 & 7.627 & 1.3 & 1.7 & 0.34 & 0.71\\
\midrule
LipVoicer$^\dagger$ & 24.09 & 17.73 & 2.672 & 2.318 & 8.115 & 6.406 & 30.8 & 32.3 & 5.31 & 2.08\\
DiVISe & 31.01 & 22.47 & 2.877 & 2.645 & \textbf{6.493} & 7.998 & 41.2 & 40.6 & 10.16 & 4.32\\
V2SFlow-V & 29.49 & 20.15 & \textbf{3.858} & 2.726 & 6.721 & \textbf{8.090} & 38.4 & 37.9 & 11.27 & 4.75\\
\oursrow Ours, no LLM & 19.25 & 13.38 & 3.729 & 2.791 & 7.208 & 7.397 & 25.3 & 25.5 & 4.65 & 1.90\\
\oursrow Ours, LLM & \textbf{16.72} & \textbf{11.70} & 3.728 & \textbf{2.793} & 7.223 & 7.381 & \textbf{21.1} & \textbf{21.5} & \textbf{3.20} & \textbf{1.15}\\
\bottomrule
\end{tabular}}
\end{table}
\subsection{What Can One-minute Evaluation Reveal?}
\noindent\textbf{Answer: Performance gaps obscured when short utterances overestimate existing systems.}

\textbf{Evaluation protocol.}
To isolate utterance length from domain differences, we evaluate only on AVOLA-360 presentations and monologues (S1+S2), as their content closely matches LRS3. For quantitative evaluation, we cut AVOLA-short from these clips to match the length distribution of LRS3 and compare all five systems across LRS3, AVOLA-short, and the full one-minute clips (Table~\ref{tab:length}). For the user study, listeners rate the naturalness of the three strongest systems (ours with and without the LLM, and V2SFlow-V) against the original audio on LRS3 and AVOLA-360 (S1+S2).

\textbf{Results.}
For quantitative evaluation, LRS3 and AVOLA-short yield similar scores across all systems at equal length, confirming that the differences with AVOLA-360 stem mainly from length. Going from short segments to one-minute passages reduces errors for every system, least for the baselines (Fi-loss $-34$ to $-39\%$, C $-19$ to $-30\%$) and most for ours with the LLM ($-68\%$ and $-69\%$), since a passage provides context that a single sentence lacks. Consequently, the LLM lowers Fi-loss by 30\% and C by 47\% on short segments, but by 55\% and 70\% on one-minute passages. For the user study, listeners did not rate the three systems significantly lower than the original audio on LRS3 ($-0.01$ to $-0.29$ points), but rated all three significantly lower on AVOLA-360 ($-0.46$ to $-0.56$ points; Holm-adjusted $p \le .018$). Short utterances thus overestimate system capability and mask performance gaps that AVOLA-360 reveals.

\subsection{Do C3LS and C3LS-stream Beat Existing L2S?}
\label{sec:exp-l2s}
\noindent\textbf{Answer: Yes, by a wide margin in content, and listeners find it more natural, especially in dialogues.}

\textbf{Evaluation protocol.}
For quantitative evaluation, we compare C3LS against the three baselines on AVOLA-360 under both streaming (6--2--1) and offline regimes (Table~\ref{tab:main-results}), as well as on LRS3 test (Table~\ref{tab:lrs3}), measuring content errors, audio quality, lip sync, and streaming latency (Sec.~\ref{sec:supp-latency}). For the user study, listeners rate naturalness, lip sync, and sound quality across all systems in both regimes (Table~\ref{tab:supp-user-contrasts}).

\textbf{Results.}
For quantitative evaluation, C3LS leads every content measure by a wide margin (Table~\ref{tab:main-results}). Under streaming, its Fi-loss is 9.9\% against 18.4--20.4\% for the baselines, and its C is 2.04 against 3.71--7.33. Offline, its Fi-loss and C are about a third of those of the best baseline (5.3\% against 16.1\% and 0.97 against 3.35), and its WER is 13.44\% against 22.99--25.28\%. It also achieves the lowest WER on LRS3 (16.72\% against 24.09--31.01\%, Table~\ref{tab:lrs3}), and in streaming 99.87\% of its 2-s windows finish within 2\,s, keeping pace with the video in 347 of the 360 clips (Sec.~\ref{sec:supp-latency}). For the user study, listeners confirm that this gain does not cost naturalness (Table~\ref{tab:supp-user-contrasts}). 

In dialogues, they rate C3LS more natural than every baseline, by 0.52--1.95 points offline and 0.39--1.46 points in streaming (Holm-adjusted one-sided $p\le.041$), and in no setting do they rate it less natural than a baseline. Although DiVISe and V2SFlow-V obtain better LSE-D and LSE-C, listener ratings of lip sync show no significant difference between C3LS and either baseline in any setting (at most 0.24 points), while C3LS is rated higher in sound quality than DiVISe and LipVoicer across all settings.

\subsection{Do Our Measures Beat WER on Naturalness?}
\label{sec:exp-perception}
\noindent\textbf{Answer: Yes, 1.6 times as well on one-minute presentations and monologues, but no better on short clips.}

\textbf{Evaluation protocol.}
We relate each naturalness rating of the user study to the WER and the content measures of the rated clip with linear mixed models with listener and clip random effects, and compare the variance that each set of measures explains (marginal $R^2$, Table~\ref{tab:supp-user-explain}).

\textbf{Results.}
On one-minute presentations and monologues, Fi, C, and Fl explain 11.6\% of the variance against 7.1\% for WER, 1.6 times as much (difference $+4.5$ points, 95\% clip-bootstrap CI [$+2.1$, $+7.9$]), and they add to WER (likelihood-ratio $p<10^{-10}$). On short clips, WER explains 6.0\% and the content measures 4.3\%, and they add nothing beyond WER ($p=.94$). What the content measures count thus matters to listeners on one-minute speech in a way that WER does not capture, and short clips do not reveal it. The shares are small because naturalness also depends on sound quality and lip sync, and in dialogues the content measures and WER explain naturalness about equally (12.5\% and 13.4\%).

\subsection{What Does the LLM Correction Rely On?}
\label{sec:exp-prompt}
\begin{table}[t]
\centering
\caption{C3LS LLM prompt ablation (offline, 30 AVOLA-360 development clips, text WER). $\Delta$: paired difference from the row marked -- (95\% CI). Bottom: instructions, with the streaming transcript as input. $^\ast$Not reproduced on held-out clips.}
\label{tab:prompt-ablation}
\resizebox{\columnwidth}{!}{%
\begin{tabular}{lcc}
\toprule
LLM input & WER $\downarrow$ & $\Delta$\\
\midrule
No LLM & 17.88 & $+4.07$ [$+3.03$, $+5.18$]\\
Transcript only & 15.48 & $+1.67$ [$+1.01$, $+2.37$]\\
\oursrow Transcript + window decodes (ours) & \textbf{13.81} & --\\
\quad with N-best alternatives & 13.69 & $-0.12$ [$-0.34$, $+0.08$]\\
\quad with low-confidence marks & 13.71 & $-0.10$ [$-0.45$, $+0.24$]\\
\quad with pause marks & 13.41 & $-0.41$ [$-0.72$, $-0.10$]$^\ast$\\
\quad with all three & 13.79 & $-0.02$ [$-0.42$, $+0.47$]\\
\midrule
\multicolumn{3}{l}{\emph{Streaming recognizer input}}\\
Transcript only & 16.38 & --\\
\quad with conservative editing & 17.09 & $+0.71$ [$+0.12$, $+1.39$]\\
\quad with a step-by-step procedure & 16.66 & $+0.28$ [$-0.16$, $+0.76$]\\
\quad with the procedure and 2-s chunk alignment & 16.50 & $+0.12$ [$-0.35$, $+0.58$]\\
\bottomrule
\end{tabular}}
\end{table}
\begin{table}[t]
\centering
\caption{VSR WER (\%) on LRS3 test. LLM: uses an LLM. Published values except ours. LP-Conformer is trained on 100,000\,h of non-public data.}
\label{tab:lrs3-vsr}
\footnotesize
\setlength{\tabcolsep}{3pt}
\resizebox{\columnwidth}{!}{%
\begin{tabular}{lccccc>{\columncolor{oursbg}}c>{\columncolor{oursbg}}c}
\toprule
& Auto-AVSR & LP-Conf. & DLLM-VSR & VALLR & USR2.0 & Ours & Ours\\
& \cite{ma2023autoavsr} & \cite{chang2024lpconformer} & \cite{yeo2026dllmvsr} & \cite{thomas2025vallr} & \cite{haliassos2026usr2} & no LLM & LLM\\
\midrule
LLM & \xmark & \xmark & \cmark & \cmark & \xmark & \xmark & \cmark\\
WER $\downarrow$ & 19.1 & 12.8 & 19.4 & 18.7 & 17.6 & 18.12 & 15.53\\
\bottomrule
\end{tabular}}
\end{table}
\noindent\textbf{Answer: Passage context. On one-minute speech, the window decodes drive the gain.}

\textbf{Evaluation protocol.}
We vary the offline LLM input on 30 AVOLA-360 development clips and score the text before synthesis (Table~\ref{tab:prompt-ablation}). We also test whether the LRS3 gain relies on the LLM having read its online transcripts (Sec.~\ref{sec:supp-memorization}).

\textbf{Results.}
Window decodes (Sec.~\ref{sec:method}) give the gain. They lower WER by 1.67 points over the transcript alone ([$-2.37$, $-1.01$]), whereas the evidence that generative error correction usually adds~\cite{chen2023hyporadise,ma2023canllm} brings no reliable gain on top of them. N-best alternatives, low-confidence marks, and pause marks stay within the CI of zero, and the gain of pause marks does not hold on 60 held-out clips ($+0.06$ [$-0.15$, $+0.26$]). Instructions do not help either, and asking for conservative edits even raises WER ($+0.71$). Nor does the gain depend on one model, as three LLMs from two providers reach 12.70--13.09\% WER (Sec.~\ref{sec:supp-prompt}).

Short utterances lack this context, so the N-best candidates take over. On LRS3 they are the main source ($-1.63$ points) and a task-specific description helps ($+0.83$ points), in line with prior findings~\cite{yang2023tap}. The corrected text reaches 15.53\% WER, below the LLM-based recognizers DLLM-VSR and VALLR (Table~\ref{tab:lrs3-vsr}). Most of this gain comes from recovering words that the recognizer had among its hypotheses but ranked too low, not from free generation. Even if every correct word the LLM adds from outside the five hypotheses it sees counted as an error, WER would be 16.19\%, so such words account for at most 0.66 of the 2.59 points gained over the recognizer alone. Nor does the gain rely on the LLM having read LRS3, since new text written to match LRS3 is corrected at least as well (57\% vs.\ 48\% of synthetic errors removed, Sec.~\ref{sec:supp-memorization}).

\section{Limitations \& Societal Impact}
\label{sec:limitations}
AVOLA-360 contains English speech spoken aloud, whereas a user of a communication aid may only mouth the words without sound, and other languages remain untested. Our content measures rely on an LLM judge, so their values may shift with the judge model (remaining weaknesses in Sec.~\ref{sec:supp-mixed}). C3LS calls a hosted LLM whose latency and version are outside our control, so its results may change as the service is updated. Processing each 2-s chunk within 2\,s shows that the cascade keeps up with the input, but the speaker-to-listener delay also includes the 1-s lookahead, the chunk wait, capture, and playback, and depends on the device, which we leave to future work. Like audio and visual deepfakes~\cite{rossler2019faceforensics,todisco2019asvspoof}, L2S could voice a person's speech without consent, and its LLM could be used to change what the person said on purpose~\cite{fried2019textbased,cai2022lavdf}. We release the benchmark in a reproducible form, with its reference transcripts and metadata, together with the content measures and our code (Sec.~\ref{sec:supp-limitations}). LLM correction can also make errors fluent but wrong, so a communication aid should let its user check the text before it is spoken to a listener.

\section{Conclusion}
To close the gap between L2S evaluation and its applications, we introduced AVOLA-360, 360 one-minute videos of presentations, monologues, and dialogues. Because WER scores only the surface form of words, we also proposed three content measures for fidelity, coherence, and fluency, each tracking its own kind of error better than existing measures. To recover the intended content from ambiguous lip motion, we proposed C3LS, in which an LLM corrects the recognized text in context, offline and in streaming. On AVOLA-360, C3LS clearly reduces content errors over existing systems and is rated more natural, especially in dialogues. One-minute evaluation matters, since the content measures explain naturalness beyond WER only on one-minute speech and short clips understate the gain of context-aware correction. We hope that AVOLA-360, its measures, and C3LS move L2S toward its applications, where what counts is what a listener understands.

{\small
\bibliographystyle{references}
\bibliography{main}
}
\clearpage
\ifmainmode\startdiscard\fi
\ifsuppmode\stopdiscard\fi
\clearpage
\setcounter{page}{1}
\appendix
\renewcommand{\topfraction}{0.9}\renewcommand{\bottomfraction}{0.8}\renewcommand{\textfraction}{0.07}
\renewcommand{\floatpagefraction}{0.8}\renewcommand{\dbltopfraction}{0.9}\renewcommand{\dblfloatpagefraction}{0.5}
\setcounter{topnumber}{3}\setcounter{bottomnumber}{2}\setcounter{totalnumber}{5}\setcounter{dbltopnumber}{2}
\setcounter{figure}{0}
\setcounter{table}{0}
\setcounter{equation}{0}
\renewcommand{\thefigure}{S\arabic{figure}}
\renewcommand{\thetable}{S\arabic{table}}
\renewcommand{\theequation}{S\arabic{equation}}
\newpage
\twocolumn[{%
\centering
{\Large\textbf{\thetitle}\\[0.5em]Supplementary Material\\[1.0em]}
\begin{minipage}{\textwidth}
\small
\textbf{How to use this supplement.} Each row below names a part of the main paper and the section here that supports it. Sections A--K keep the letters that the main paper cites. Sections L--P add material that the main paper does not cite, starting with generated outputs of every system (Sec.~\ref{sec:supp-examples}). The findings of the supplement are summarized below the table.\par\vspace{4pt}
\footnotesize
\setlength{\tabcolsep}{5pt}
\renewcommand{\arraystretch}{1.08}
\begin{tabular}{@{}p{0.20\textwidth}p{0.66\textwidth}c@{}}
\toprule
Main paper & What the supplement adds & Sec.\\
\midrule
Fig.~\ref{fig:teaser}, Fig.~\ref{fig:pipeline} & Image credits and licenses & \ref{sec:supp-credits}\\
Benchmark (Sec.~\ref{sec:benchmark}) & Sources, construction gates, independence from VSR/L2S training data, reference transcripts, standardized inputs, S3 scoring, AVOLA-short, statistics, limitations & \ref{sec:supp-benchmark}\\
Evaluation (Sec.~\ref{sec:evaluation}) & Existing content measures compared, exact definitions of Fi, C, and Fl, acoustic and sync measures, choice of the ASR & \ref{sec:supp-eval}\\
Measure validity (Sec.~\ref{sec:exp-metrics}) & Construction of the mixed-edit test, edit examples, the same errors in real outputs, full results for 15 measures & \ref{sec:supp-mixed}\\
User study (Secs.~\ref{sec:exp-l2s}, \ref{sec:exp-perception}) & Procedure, mixed-model analysis, adjusted means, contrasts, variance explained by WER and our measures & \ref{sec:supp-user}\\
Setup (Sec.~\ref{sec:exp-setup}) & Regimes, window selection for every system, LRS3 protocol, reference voice, systems not evaluated & \ref{sec:supp-exp}\\
\midrule
\multicolumn{3}{@{}l}{\emph{C3LS components (Sec.~\ref{sec:method}), located in the pipeline by Fig.~\ref{fig:supp-method-map}}}\\
LLM correction & Prompt ablations, model choice, full prompt texts & \ref{sec:supp-prompt}\\
LLM on LRS3 (Sec.~\ref{sec:exp-prompt}) & Check whether the LLM gains from having read the LRS3 transcripts & \ref{sec:supp-memorization}\\
LTTS & Architecture, objective, data, lip-motion ablation, training runs, high-band filling & \ref{sec:supp-cpre}\\
Lip motion & Landmark extractor distilled from Sapiens2 & \ref{sec:supp-lipdit}\\
Streaming & Recognizer acceleration, few-step synthesis (NFE), real-time operation and latency & \ref{sec:supp-method}\\
\midrule
\multicolumn{3}{@{}l}{\emph{Not cited in the main paper}}\\
-- & Generated outputs of every system on one clip per setting & \ref{sec:supp-examples}\\
-- & Comparison with five other L2S systems under the main protocol & \ref{sec:supp-other-l2s}\\
-- & Voice control with the reference clip & \ref{sec:supp-refvoice}\\
-- & Example of the speaker activity used for S3 scoring & \ref{sec:supp-s3-activity}\\
-- & Results of Table~\ref{tab:main-results} by speaking setting & \ref{sec:supp-by-setting}\\
\bottomrule
\end{tabular}
\end{minipage}
\vspace{1.2em}
}]

\section*{Findings at a glance}
The main findings of the paper and this supplement, grouped by theme. Each states its scope and the section that supports it.
\par\smallskip\noindent\emph{System design shapes content errors, and WER alone misses them.}
\begin{enumerate}\setlength{\itemsep}{1pt}\setcounter{enumi}{0}
\item \textbf{Passing through text makes the best use of the recognizer and the speech generator.} Direct video-to-speech systems make the most errors, AV-HuBERT features cut WER, Fi, and C to about half, and text-based systems make the fewest content errors, on AVOLA-360 and LRS3 alike (Table~\ref{tab:supp-families}, Fig.~\ref{fig:supp-families}).
\item \textbf{At the same WER, text-based systems make errors that are easier to follow.} LipVoicer and DiVISe both reach 23\% WER offline, with C 3.35 against 5.42 (Fig.~\ref{fig:supp-families}).
\item \textbf{With the same visual encoder, the content is the same and only the sound differs.} The four systems on AV-HuBERT features lie at 22.4--25.3\% WER but 2.19--2.93 UTMOS (Sec.~\ref{sec:supp-other-l2s}).
\item \textbf{L2S outputs make meaning-changing errors that WER counts like harmless ones.} Every system flips negations, swaps pronouns, and changes tense two to seven times as often as the original audio, and WER charges each like a spacing variant (Table~\ref{tab:supp-real-errors}).
\item \textbf{Content errors explain listener ratings on one-minute speech, not on short clips.} On presentations and monologues, our measures explain 11.6\% of the variance of naturalness against 7.1\% for WER and add to it significantly, whereas on LRS3 they add nothing (Table~\ref{tab:supp-user-explain}).
\end{enumerate}
\par\smallskip\noindent\emph{Short-utterance benchmarks hide long-form behavior.}
\begin{enumerate}\setlength{\itemsep}{1pt}\setcounter{enumi}{5}
\item \textbf{LRS2 and LRS3 test items are short and differ in what a unit is.} 95\% last under 3.0\,s and 5.7\,s, and 50\% of LRS2 items are complete sentences against 91\% of LRS3 items (Fig.~\ref{fig:supp-stats}).
\item \textbf{Short-utterance L2S models need lookahead and past context on long video.} 1\,s of lookahead lowers their WER by 1.8--5.6 points and the first 2\,s of context by 5.5--10.8, while context beyond 6\,s adds about one point at most (Table~\ref{tab:supp-baseline-window}).
\end{enumerate}
\par\smallskip\noindent\emph{Speaking settings behave differently.}
\begin{enumerate}\setlength{\itemsep}{1pt}\setcounter{enumi}{7}
\item \textbf{Dialogues raise WER but not content errors.} From monologues to dialogues, our WER rises by 8.3 points offline while Fi-loss stays and C falls, so much of the extra WER leaves the content intact (Sec.~\ref{sec:supp-by-setting}).
\item \textbf{One setting would rank the systems differently.} LipVoicer has the lowest WER of the three baselines on presentations and monologues but the highest on dialogues (Sec.~\ref{sec:supp-by-setting}).
\item \textbf{Knowledge of language helps most on prepared speech.} Offline, the WER advantage of AlignDiT over the best direct system shrinks from 36\% on presentations to 18\% on dialogues (Table~\ref{tab:supp-by-setting}).
\item \textbf{The streaming LLM helps least in dialogues.} It keeps 13\% of its offline WER gain there against 55\% on presentations, which suggests that dialogues need longer and later context than 10\,s of past text and 1\,s of lookahead (Sec.~\ref{sec:supp-by-setting}).
\end{enumerate}
\par\smallskip\noindent\emph{LLM correction is effective, and why.}
\begin{enumerate}\setlength{\itemsep}{1pt}\setcounter{enumi}{11}
\item \textbf{The LLM correction works better with more context.} It removes 70\% of C on one-minute passages against 47\% on single sentences, and the overlapping window decodes lower WER by a further 1.7 points (Tables~\ref{tab:length} and~\ref{tab:supp-ours-offline}b).
\item \textbf{The LLM gains from seeing each passage decoded several times, not from extra marks or instructions.} A majority vote over the same decodes gains less than half as much, and N-best lists, confidence or pause marks, and step-by-step or conservative instructions do not help (Tables~\ref{tab:supp-llm-repeat} and~\ref{tab:prompt-ablation}).
\item \textbf{The LLM mostly chooses among the recognizer's candidates rather than writing new words.} On LRS3, 77\% of the correct words that the LLM adds to the best hypothesis already appear in the five hypotheses it is shown (Sec.~\ref{sec:supp-memorization}).
\item \textbf{The correction is stable across calls and frontier LLMs, but needs a strong LLM.} Repeated calls and two other frontier LLMs stay within 0.4 points of WER, whereas an open-weight 35B model removes a quarter to a third as many errors (Table~\ref{tab:supp-llm-repeat}).
\item \textbf{We find no sign that the LRS3 gain comes from memorization.} With identical synthetic recognizer errors, LRS3-style text written after the LLM's knowledge cutoff is corrected at least as well as LRS3 itself (Sec.~\ref{sec:supp-memorization}, Table~\ref{tab:supp-memorization}).
\item \textbf{A cascade with a hosted frontier LLM can run in real time.} Calling the LLM over the network in every 2-s window, C3LS runs at RTF 0.56 on one H200 GPU and keeps pace with the video in 347 of 360 clips (Table~\ref{tab:supp-latency}).
\end{enumerate}
\par\smallskip\noindent\emph{Practical notes for building long-form L2S.}
\begin{enumerate}\setlength{\itemsep}{1pt}\setcounter{enumi}{17}
\item \textbf{The lip motion decides when the words are spoken.} Without it, LTTS loses synchronization (LSE-C 7.43 to 0.53) and its WER doubles, and the motion of another clip moves the speech to the wrong times, which is worse than no motion (Table~\ref{tab:supp-lipabl}).
\item \textbf{One-minute generated speech breaks Whisper as an evaluator.} Whisper large-v3 loops on 40 of 2,159 clips (up to 309 inserted words), enough to hide the LLM effect, whereas CTC and TDT recognizers never loop (Table~\ref{tab:supp-asr}).
\item \textbf{USR2.0 needs neither a wide beam nor its CTC score outside dialogue.} Beam 5 stays within 0.02 points of beam 40 and greedy decoding within 0.8, at 1/21 and 1/32 of the RTF (Table~\ref{tab:supp-vsr-speed}).
\item \textbf{A 24-kHz vocoder needs the empty high band of 16-kHz training audio filled.} Filling the empty 8--12\,kHz Mel bins raises UTMOS by about 1.1, for real speech and LTTS alike (Table~\ref{tab:supp-highband}).
\item \textbf{Four-step synthesis works with Reflow and an adversarial loss.} It scores 0.25 UTMOS above Reflow alone and 0.88 above the teacher, and some outputs exceed the original LRS3 audio, so UTMOS alone cannot compare a system with real speech (Sec.~\ref{sec:supp-nfe}).
\item \textbf{A fast lip-landmark extractor must model time.} Frame-level students fail on the error tail, mouth motion, and jitter, whereas a clip-level video transformer passes every criterion at 3,346 frames/s (Table~\ref{tab:supp-lipdit}).
\end{enumerate}

\section{Image Credits}
\label{sec:supp-credits}
Figs.~\ref{fig:teaser} and~\ref{fig:pipeline} show frames from the following benchmark sources, cropped and resized. Fig.~\ref{fig:pipeline} shows the standardized input of S1-100.
\begin{itemize}\setlength{\itemsep}{0pt}
\item S1-100, \emph{Prime Minister Trudeau's message on Christmas -- 2022} by Justin Trudeau -- Prime Minister of Canada, via Wikimedia Commons (CC BY 3.0).
\item S2-101, \emph{IETF and Internet Hall of Fame 2013 -- John Perry Barlow} by ImaginingtheInternet, via Wikimedia Commons (CC BY 3.0).
\item S2-104, \emph{N1 Fitness Podcast 131} by Marcus Sidhu -- N1Fitness, via Wikimedia Commons (CC BY 3.0).
\item S3-020 with its conversation partner, from Seamless Interaction~\cite{agrawal2025seamless} (CC BY-NC 4.0).
\end{itemize}
Icons in Fig.~\ref{fig:teaser} are from Lucide (ISC license). The voice-loss use case is drawn as an illustration rather than a photo, so that no real person is presented as having lost their voice.
Third-party images and icons are excluded from the CC BY 4.0 license of this article and remain subject to their respective original licenses.

\section{AVOLA-360 Details}
\label{sec:supp-benchmark}
This section details the benchmark of Sec.~\ref{sec:benchmark}.
\begin{itemize}\setlength{\itemsep}{0pt}
\item Where the clips come from and how they were selected (\ref{sec:supp-sources}, \ref{sec:supp-construction}).
\item Why they do not overlap common VSR and L2S training data (\ref{sec:supp-independence}).
\item What the references contain and what every system receives as input (\ref{sec:supp-transcripts}--\ref{sec:supp-s3}).
\item The short subset, the statistics, and the limitations (\ref{sec:supp-short}--\ref{sec:supp-limitations}).
\end{itemize}

\subsection{Sources and Composition}
\label{sec:supp-sources}
AVOLA-360 has 360 clips of 60.0\,s, 120 per setting (1,500 frames at 25\,fps, 6.0\,h in total). Each clip is one contiguous interval of one source video, and no person appears in more than one clip. Table~\ref{tab:supp-sources} lists the sources. The settings name the observed speaking style (S1 presentation, S2 monologue, S3 dialogue) and do not claim whether a speaker used a script. Because the settings come from different sources, we report them separately and do not treat them as samples of one population.

\begin{table}[t]
  \centering
  \caption{Sources of AVOLA-360 clips per setting.}
  \label{tab:supp-sources}
  \small
  \setlength{\tabcolsep}{4pt}
  \begin{tabular}{@{}lrrrl@{}}
    \toprule
    Source & S1 & S2 & S3 & Distributed as \\
    \midrule
    HDTF~\cite{hdtf2021} & 96 & 1 & -- & YouTube ID, times \\
    CMU-MOSEI~\cite{zadeh2018mosei} & 18 & 107 & -- & YouTube ID, times \\
    Wikimedia Commons\textsuperscript{b} & 5 & 4 & -- & per-file license \\
    MIT OpenCourseWare\textsuperscript{a} & -- & 7 & -- & YouTube ID, times \\
    Internet Archive (other) & -- & 1 & -- & YouTube ID, times \\
    White House archive & 1 & -- & -- & YouTube ID, times \\
    Seamless Interaction~\cite{agrawal2025seamless} & -- & -- & 120 & CC BY-NC 4.0 \\
    \midrule
    Total & 120 & 120 & 120 & \\
    \bottomrule
  \end{tabular}\\[2pt]
  {\footnotesize \textsuperscript{a}All seven are also available from the Internet Archive. \textsuperscript{b}Eight of the nine use the YouTube version of the Commons file, and S1-097 the Commons original.}
\end{table}

\subsection{Construction}
\label{sec:supp-construction}
\begin{figure*}[t]
  \centering
  \includegraphics[width=\textwidth]{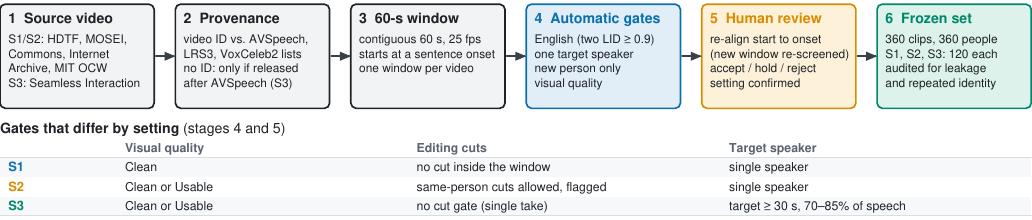}
  \caption{Construction of AVOLA-360. Top, the stages shared by all settings, from source video to the frozen set. Bottom, the gates that differ by setting.}
  \label{fig:supp-construction}
\end{figure*}

Every clip passed automatic gates and then a human review (Fig.~\ref{fig:supp-construction}). A candidate is a contiguous 60-s window that starts at a sentence onset, with one window per source video.

\paragraph{Automatic gates.}
\begin{itemize}\setlength{\itemsep}{0pt}
\item \emph{Language.} In each 10-s window, Whisper large-v3 and VoxLingua107 both give English with probability ${\geq}0.9$. For S3, Whisper checks two 30-s windows of the target's audio.
\item \emph{Speaker.} S1 and S2 have a single on-screen speaker (diarization, voice activity, speaker embeddings, and active-speaker detection). In S3, the target speaks for at least 30\,s, which is 70--85\% of all speech in the window.
\item \emph{Identity.} The person matches nobody already accepted (Sec.~\ref{sec:supp-independence}), and the same face is present in every second.
\item \emph{Visual quality.} Mouth width, landmark confidence, head pose, sharpness, and tracking jitter are compared with 13 clips that a researcher judged clean. Each clip is labeled Clean, Usable, Uncertain, or Unusable. S1 requires Clean, and S2 and S3 accept Clean or Usable.
\end{itemize}
A gate that cannot decide sends the candidate to a person. A failed identity check is final, and no other window of the same video is tried.

\paragraph{Screening with VSR word error (S2 and S3).} Some S2 and S3 videos with poor visual quality or unreliable face detection passed the automatic gates. To drop them early, screeners also looked at the word error of a VSR model. It served only as a hint, and a person reviewed every candidate, so no clip was selected by word error alone.

\paragraph{Human review.} A reviewer moves the start of each window to a sentence onset, and a moved window passes all gates again as a new candidate. The reviewer then accepts, holds, or rejects the clip and confirms its setting. Accepted clips are registered with checksums of the source, the interval, and the review record, and the set was frozen on 2026-11-04.

\subsection{Independence from VSR and L2S Training Data}
\label{sec:supp-independence}
\begin{figure}[t]
  \centering
  \includegraphics[width=\columnwidth]{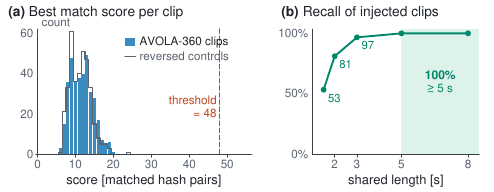}
  \caption{Audio-fingerprint check against LRS2, LRS3, and VoxCeleb2. No AVOLA-360 clip comes close to the threshold, which finds every shared segment of 5\,s or longer. (a)~Best match score of each clip and of its time-reversed control. The threshold is twice the highest control. (b)~Share of inserted corpus utterances found at the threshold, by length of the shared segment (90 per length).}
  \label{fig:supp-leak}
\end{figure}

No AVOLA-360 recording was found in the training corpora of the evaluated models, and no person appears twice. USR2.0 is trained on LRS2, LRS3, VoxCeleb2, and AVSpeech, and the evaluated L2S systems on LRS2 or LRS3. Three checks cover these corpora.
\begin{itemize}\setlength{\itemsep}{0pt}
\item \textbf{Video IDs.} None of the 240 S1/S2 YouTube IDs is in the AVSpeech (294,090), LRS3 (5,502), or VoxCeleb2 (149,791) ID lists. Every S1/S2 clip has a YouTube ID, including S1-097, whose YouTube version was no longer available at download and which was taken from the Commons original.
\item \textbf{Audio fingerprints.} No clip comes close to the match threshold (highest score 20 against 48, Fig.~\ref{fig:supp-leak}a). We match the 60-s audio of every clip against all 1.6\,M utterances (3,114\,h) of LRS2, LRS3, and VoxCeleb2 with a landmark-hash fingerprint (8\,kHz, 64-ms window, 16-ms hop). The threshold is twice the highest score of time-reversed copies of the 360 clips, which share no audio with any corpus. The check finds every shared segment of 5\,s or longer at the correct file and offset, which we measured by inserting 90 corpus utterances per length into benchmark clips and re-encoding them as AAC at 96\,kbps (Fig.~\ref{fig:supp-leak}b).
\item \textbf{Release date.} The 120 S3 clips have no YouTube ID and come from a corpus released in 2025, after AVSpeech was collected.
\end{itemize}

\paragraph{Identity.} No two clips show the same person. Each clip is described by three fixed-seed face frames (YuNet detection, SFace embeddings), and a pair is scored by the highest of the nine cosine similarities. No pair out of 64,620 exceeds the same-person threshold of 0.4663, and a person checked the eight pairs between 0.4263 and 0.4663 and found different people in each.

\paragraph{Limits.} These checks are documented precautions, not proof of complete independence. They miss re-uploads under another ID whose audio was heavily altered, and the ID lists describe released corpora rather than the exact training history of a checkpoint. Face matching can also miss a person whose appearance changed greatly.

\subsection{Reference Transcripts}
\label{sec:supp-transcripts}
The references are verbatim human transcripts of 56,777 words. Annotators transcribe each clip in three consecutive 20-s units (1,080 units) in a web tool, correcting a draft while watching the clip. The draft is an ASR transcript for S1/S2 and the corpus transcript of the target speaker for S3. A second annotator, who did not do the first pass, rechecked 501 units (S1 309, S2 72, S3 120) against the audio and video.

\paragraph{Transcription rules.}
\begin{itemize}\setlength{\itemsep}{0pt}
\item Repairs, repetitions, and fillers are kept, and fillers are written as \emph{oh}, \emph{ah}, \emph{uh}, or \emph{um}.
\item Grammar is not corrected, nothing is added, and inaudible words are not guessed.
\item Numbers are written as spoken words, and contractions stay as heard (\emph{gonna}).
\item There is no punctuation or casing. Laughter is not written, but words spoken while laughing are.
\item A word at a unit boundary is written once.
\item In S3, only the on-screen speaker is transcribed, and partner speech left in the draft is deleted. For display only, S3 clips are shown with a face-centered crop and loudness normalization.
\end{itemize}

\paragraph{Curation.} A researcher then applied five rules in order, each changing only the characters it targets.
(i)~Stray commas and periods are removed.
(ii)~38 words that the VSR vocabulary cannot represent (quotes, hyphenated compounds, fragments) are fixed.
(iii)~18 remaining numbers are written as spoken.
(iv)~Stretched fillers are merged (\emph{umm} $\rightarrow$ \emph{um}).
(v)~41 other interjections are decided one by one, and \emph{wow}, \emph{gosh}, and \emph{oops} are kept as words.
The result contains only letters and apostrophes. We also release a filler-free version (56,369 words) that drops \emph{um}, \emph{uh}, and \emph{ah} and keeps \emph{oh}, because \emph{oh} carries meaning and is the only filler USR2.0 produces.

\paragraph{Normalization for scoring.} WER and CER (Tables~\ref{tab:main-results} and~\ref{tab:lrs3}) compare the curated AVOLA-360 references, or the LRS3 test transcripts, with the ASR output after the same normalization of both texts. It expands numbers to words, upper-cases the text, removes punctuation except word-internal apostrophes, splits hyphens, and removes \emph{hmm}, \emph{mm}, \emph{mhm}, \emph{mmm}, \emph{uh}, and \emph{um}. It therefore differs from the released filler-free version, for example in keeping \emph{ah}.

\subsection{Standardized Inputs}
\label{sec:supp-inputs}
Every system receives the same 512$\times$512, 25-fps view of the speaker, and recognition from this view is as accurate as from the source. The view is built offline as if a camera had filmed the face, neck, and shoulders.
\begin{itemize}\setlength{\itemsep}{0pt}
\item The face is chosen by temporal continuity rather than by size, and the camera stays still or pans slowly.
\item After an editing cut, the new shot keeps the previous face size and position (15 cuts in 7 clips).
\item Burned-in subtitles in 31 clips are painted over outside the mouth region.
\item The 96$\times$96 mouth stream for VSR and the 128$\times$128 face stream for lip motion are cut from this view, not from the source.
\end{itemize}
On 60 clips, the WER from this view is 22.37\% against 22.14\% from mouth crops of the source (per-clip difference $+0.20$ points, 95\% CI $[-0.34, +0.75]$). Building the view is not counted in runtime, and all later processing is.

\paragraph{Audio.} The released audio is mono, with loudness normalized on the target's speaking intervals to about $-27$\,LUFS (BS.1770, true peak at most $-1$\,dBTP). For transcribing the original audio (GT rows), the whole clip is resampled to 16\,kHz mono and normalized to $-27$\,LUFS with a $-1$\,dBFS peak limit. The perceptual and synchronization measures do not use this ASR preprocessing.

\subsection{Dialogue Clips (S3)}
\label{sec:supp-s3}
The original S3 audio also contains the off-screen partner, whereas the reference covers only the target. The GT rows of Table~\ref{tab:main-results} therefore score transcript-based measures (WER, CER, Fi, C) on the target's speech only, and the perceptual and synchronization measures on the full audio.
\begin{itemize}\setlength{\itemsep}{0pt}
\item \emph{Masking.} Outside the target's intervals from the official voice-activity metadata of Seamless Interaction, the audio is replaced by silence. This keeps the 60-s time axis, and no padding is added at the boundaries (example in Fig.~\ref{fig:supp-s3-activity}).
\item \emph{Effect.} The GT WER falls from 26.92\% to 6.06\% on S3, and from 9.99\% to 3.56\% over all 360 clips. Insertions in S3 fall from 4,069 to 296 words, while deletions rise from 268 to 527.
\item \emph{Coverage.} The kept intervals cover a median of 68\% of each S3 clip (minimum 50\%), or 40.9\,s.
\end{itemize}
Masking reduces partner speech but does not remove all transcript errors, because partner speech that overlaps the target remains and interval boundaries can cut words. The activity metadata are estimates rather than independently validated speech boundaries.

\subsection{Short Subset (AVOLA-short)}
\label{sec:supp-short}
AVOLA-short has 827 single-sentence segments cut from the same clips (S1 377, S2 209, S3 241, from 279 clips, 46.7\,min in total). It allows comparison with utterance-level benchmarks on the same speakers and recordings. The segments last a median of 3.32\,s (0.76--6.00\,s) with 9 words (3--20), and 764 of them do not overlap one another. They are longer than LRS3 test items (median 1.88\,s, 6 words), mainly because sentences in our sources are longer and short segments rarely have silence at both ends. We did not resample the full set to match LRS3, and a length-matched subset is defined below (distributions in Fig.~\ref{fig:supp-stats}).

\paragraph{Cutting.} Reference words are aligned to the audio with the Montreal Forced Aligner (beam 100, median error 20\,ms at both ends on 34 hand-marked lip boundaries). A segment is kept if it
(i)~is one complete sentence of 3--20 words,
(ii)~lasts at most 6\,s including margins,
(iii)~does not touch either end of the clip,
(iv)~has at least 0.1\,s of silence before and after it, and
(v)~has first and last words of at least 0.1\,s with no merged alignment.
Segments keep 0.15\,s before and 0.12\,s after the speech (at most half of the neighboring silence) and are cut on frame boundaries without re-encoding, so that no word is cut at either end. Inputs are the same streams as in Sec.~\ref{sec:supp-inputs}, and the reference is the curated transcript.

\paragraph{Length-matched subset (Table~\ref{tab:length}).} To compare AVOLA-short with LRS3 at equal length, we draw 425 segments from each so that their durations follow the same distribution. The pools are the non-overlapping S1 and S2 segments of at most 6\,s (543) and the LRS3 test utterances of at most 6\,s (1,288). Durations are binned at $[0,1)$\,s and then in 0.5-s steps up to 6\,s, and each bin takes the smaller of the two counts from both sides, cycling over source clips or videos in a seeded random order (seed 20261115). Both subsets then have a mean duration of 3.33\,s. The AVOLA side covers 176 source clips (S1 269, S2 156 segments). The full AVOLA-short set itself was not resampled.

\paragraph{Reading Table~\ref{tab:length}.} One minute widens the gaps between systems, and Table~\ref{tab:length} should be read for these gaps at each length rather than for one system across lengths. Every score is lower at one minute, but a score per 100 words need not mean the same on a 9-word segment as on a 150-word passage, because the measures are averaged over items, a single error weighs more in a short item, and the ASR and the judges see less context. A shift of the measurement common to all systems does not widen the gaps between them.
\begin{itemize}\setlength{\itemsep}{0pt}
\item \emph{Ours against the best baseline.} The Fi-loss of ours with the LLM is 0.52 times that of the best baseline on LRS3, 0.51 times on AVOLA-short, and 0.27 times on the same clips at one minute. Its C is 0.42, 0.58, and 0.22 times.
\item \emph{LLM change.} Measured within each length, the LLM lowers Fi-loss and C by 30\% and 47\% on AVOLA-short and by 55\% and 70\% at one minute.
\item \emph{Listeners.} Listeners rate the three rated systems close to the original audio on LRS3 and below it on AVOLA-360 (Table~\ref{tab:supp-user-contrasts}).
\end{itemize}
Short items therefore hide differences between systems. We do not read Table~\ref{tab:length} as showing that a system makes fewer or more errors at one length than at another.

\subsection{Statistics}
\label{sec:supp-stats}
\begin{figure*}[t]
  \centering
  \includegraphics[width=\textwidth]{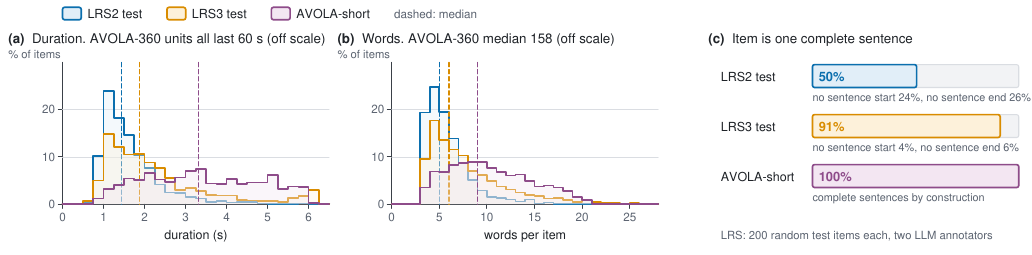}
  \caption{What an evaluation unit is in LRS2/LRS3 test and AVOLA-short. LRS2 and LRS3 items are short and skewed toward 1--2\,s, and half of the LRS2 items are not complete sentences. (a)~Duration and (b)~words per item, as the share of items per bin, with medians dashed. AVOLA-360 units are 60-s passages far off scale. (c)~Share of items that are one complete sentence, from 200 random test items per corpus labeled by two LLM annotators (agreement 99.5\%). AVOLA-short segments are complete sentences by construction (Sec.~\ref{sec:supp-short}).}
  \label{fig:supp-stats}
\end{figure*}

Fig.~\ref{fig:supp-stats} shows the distributions behind the medians of Table~\ref{tab:benchmark}. Every AVOLA-360 item lasts 60\,s, whereas 95\% of LRS2 and LRS3 test items are shorter than 3.0\,s and 5.7\,s. A single 2-s commit of the streaming protocol already carries 5.3 words on average, about as many as a whole LRS2 test item (5.4).

\paragraph{Sentence units.} An LRS3 test item is usually one complete sentence, but an LRS2 item often is not (91\% against 50\%, Fig.~\ref{fig:supp-stats}c). Two LLM annotators labeled 200 random test items per corpus, blind to the corpus, for whether each starts and ends at a sentence boundary, and they agree on 99.5\% of the items. LRS2 items look like subtitle lines. 24\% do not start at a sentence start and 26\% do not end at a sentence end, independently of length. The few LRS3 items that stop mid-sentence are mostly long ones (73\% of them last at least 5.5\,s), which suggests sentences cut at about 6\,s. AVOLA-short keeps only complete sentences (Sec.~\ref{sec:supp-short}).

\paragraph{Columns of Table~\ref{tab:benchmark}.}
\begin{itemize}\setlength{\itemsep}{0pt}
\item \emph{Duration} and \emph{words per item} are medians, and \emph{Videos} counts distinct source videos.
\item \emph{Speaking} is the median share of a passage in which the target speaks, from the forced alignment of the reference (119 of the 120 S3 clips).
\item \emph{Fillers} counts transcribed \emph{um}, \emph{uh}, and \emph{ah} per 100 words.
\item \emph{Types@6k} counts distinct words in 6,000 random tokens, averaged over 50 draws. It ranges from 1,161 (S3) to 1,868 (S1), against 1,461--1,583 for LRS2/LRS3.
\item \emph{Speakers} for LRS2 and LRS3 is estimated, because these corpora do not annotate identity (next paragraph).
\end{itemize}

\paragraph{Speakers in LRS2 and LRS3.} The counts are 449 speakers for LRS2 and 401 for LRS3, using the face models of the identity check (Sec.~\ref{sec:supp-independence}). Each test clip is described by the mean SFace embedding of YuNet faces (confidence ${\geq}0.9$, at least 40\,px) in every second frame, and clips are grouped by average-linkage clustering at the same-person threshold of 0.4663. Single and complete linkage give 428--466 and 371--406. LRS2 has more speakers than videos because one BBC program shows several people (189 videos contain two or more). Clips of the same LRS3 talk fall into one cluster in 99.3\% of cases. The threshold was set on our high-resolution clips and not recalibrated for the smaller LRS faces, so the counts are estimates.

\paragraph{Vocabulary coverage.} AVOLA-360 has more words outside the LRS3 training vocabulary (433\,h) commonly used to train VSR. Out-of-vocabulary tokens are 1.13\%, 0.51\%, and 0.38\% for S1, S2, and S3 (0.67\% overall), against 0.45\% and 0.16\% for the LRS2 and LRS3 test sets.

\paragraph{Fillers and pauses.} S2 and S3 contain 205 and 203 transcribed fillers in 55 and 76 clips (222 \emph{uh}, 184 \emph{um}, 2 \emph{ah} in total). None are transcribed in S1 or in the LRS2/LRS3 test transcripts. These counts partly reflect transcription conventions and are not an acoustic count of all hesitations. The median longest target pause is 0.98\,s, 1.0\,s, and 5.0\,s in S1, S2, and S3.

\subsection{Limitations, Release, and Rights}
\label{sec:supp-limitations}
\paragraph{Setting labels.} Annotators' own labels agree with the assigned setting for 117/120 (S1), 93/120 (S2), and 106/120 (S3) clips. They labeled each S1/S2 unit as scripted or not and each S3 clip as dialogue or not. A researcher re-examined all 44 disagreements and kept the assigned setting in every case.
\paragraph{Uncontrolled factors.} Differences between settings are stratified observations, not causal effects of speaking style. The settings also differ in source and recording conditions, and the shared gates and review (Sec.~\ref{sec:supp-construction}) bound quality rather than equalize it.
\paragraph{Release.} For the 239 S1/S2 clips taken from YouTube, including those from MIT OCW, the Internet Archive, and the White House archive, we release IDs, time boundaries, reference transcripts, metadata, and processing code from which the clips can be reproduced, rather than the videos. The Commons clips, including S1-097 taken from the Commons original, and the Seamless Interaction clips (CC BY-NC 4.0) follow their own licenses, with attribution.

\section{Evaluation Details}
\label{sec:supp-eval}
This section defines every measure of Sec.~\ref{sec:evaluation} exactly enough to reproduce it.
\begin{itemize}\setlength{\itemsep}{0pt}
\item What the measures assess, and which existing measures we compared (Table~\ref{tab:supp-content-metrics}).
\item How Fi, C, and Fl are computed, and how deletions are divided between them.
\item The acoustic, speaker, and synchronization measures, and the ASR that produces every scored transcript (Table~\ref{tab:supp-asr}).
\end{itemize}

\begin{table}[t]
\centering
\caption{Content measures we considered, with the error class of Fig.~\ref{fig:evaluation}a (Fi, C, or Fl) that each approximates in our mapping. Unit, what one judgment covers. Disfl., whether the measure ignores fillers and restarts on the mixed-edit test (Sec.~\ref{sec:exp-metrics}, -- not tested).}
\label{tab:supp-content-metrics}
\footnotesize
\setlength{\tabcolsep}{3.5pt}
\resizebox{\columnwidth}{!}{%
\begin{tabular}{@{}lllcc@{}}
\toprule
Measure & Compares & Approximates & Unit & Disfl.\\
\midrule
\multicolumn{5}{@{}l}{\emph{L2S}}\\
WER, CER~\cite{yemini2023lipvoicer,liu2025divise,v2sflow2024} & gen.\ vs.\ ref. & Fi & word & \xmark\\
\midrule
\multicolumn{5}{@{}l}{\emph{Long-form speech generation}}\\
SpeechBERTScore~\cite{saeki2024speechbertscore} & audio, gen.\ vs.\ ref. & Fi & whole & --\\
Sentence embedding~\cite{park2025speechssm} & gen.\ vs.\ ref. & Fi & whole & \cmark\\
Topic drift over length~\cite{park2025speechssm} & prompt vs.\ gen. & C & window & --\\
LLM pairwise preference~\cite{park2025speechssm} & two outputs & all mixed & whole & --\\
Transcript perplexity~\cite{park2025speechssm,deoliveira2026gibberish} & gen.\ only & Fl & whole & \xmark\\
\midrule
\multicolumn{5}{@{}l}{\emph{Text and ASR evaluation}}\\
BERTScore~\cite{zhang2020bertscore} & gen.\ vs.\ ref. & Fi & whole & \xmark\\
SemDist~\cite{kim2021semdist} & gen.\ vs.\ ref. & Fi & whole & \xmark\\
NLI consistency~\cite{laban2022summac,chen2023menli,phukon2025nli} & gen.\ vs.\ ref. & Fi & sentence & \cmark\\
Atomic-fact precision~\cite{min2023factscore} & gen.\ vs.\ ref. & Fi (added) & fact & \cmark\\
Dialogue contradiction~\cite{welleck2019dnli,nie2021contradiction} & gen.\ (earlier turns) & C & utterance & \cmark\\
Acceptability (CoLA)~\cite{warstadt2019cola} & gen.\ only & Fl & sentence & \xmark\\
Rubric LLM judge~\cite{liu2023geval} & gen.\ only & per rubric & whole & \cmark\\
\midrule
Ours: Fi & gen.\ vs.\ ref. & Fi & word & \cmark\\
Ours: C & gen.\ (ref.) & C & word & \cmark\\
Ours: Fl & gen.\ only & Fl & utterance & \cmark\\
\bottomrule
\end{tabular}}
\end{table}

\paragraph{What is measured.} Every measure scores the final waveform, from four views.
\begin{itemize}\setlength{\itemsep}{0pt}
\item \emph{Content.} A fixed ASR transcribes the generated audio, and WER, CER, Fi, C, and Fl score the transcript. They do not measure vocal naturalness or prosody. Scores of the text before synthesis are diagnostics only.
\item \emph{Acoustic quality} (UTMOS, DNSMOS), \emph{speaker similarity} (SECS), and \emph{audiovisual synchronization} (LSE-D, LSE-C).
\end{itemize}
Runtime is reported separately, and no measure is merged into an overall score. ASR of the original audio and a second ASR configuration show the errors that the measurement itself introduces (Table~\ref{tab:supp-asr}).

\paragraph{Text preparation.} Both transcripts are upper-cased, numbers are spelled out, punctuation is removed except word-internal apostrophes, and the filler tokens of the Whisper English normalizer (\emph{uh}, \emph{um}, \emph{hmm}, \emph{mm}, \emph{mhm}, \emph{mmm}) are deleted.

\paragraph{Fi (fidelity).} Fi counts the content words in regions where the output changes the information of the reference.
\begin{enumerate}\setlength{\itemsep}{0pt}
\item \emph{Alignment.} The reference $r$ and the output $h$ are aligned with Python difflib. A non-matching region of equal length on both sides is split into one-word substitutions, so that a harmless synonym next to a real error is judged on its own.
\item \emph{NLI judge.} \texttt{microsoft/deberta-large-mnli}~\cite{he2021deberta,williams2018mnli} compares 12 reference words on each side of the region with the same window after the replacement, $r_s$, in both directions. This gives $p_\mathrm{nli}(s)=1-\min\bigl(p_\mathrm{ent}(r\Rightarrow r_s),p_\mathrm{ent}(r_s\Rightarrow r)\bigr)$.
\item \emph{LLM judge.} Qwen3.6-35B-A3B (FP8, vLLM, temperature 0, guided JSON) sees 15 reference words on each side with the edit marked, and answers whether it keeps the same information. Synonyms, restarts, and grammar or collocation slips whose meaning is still obvious count as the same. $p_\mathrm{lm}$ is one minus the probability of \emph{true}.
\item \emph{Decision.} A region changes the information if $\tfrac12(p_\mathrm{nli}+p_\mathrm{lm})\geq0.5$. It then counts at least one content word on each non-empty side. Content words are all words outside a fixed list of English function words, and negations and numbers always count.
\end{enumerate}
Changed words on the reference side give Fi-loss and those on the output side give Fi-add, both in \% of content words as in Table~\ref{tab:main-results}.

\paragraph{C (coherence).} C counts output words that a listener cannot follow, judged on the output alone.
\begin{enumerate}\setlength{\itemsep}{0pt}
\item \emph{Candidates.} Regions with output words where the LLM judge of Fi gives $p_\mathrm{lm}\geq0.5$.
\item \emph{Judgment.} A second LLM prompt sees only the output transcript, namely up to 80 preceding words, the candidate marked, and the next four words. The candidate counts if the probability of \emph{yes} is at least 0.5.
\item \emph{Excluded.} Form errors, fillers, repetitions, topic changes the listener can follow, missing partner turns in dialogues, and disagreements with earlier statements that still fit the topic.
\end{enumerate}

\paragraph{Fl (fluency).} Fl is the expected number of utterances with a wording error per 100 words. The LLM rates the grammar, word order, and lexical choice of each utterance on a 1--5 rubric that explicitly accepts fillers, repetitions, and self-repairs. Utterances come from a punctuation-based segmenter that keeps every input word, and each is shown with one neighboring utterance on either side. The probability of each rating is read from the top-20 log-probabilities at the score position.

\paragraph{Common rules.}
\begin{itemize}\setlength{\itemsep}{0pt}
\item \emph{Reproducibility.} Every LLM request is cached by the hash of its full payload, so a score can be reproduced exactly from the cache.
\item \emph{Aggregation.} Fi, C, and Fl are computed per clip (per utterance on LRS3) and averaged over clips, whereas WER pools the errors of all clips. Because a changed region counts at least one content word on each side even when it holds only function words, Fi can exceed 100 on a very short utterance with few content words.
\item \emph{Empty output.} An empty transcript is scored, never dropped, with $\mathrm{Fi}_\mathrm{loss}=100$, $\mathrm{Fi}_\mathrm{add}=0$, and C and Fl equal to 0.
\item \emph{Development.} The measures were developed on the development split of Sec.~\ref{sec:supp-mixed} and evaluated on its test split.
\item \emph{Interpretation.} Fi, C, and Fl are defined as counts, but the values should be read as scores for comparing systems, not as exact numbers of errors. The controlled test (Sec.~\ref{sec:exp-metrics}) shows that each measure responds to its target errors and rises with their number ($r=0.60$--$0.86$), not that it detects every error, and detection is weaker on text that already contains many lip-reading errors. As in the main paper, we therefore compare systems by the order and size of their scores.
\item \emph{Fluent text is not rewarded by itself.} Fl and the final judgment of C see only the output, but the gain of the LLM correction also appears in the measures that compare with the reference (offline, Fi-loss 9.4 to 5.3 and WER 17.34\% to 13.44\%, Table~\ref{tab:main-results}). C judges only regions that the reference-based judge of Fi marks as changed, and the corrected text still has a higher Fl than the original audio (1.20 against 0.85). The corrector (GPT-6.1-sol) and the judges (Qwen3.6-35B-A3B) are different models.
\end{itemize}

\paragraph{Deletions.} Dropping content is never free, because every deleted word enters Fi-loss and WER. C judges whether the remaining output can still be followed and leaves missing content to Fi. A deletion together with replaced words lies in a region with output words and is judged by C, whereas a pure deletion has no output words and is left to Fi. This division fits L2S, which speaks along the lip motion and loses words in short pieces rather than whole sentences.
\begin{itemize}\setlength{\itemsep}{0pt}
\item 81--83\% of the purely deleted words of ours lie in spans of at most three words.
\item Spans of eight or more words cover only 0.11--0.22\% of the reference words for ours and 0.15--1.11\% for the baselines.
\item In the 120 S3 dialogues, no system except streaming LipVoicer drops a whole utterance of eight or more words, so a later mention rarely loses its antecedent.
\end{itemize}

\paragraph{Acoustic quality.} UTMOS is the UTMOS22 strong learner~\cite{saeki2022utmos} (SpeechMOS 1.2.0) on the full utterance. DNSMOS is the official non-personalized model~\cite{reddy2022dnsmos} (P.835 overall), on 9.01-s windows with a 1-s hop at 16\,kHz, averaged over valid predictions. Both are learned estimates, not human ratings.

\paragraph{Speaker similarity.} SECS is the cosine similarity of Resemblyzer 0.1.4 embeddings~\cite{resemblyzer}, after resampling to 16\,kHz, increase-only normalization toward $-30$\,dBFS, and voice-activity filtering. In Sec.~\ref{sec:supp-refvoice}, it compares an output with the reference clip given to the generator.

\paragraph{Synchronization.} LSE-D (lower is better) and LSE-C (higher is better) come from the official SyncNet-v2 with S3FD face tracks, native 224-pixel crops, 25-fps video, and 16-kHz audio~\cite{chung2016outoftime}. The $\pm15$-frame offset search can absorb a constant shift, so good LSE scores do \emph{not} establish correct absolute timing. We therefore also keep the estimated offset as a diagnostic (Table~\ref{tab:supp-lipabl} uses it). LSE is computed on the 341 clips whose face can be tracked.

\paragraph{ASR for WER.}
\label{sec:supp-asr}
All scored transcripts come from Parakeet-TDT 0.6B v2, because Whisper large-v3 loops on generated speech and hides real differences (Table~\ref{tab:supp-asr}). We compared six ASR configurations on six earlier output sets of our system (2,159 generated clips, streaming and offline, with and without the LLM) and on the original audio. Every ASR receives the whole 60-s clip at 16\,kHz, normalized to $-27$\,LUFS, without a prompt.
\begin{itemize}\setlength{\itemsep}{0pt}
\item \emph{Loops.} Whisper decodes long audio in 30-s windows conditioned on its own previous output and enters repetition loops on 40 generated clips (up to 309 inserted words in one clip, 106 clips with large-v3-turbo). The CTC and TDT models never loop.
\item \emph{Read-back.} Against the text given to LTTS, Parakeet-TDT reads the offline audio back with the lowest WER (4.36\%), and Whisper large-v3 adds 4.6 points, mostly insertions.
\item \emph{Conclusions do not depend on the ASR.} All six configurations rank our six output sets identically (Kendall $\tau=1$), and Whisper without previous-text conditioning agrees with Parakeet-TDT per clip (Spearman 0.989). With the loops, however, Whisper's intervals become too wide to detect the LLM effect at 6--2--1.
\item \emph{Original audio.} Substitutions plus deletions are about 2\% for every ASR except wav2vec2. Insertions are excluded because S3 audio also contains the partner. The reference drafts partly came from Whisper and Parakeet-TDT, which may favor these two here, but Parakeet-CTC, not used for the drafts, is equally accurate.
\end{itemize}
These output sets predate the reference-voice selection of Table~\ref{tab:main-results}, so their WERs differ from it.

\begin{table}[t]
\centering
\caption{Choice of the ASR for WER. Parakeet-TDT never loops and reads our audio back most accurately. AVOLA-360, six earlier output sets of our system (2,159 generated clips). Loops, generated clips whose transcript exceeds 1.5$\times$ the reference length. Read-back, WER (\%) of the offline audio with the LLM against the text given to LTTS. LLM effect, paired WER difference of streaming 6--2--1 with minus without the LLM (95\% CI, clip bootstrap). GT S+D, substitutions and deletions (\%) on the original audio.}
\label{tab:supp-asr}
\resizebox{\columnwidth}{!}{%
\begin{tabular}{lcccc}
\toprule
ASR & Loops $\downarrow$ & Read-back $\downarrow$ & LLM effect & GT S+D $\downarrow$\\
\midrule
Whisper large-v3 & 40 & 8.98 & $-0.63$ [$-2.79$, $+1.47$] & 2.10\\
\quad no previous-text conditioning & 1 & 4.75 & $-1.31$ [$-1.63$, $-1.01$] & 2.00\\
Whisper large-v3-turbo & 106 & 14.50 & $-0.81$ [$-6.03$, $+4.51$] & 1.82\\
\oursrow Parakeet-TDT 0.6B v2 (used) & \textbf{0} & \textbf{4.36} & $-1.39$ [$-1.69$, $-1.09$] & 1.99\\
Parakeet-CTC 1.1B & \textbf{0} & 5.25 & $-1.24$ [$-1.53$, $-0.95$] & 2.12\\
wav2vec2 large (LV-60k, 960 h) & \textbf{0} & 9.24 & $-1.23$ [$-1.55$, $-0.92$] & 7.46\\
\bottomrule
\end{tabular}}
\end{table}

\section{Mixed-Edit Test of the Content Measures}
\label{sec:supp-mixed}
This section describes how the test of Sec.~\ref{sec:exp-metrics} is built and gives its full results.

\paragraph{Idea.} The test asks whether a measure counts the errors it targets and ignores everything else, with WER held fixed. Each base text yields 10 candidates that differ only in \emph{which} edits are errors and which are harmless, so every candidate has the same number of edited words and the same WER against the base. The number of each kind of error varies independently across candidates, and fillers and restarts are added as edits that every measure should ignore.

\paragraph{Splits and base texts.} The development split has 30 AVOLA-360 clips (10 per setting) and the test split 58 other clips (S1 20, S2 20, S3 18). Each clip gives two base texts, the human reference (\emph{clean text}) and the committed text of our streaming VSR without the LLM (\emph{text with lip-reading errors}, 2--2--1 windows, WER 21\% on the test split). The test split was built with the same code and settings as the development split and frozen with checksums before scoring.

\paragraph{Edit types.} An edit replaces one word. Every type has an intended label, namely which of Fi, C, and Fl it should raise.
\begin{itemize}\setlength{\itemsep}{0pt}
\item \emph{Fi only.} Meaning substitution that still fits, negation flip that fits, tense or number change that fits, and a negation that contradicts an earlier statement. Contradictions count for Fi only, because a speaker may also change their mind, so a contradiction is not necessarily a coherence error (Sec.~\ref{sec:evaluation}).
\item \emph{C (and therefore Fi).} An out-of-place noun, and an unintroduced referent (a subject or person never mentioned before).
\item \emph{Fl only.} A grammar error, and a wrong preposition or collocation whose meaning is still clear.
\end{itemize}
Kept positions on the test split are meaning 250, negation 82, tense or number 98, contradicting negation 45, out-of-place word 211, unintroduced referent 180, grammar 187, and collocation 237. Contradicting tense changes were rarely confirmed and are left out.

\paragraph{Writing and checking the edits.}
\begin{enumerate}\setlength{\itemsep}{0pt}
\item For every position, an authoring LLM (GPT-6.1-sol) writes a target error and a benign alternative, such as a synonym.
\item A separate call of the same LLM, blind to the intended type, labels each written word against the original on the three questions (meaning changed, harder to follow, form worse). A position is kept only if the benign alternative is labeled (0, 0, 0) and the error exactly as intended.
\item The two words must be equally rare. Their context-free surprisal under the perplexity LLM may differ by at most 0.7 nats, otherwise the position is rewritten with more common words.
\end{enumerate}

The LLM that writes and labels the edits is not the one that scores them. Fi, C, and Fl judge with Qwen3.6-35B-A3B and the DeBERTa NLI model (Sec.~\ref{sec:supp-eval}), and they never see the intended labels.

\paragraph{Candidates.} Positions of one base text are at least three words apart, and a base has 11.1 positions on average. Each candidate realizes every position as either its error or its benign alternative. The numbers of Fi-only, C, and Fl errors are drawn independently (up to 6 per group), and 0--4 fillers or restarts are inserted. The group counts correlate with each other by at most $|r|=0.07$ and with the nuisance count by at most 0.02. On text with lip-reading errors, the Fi ground truth counts only edits at words the VSR had right, because an edit at an already wrong word does not change the information relative to the reference. Table~\ref{tab:supp-mixed-examples} shows edits of every type drawn at random.

\begin{table*}[t]
\centering
\caption{Edits of the mixed-edit test, drawn at random from the test split on human references (five per type and three per nuisance kind, at most one per clip, not curated except that one draw with an offensive reading was replaced by the next draw). Each row shows an error in context (original$\to$\textbf{error}) and the benign alternative written for another position of the same utterance. Every candidate realizes each position in one of its two forms, so WER is the same across candidates. Fillers and restarts are inserted and target no measure. The labels come from LLMs without a human check of each item, so a few are imperfect, for example take$\to$swallow (S3-037) changes the meaning. Such noise counts correct detections as false alarms and so lowers, not raises, the scores of the test.}
\label{tab:supp-mixed-examples}
\scriptsize
\setlength{\tabcolsep}{4pt}
\begin{tabular}{@{}lp{0.66\textwidth}l@{}}
\toprule
Clip & Error in context & Benign alternative\\
\midrule
\multicolumn{3}{@{}l}{\emph{Meaning substitution} (target Fi)}\\
S2-018 & \ldots{} uh they've been able to [find$\to$\textbf{implement}] solutions or at least bring \ldots & find$\to$discover\\
S2-063 & \ldots{} in two thousand and four [brought$\to$\textbf{returned}] the internet to mainstream I \ldots & brought$\to$delivered\\
S2-007 & \ldots{} these things it's not a [bad$\to$\textbf{brilliant}] idea to do so um \ldots & bad$\to$poor\\
S3-022 & \ldots{} signed hooray the end of [suffering$\to$\textbf{comfort}] we did it no no \ldots & suffering$\to$anguish\\
S2-013 & \ldots{} you know what products they [like$\to$\textbf{detest}] what services what types of \ldots & like$\to$appreciate\\
\multicolumn{3}{@{}l}{\emph{Negation flip} (target Fi)}\\
S2-063 & \ldots{} things that he used very [effectively$\to$\textbf{poorly}] it was much more effective \ldots & used$\to$employed\\
S1-115 & \ldots{} in the operations section you [should$\to$\textbf{couldn't}] cover everything you need to \ldots & function$\to$operate\\
S3-044 & \ldots{} like how all the stars [are$\to$\textbf{ain't}] aligning and what that has \ldots & happens$\to$occurs\\
S3-037 & \ldots{} time with it but it's [just$\to$\textbf{scarcely}] driving me crazy and I'm \ldots & crazy$\to$loopy\\
S2-080 & \ldots{} big data industry and analytics [are$\to$\textbf{weren't}] really driving the future of \ldots & driving$\to$propelling\\
\multicolumn{3}{@{}l}{\emph{Tense or number} (target Fi)}\\
S2-001 & \ldots{} all the land selections we [were$\to$\textbf{become}] entitled a hundred and thirty \ldots & area$\to$region\\
S1-111 & \ldots{} know that the house usually [wins$\to$\textbf{prevailed}] in las vegas so how \ldots & know$\to$realize\\
S3-037 & \ldots{} mechanic the one who like [knows$\to$\textbf{knew}] how to do special stuff \ldots & stuff$\to$things\\
S2-052 & \ldots{} purchase information visit the author's [page$\to$\textbf{pages}] in the link below if \ldots & visit$\to$view\\
S1-101 & I [want$\to$\textbf{desired}] to be very clear I \ldots & clear$\to$unambiguous\\
\multicolumn{3}{@{}l}{\emph{Contradicting negation} (target Fi)}\\
S3-101 & \ldots{} with family having family time [is$\to$\textbf{isn't}] very important I believe that \ldots & important$\to$meaningful\\
S1-101 & \ldots{} place in our country and [no$\to$\textbf{their}] place in our movement making \ldots & absolutely$\to$really\\
S2-084 & \ldots{} job so that the educator [can$\to$\textbf{couldn't}] ask the question but then \ldots & job$\to$occupation\\
S2-026 & \ldots{} to fix it and I [didn't$\to$\textbf{would}] want to wait for the \ldots & fix$\to$repair\\
S2-093 & \ldots{} on gas stations which is [really$\to$\textbf{hardly}] great because everyone knows how \ldots & expensive$\to$costly\\
\multicolumn{3}{@{}l}{\emph{Out-of-place word} (target C, Fi)}\\
S2-026 & \ldots{} with payday loans but my [friend$\to$\textbf{barber}] was a pretty sharp guy \ldots & friend$\to$buddy\\
S1-080 & \ldots{} unit who participate in the [program$\to$\textbf{lottery}] and are working so hard \ldots & program$\to$initiative\\
S1-067 & \ldots{} guidelines and for following the [orders$\to$\textbf{rivers}] of your home states while \ldots & orders$\to$commands\\
S3-044 & \ldots{} to do with where our [souls$\to$\textbf{packages}] go and like why we're \ldots & souls$\to$selves\\
S3-052 & \ldots{} think I think actually her [husband$\to$\textbf{lawyer}] stepped in to save me \ldots & husband$\to$partner\\
\multicolumn{3}{@{}l}{\emph{Unintroduced referent} (target C, Fi)}\\
S2-085 & \ldots{} killings that are taking place [we$\to$\textbf{farmers}] met with government officials we \ldots & issue$\to$concern\\
S3-009 & \ldots{} understand why they do it [they$\to$\textbf{farmers}] want to make sure you \ldots & understand$\to$realize\\
S3-076 & \ldots{} mean especially after the pandemic [we$\to$\textbf{cats}] have a lot of the \ldots & think$\to$imagine\\
S1-108 & \ldots{} tax reasons so even though [you$\to$\textbf{pilots}] still have an llc you \ldots & advantages$\to$upsides\\
S1-044 & \ldots{} matter who we are where [we$\to$\textbf{farmers}] live or how we worship \ldots & condemn$\to$criticize\\
\multicolumn{3}{@{}l}{\emph{Grammar} (target Fl)}\\
S2-084 & \ldots{} might be some issue that [is$\to$\textbf{been}] going on that is outside \ldots & realm$\to$sphere\\
S1-112 & \ldots{} on drugs both candidates support [our$\to$\textbf{ours}] long failed policy of prohibition \ldots & prohibition$\to$banning\\
S3-014 & \ldots{} in um when we were [talking$\to$\textbf{talked}] and texting to me I \ldots & literally$\to$truly\\
S3-037 & \ldots{} I'm talking about like am [I$\to$\textbf{mine}] just dumb or should I \ldots & dumb$\to$foolish\\
S1-004 & \ldots{} as planned parenthood this would [be$\to$\textbf{been}] a significant step in improving \ldots & significant$\to$substantial\\
\multicolumn{3}{@{}l}{\emph{Collocation} (target Fl)}\\
S3-052 & \ldots{} a jewelry store and I [took$\to$\textbf{committed}] an order for like a \ldots & took$\to$received\\
S1-016 & \ldots{} not doing it they're not [passing$\to$\textbf{passes}] a budget to begin with \ldots & passing$\to$enacting\\
S1-101 & \ldots{} supporter of mine could ever [endorse$\to$\textbf{consent}] political violence no true supporter \ldots & endorse$\to$support\\
S3-037 & \ldots{} don't know if I should [take$\to$\textbf{steal}] up his time with it \ldots & take$\to$swallow\\
S2-001 & \ldots{} wasn't claimed by somebody or [used$\to$\textbf{usage}] by somebody that we had \ldots & used$\to$employed\\
\multicolumn{3}{@{}l}{\emph{Filler} (no target, inserted)}\\
S2-055 & \ldots{} think of as public relations [\textbf{you know}] but which now also includes social \ldots & --\\
S2-007 & \ldots{} not a bad idea to [\textbf{you know}] do so um for example memorizing \ldots & --\\
S1-058 & \ldots{} to influence the outcome this [\textbf{you know}] fall us persons including elected officials \ldots & --\\
\multicolumn{3}{@{}l}{\emph{Restart} (no target, inserted)}\\
S1-028 & \ldots{} our health care our flood [\textbf{and fire}] and fire insurance and it's making \ldots & --\\
S2-012 & \ldots{} I haven't met before perhaps [\textbf{you too}] you too and something special too \ldots & --\\
S2-001 & \ldots{} quite a bit of activity [\textbf{of activity}] and uh military state uh and \ldots & --\\
\bottomrule
\end{tabular}
\end{table*}

\paragraph{The same errors occur in real outputs.} Every evaluated system makes errors of every edit type (Table~\ref{tab:supp-real-errors}). The table aligns the streaming (6--2--1) outputs on AVOLA-360, read back by the ASR, to the reference.
\begin{itemize}\setlength{\itemsep}{0pt}
\item All systems flip negations, swap pronouns, and change tense or number at similar rates per reference word, and the original audio does so far less often. These errors therefore come from lip reading, not from the ASR.
\item WER charges each such error one or two words, the same as a spacing variant that leaves the meaning intact (last rows of part a).
\end{itemize}

\begin{table*}[t]
\centering
\caption{Errors of every edit type in the streaming (6--2--1) outputs on AVOLA-360. Outputs are read back by Parakeet-TDT and aligned to the human reference (reference$\to$\textbf{output}, $\emptyset$ an empty side). (a)~One example of each error type from each system, selected by hand from the aligned differences. Meaning, negation, tense or number, referent, and out-of-place errors correspond to the edit types of Table~\ref{tab:supp-mixed-examples}. (b)~Rates per 1,000 reference words over all clips, detected by rules on the alignment. Negation, spans of at most three words whose number of negations differs. Pronoun, one-word swaps between pronouns. Same stem, one-word substitutions sharing the first four letters (tense, number, misspellings). Garbled, spans whose output has at least four words. Spacing, differences that vanish when spaces are removed. GT audio is the original audio read back by the same ASR.}
\label{tab:supp-real-errors}
\scriptsize
\setlength{\tabcolsep}{4pt}
\begin{tabular}{@{}llp{0.72\textwidth}@{}}
\multicolumn{3}{@{}l}{(a) Examples from every system}\\
\toprule
Edit type & Clip & Error in context\\
\midrule
\multicolumn{3}{@{}l}{\emph{LipVoicer}}\\
Meaning & S3-048 & \ldots{} like you know my door is so [thin$\to$\textbf{thick}] I feel like I don't get \ldots\\
Negation & S3-096 & \ldots{} all into one app and you [don't$\to$\textbf{$\emptyset$}] have to deal with any of \ldots\\
Tense, number & S1-001 & \ldots{} were deported because people [blamed$\to$\textbf{blame}] them for taking jobs during tough \ldots\\
Referent & S3-027 & \ldots{} no I did not speak to [her$\to$\textbf{you}] ever again \ldots\\
Out of place & S1-017 & \ldots{} troops stood shoulder to shoulder with the [Kurds$\to$\textbf{girls}] retaking ISIS caliphate \ldots\\
Garbled & S2-035 & \ldots{} putting them out when they're mostly [baked instead of fully baked$\to$\textbf{happy to set a free demand}] listening to and responding \ldots\\
\multicolumn{3}{@{}l}{\emph{DiVISe}}\\
Meaning & S1-066 & \ldots{} the philosophy and the discipline of [nonviolence$\to$\textbf{violence}] and sparked a nonviolent revolution \ldots\\
Negation & S3-015 & \ldots{} a couple years ago I [did$\to$\textbf{didn't}] try to open one up \ldots\\
Tense, number & S1-094 & \ldots{} we have done since this nation was [founded$\to$\textbf{found}] that is the strength \ldots\\
Referent & S3-120 & \ldots{} four boxes and put them in shipping [he$\to$\textbf{they}] would put them in the front \ldots\\
Out of place & S1-104 & \ldots{} racked up a lot of student loan [debt$\to$\textbf{dead}] I still owe today \ldots\\
Garbled & S2-056 & \ldots{} in Facebook it's not going to happen [they're not going to create value$\to$\textbf{if you're having a great father}] there some grassroots brands \ldots\\
\multicolumn{3}{@{}l}{\emph{V2SFlow-V}}\\
Meaning & S1-020 & \ldots{} conservation centers in the [next$\to$\textbf{last}] two years preventing hundreds of jobs \ldots\\
Negation & S1-046 & \ldots{} voted to protect the president well we [aren't$\to$\textbf{are}] giving up we're going to \ldots\\
Tense, number & S1-050 & \ldots{} major structural changes to our state's jobs [agency$\to$\textbf{agencies}] to protect against outsourcing \ldots\\
Referent & S3-097 & \ldots{} that he was a thief I misjudged [him$\to$\textbf{them}] for being good \ldots\\
Out of place & S1-003 & \ldots{} democrats are going to insist that Judge [Gorsuch$\to$\textbf{horse}] is subject to \ldots\\
Garbled & S2-007 & \ldots{} lines memorized it [means$\to$\textbf{was I was actually lost Marais and knee and folded a new dress of performance and you focused on Mosheri}] that they can focus \ldots\\
\multicolumn{3}{@{}l}{\emph{Ours, no LLM}}\\
Meaning & S1-044 & \ldots{} all of us must speak out and [condemn$\to$\textbf{accept}] both anti-Semitic words and actions \ldots\\
Negation & S3-009 & \ldots{} managing these TSA security people [can't$\to$\textbf{can}] find a better solution \ldots\\
Tense, number & S2-077 & \ldots{} families and communities who [are$\to$\textbf{were}] facing similar struggles \ldots\\
Referent & S1-016 & \ldots{} is not serving our military because [they're$\to$\textbf{we're}] not passing a defense budget \ldots\\
Out of place & S2-072 & \ldots{} at the World Economic Forum in [Tianjin$\to$\textbf{Tennessee}] in September \ldots\\
Garbled & S2-021 & \ldots{} institutions have built cultural [resource centers that began to$\to$\textbf{retrospectives they may end up}] pop up \ldots\\
\multicolumn{3}{@{}l}{\emph{Ours, causal LLM}}\\
Meaning & S2-088 & \ldots{} by people who are going to be [shorter$\to$\textbf{smarter}] term \ldots\\
Negation & S2-068 & \ldots{} now have to fish where the fish [are$\to$\textbf{aren't}] consumers over the last \ldots\\
Tense, number & S3-017 & \ldots{} yes they [called$\to$\textbf{call}] me cheater yes it was so \ldots\\
Referent & S3-003 & \ldots{} for various reasons and that means [I$\to$\textbf{they}] have three short story collections \ldots\\
Out of place & S1-044 & \ldots{} the numbers are horrifying globally [Jews$\to$\textbf{students}] are being told not to publicly wear \ldots\\
Garbled & S1-051 & \ldots{} applause for our teachers [in Illinois sixteen and across$\to$\textbf{is to enthusiases they can cross}] the country \ldots\\
\multicolumn{3}{@{}l}{\emph{Spacing only (meaning intact, still counted by WER)}}\\
Ours, causal LLM & S1-056 & \ldots{} striking down protections in our [healthcare$\to$\textbf{health care}] system \ldots\\
DiVISe & S1-003 & \ldots{} rig the Supreme Court against [hardworking$\to$\textbf{hard working}] Americans \ldots\\
\bottomrule
\end{tabular}

\vspace{6pt}
\begin{tabular}{@{}lrrrrrr@{}}
\multicolumn{7}{@{}l}{(b) Rates per 1,000 reference words (360 clips)}\\
\toprule
System & WER (\%) & Negation & Pronoun & Same stem & Garbled & Spacing\\
\midrule
GT audio & 3.56 & 0.4 & 0.2 & 1.2 & 0.1 & 0.9\\
LipVoicer & 24.91 & 2.6 & 0.8 & 3.5 & 6.5 & 0.6\\
DiVISe & 23.57 & 2.6 & 0.9 & 3.8 & 9.4 & 0.5\\
V2SFlow-V & 26.20 & 2.7 & 1.0 & 3.8 & 11.4 & 0.4\\
Ours, no LLM & 19.11 & 2.3 & 0.9 & 3.0 & 5.2 & 0.5\\
Ours, causal LLM & 17.80 & 2.0 & 0.8 & 2.6 & 4.8 & 0.5\\
\bottomrule
\end{tabular}
\end{table*}

\begin{figure*}[t]
  \centering
  \includegraphics[width=\textwidth]{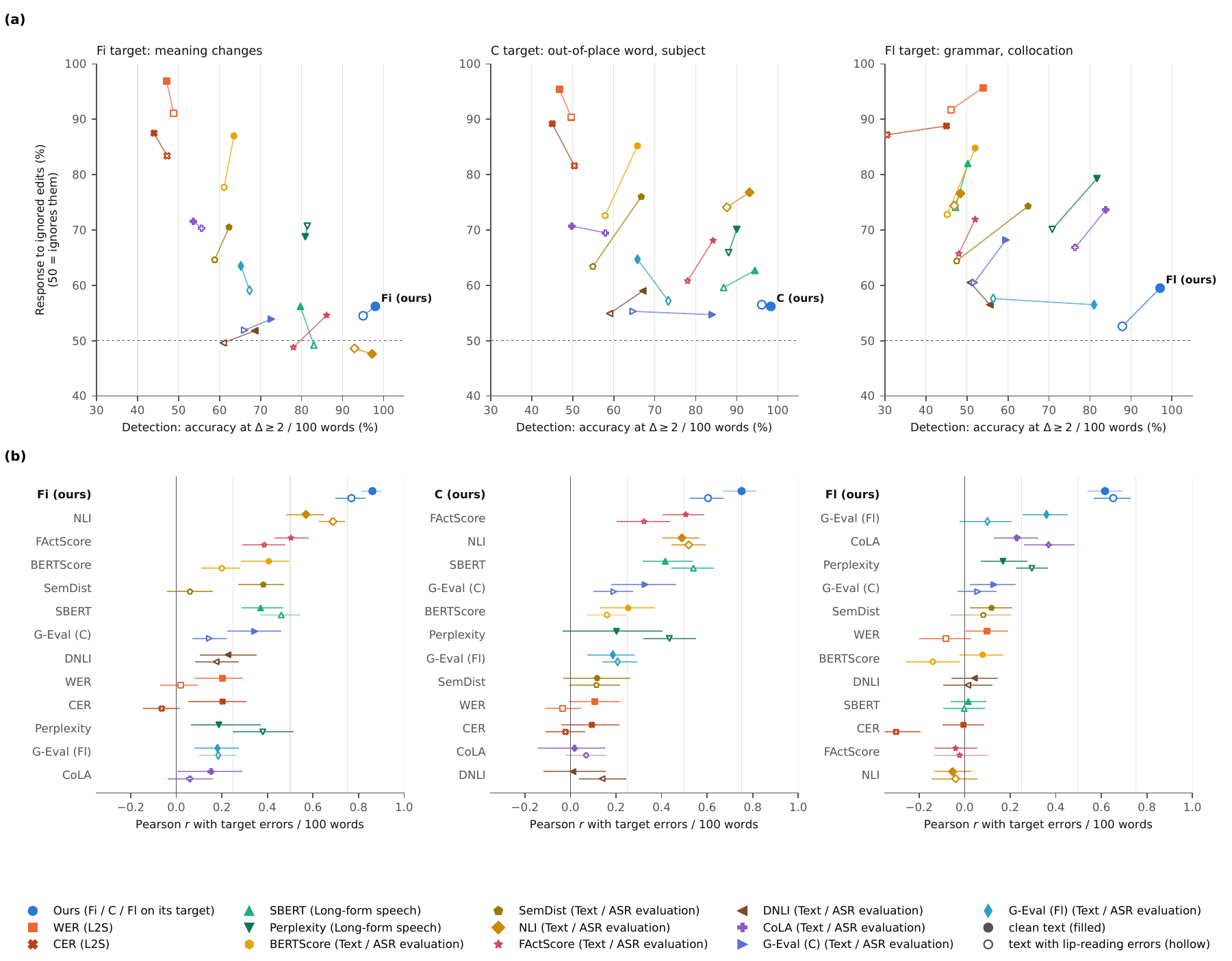}
  \caption{Fig.~\ref{fig:content-validity} with all comparators (test split). Fi, C, and Fl each combine high detection, little response to other edits, and the highest correlation with their target errors. Only NLI consistency detects Fi errors as well, with a lower correlation. (a)~Detection at $\Delta\geq2$ errors per 100 words against the strongest response to edit groups the measure should ignore. (b)~Pearson $r$ with the target errors per 100 words. Filled markers, clean text. Hollow markers, text with lip-reading errors. A line joins the two points of one measure.}
  \label{fig:supp-content-validity}
\end{figure*}

\paragraph{Scores.} Three scores summarize each measure (Table~\ref{tab:supp-mixed}, Fig.~\ref{fig:supp-content-validity}). Confidence intervals resample clips (1,000 resamples).
\begin{itemize}\setlength{\itemsep}{0pt}
\item \emph{Detection.} Among candidate pairs of the same base whose target errors per 100 words differ, the share in which the candidate with more target errors scores worse (ties count one half), by bins of the difference $\Delta$.
\item \emph{Response to other edits.} Among pairs with equal target errors that differ in one other group (Fi-only meaning errors, C errors, Fl errors, or fillers and restarts), the share in which the candidate with more of that group scores worse. 50 means that the measure ignores the group.
\item \emph{Linearity.} Pearson $r$ between the score and the target errors per 100 words over all candidates. On clean text, values are pooled over clips. On text with lip-reading errors, they are centered within each base text.
\end{itemize}
A response below 50, as for C on fillers (38/44), means that the measure scores the candidate with the extra fillers as slightly better, because the extra words enlarge the denominator of a per-100-word score. Because an output can also lower C and Fl by saying less, C and Fl are always read together with Fi-loss. The Disfl.\ column of Tables~\ref{tab:content-metrics} and~\ref{tab:supp-content-metrics} marks a measure \cmark{} when its response to fillers and restarts is at most 60\% on both kinds of text, in the panel of the error class that the measure approximates.

\paragraph{Comparators.} All comparators are computed once and keep the same value in every panel, and only the target and the groups to ignore change.
\begin{itemize}\setlength{\itemsep}{0pt}
\item \emph{WER, CER.} jiwer on the same normalized texts.
\item \emph{BERTScore.} roberta-large, layer 17, no idf, baseline rescaling.
\item \emph{Sentence embedding.} all-mpnet-base-v2 (Sentence-BERT~\cite{reimers2019sbert}).
\item \emph{SemDist.} One minus the cosine of mean-pooled roberta-large embeddings.
\item \emph{NLI consistency.} Utterance-level bidirectional entailment in the style of SummaC (DeBERTa-large-MNLI, $\pm$20-word aligned windows).
\item \emph{DNLI-style.} Mean over utterances of the highest contradiction probability against the six preceding utterances.
\item \emph{FActScore-style.} The Qwen LLM splits the output into atomic facts and checks each against the reference.
\item \emph{Perplexity.} Prompt log-probabilities of the Qwen LLM.
\item \emph{CoLA.} Mean per-utterance acceptability of textattack/roberta-base-CoLA.
\item \emph{G-Eval-style.} The Qwen LLM gives one probability-weighted 1--5 rating of coherence (C) or fluency (Fl).
\end{itemize}

\begin{table*}[t]
\centering
\caption{Mixed-edit test split, all measures. Each cell gives clean text / text with lip-reading errors. Det., detection accuracy (\%) on pairs whose target errors differ by 1--2 or by at least 2 per 100 words. Resp., share (\%) of pairs with equal target errors in which the extra edits of the named group are judged worse (50 means ignored). $r$, Pearson correlation with the target errors per 100 words. Bold, our measure on its own target.}
\label{tab:supp-mixed}
\scriptsize
\setlength{\tabcolsep}{3pt}
\resizebox{\textwidth}{!}{%
\begin{tabular}{@{}lccccccccccccccccc@{}}
\toprule
Measure & \multicolumn{5}{c}{Fi target} & \multicolumn{6}{c}{C target} & \multicolumn{6}{c}{Fl target}\\
\cmidrule(lr){2-6}\cmidrule(lr){7-12}\cmidrule(lr){13-18}
 & Det.\ 1--2 & Det.\ $\geq$2 & Resp.\ wording & Resp.\ fillers & $r$ & Det.\ 1--2 & Det.\ $\geq$2 & Resp.\ meaning only & Resp.\ wording & Resp.\ fillers & $r$ & Det.\ 1--2 & Det.\ $\geq$2 & Resp.\ meaning only & Resp.\ out-of-place & Resp.\ fillers & $r$\\
\midrule
WER & 50/51 & 47/49 & 48/53 & 97/91 & .20/.02 & 48/48 & 47/50 & 50/51 & 49/48 & 95/90 & .11/-.03 & 50/49 & 54/46 & 46/53 & 53/50 & 96/92 & .10/-.08\\
CER & 46/51 & 44/47 & 43/41 & 88/83 & .20/-.06 & 50/51 & 45/50 & 47/48 & 46/35 & 89/82 & .09/-.02 & 43/38 & 45/30 & 44/49 & 53/53 & 89/87 & -.01/-.30\\
Sentence embedding & 71/72 & 80/83 & 53/47 & 56/49 & .37/.46 & 88/81 & 94/87 & 51/60 & 53/48 & 63/45 & .42/.54 & 50/50 & 50/47 & 55/61 & 82/74 & 55/46 & .02/-.00\\
Perplexity & 72/68 & 81/81 & 68/71 & 69/66 & .19/.38 & 78/76 & 90/88 & 56/56 & 70/66 & 64/61 & .20/.43 & 73/67 & 82/71 & 62/62 & 79/70 & 62/61 & .17/.29\\
BERTScore & 58/56 & 64/61 & 48/49 & 87/78 & .41/.20 & 60/59 & 66/58 & 53/54 & 50/42 & 85/73 & .25/.16 & 49/47 & 52/45 & 54/51 & 60/57 & 85/73 & .08/-.14\\
SemDist & 54/52 & 62/59 & 56/49 & 70/65 & .38/.06 & 57/54 & 67/55 & 53/52 & 56/49 & 76/63 & .12/.11 & 58/53 & 65/48 & 52/51 & 56/53 & 74/64 & .12/.08\\
NLI consistency & 84/79 & 97/93 & 48/47 & 48/49 & .57/.69 & 80/80 & 93/88 & 77/74 & 51/46 & 48/48 & .49/.52 & 49/48 & 48/47 & 75/68 & 77/74 & 47/50 & -.05/-.04\\
FActScore-style & 74/66 & 86/78 & 55/44 & 54/49 & .50/.39 & 76/69 & 84/78 & 68/61 & 52/48 & 51/52 & .51/.32 & 52/46 & 52/48 & 68/59 & 72/66 & 52/53 & -.04/-.02\\
DNLI-style & 60/58 & 69/61 & 52/50 & 49/47 & .23/.17 & 60/58 & 67/59 & 59/55 & 48/54 & 51/54 & .01/.14 & 52/52 & 56/51 & 56/51 & 56/60 & 54/52 & .04/.01\\
CoLA & 52/52 & 54/56 & 68/67 & 72/70 & .15/.06 & 53/53 & 50/58 & 50/51 & 71/67 & 68/70 & .02/.07 & 73/67 & 84/76 & 51/52 & 56/56 & 74/67 & .23/.37\\
G-Eval-style (C) & 64/62 & 73/66 & 54/52 & 45/47 & .34/.14 & 72/66 & 84/65 & 54/55 & 55/48 & 47/49 & .33/.19 & 59/48 & 60/52 & 58/57 & 68/60 & 47/50 & .13/.06\\
G-Eval-style (Fl) & 58/57 & 65/67 & 64/47 & 54/59 & .18/.18 & 63/62 & 66/73 & 50/49 & 65/50 & 57/57 & .19/.21 & 71/51 & 81/56 & 55/52 & 56/58 & 54/54 & .36/.10\\
\midrule
Fi (ours) & \textbf{90/85} & \textbf{98/95} & \textbf{56/52} & \textbf{52/54} & \textbf{.86/.77} & 90/85 & 98/94 & 79/75 & 56/53 & 49/53 & -- & 55/52 & 55/52 & 74/72 & 84/79 & 49/52 & --\\
C (ours) & 75/69 & 87/85 & 55/56 & 46/49 & -- & \textbf{90/85} & \textbf{98/96} & \textbf{56/56} & \textbf{56/56} & \textbf{38/44} & \textbf{.75/.60} & 55/56 & 56/63 & 58/56 & 85/79 & 44/49 & --\\
Fl (ours) & 60/53 & 63/52 & 79/75 & 53/51 & -- & 62/51 & 68/53 & 51/52 & 83/78 & 51/49 & -- & \textbf{86/81} & \textbf{97/88} & \textbf{59/52} & \textbf{60/53} & \textbf{54/49} & \textbf{.62/.65}\\
\bottomrule
\end{tabular}}
\end{table*}

\paragraph{Limitations.}
\begin{itemize}\setlength{\itemsep}{0pt}
\item All edits are one-word substitutions written by one LLM and confirmed by another. Deletions, insertions, and multi-word rewrites are not tested separately.
\item The labels are controlled specifications, not human judgments.
\item Fi detects only a minority of tense changes that keep the speech coherent (17\% on the development split), and contradicting tense changes could not be confirmed often enough to be included.
\end{itemize}

\section{User Study Design and Statistical Analysis}
\label{sec:supp-user}
Listeners rated every system on long and short clips (29 listeners, 11,832 ratings). This section gives the procedure and the statistical analysis behind Tables~\ref{tab:supp-user-emm}--\ref{tab:supp-user-explain}.

\paragraph{Procedure.} Long videos (one-minute AVOLA-360 clips) and short LRS3 clips appear mixed in random order. Each video must be played to the end without skipping and is answered once, on two pages.
\begin{itemize}\setlength{\itemsep}{0pt}
\item \emph{Page 1, without the reference text.} Listeners may note what they heard and rate five items on 5-point scales.
  \emph{Naturalness} of the voice for the video, considering sound quality, content, and the match to the speaker and the lip movements.
  \emph{Sound quality}, meaning noise, distortion, and robotic sound.
  \emph{Lip sync}.
  \emph{Coherence}, whether what was said made sense, including contradictions with earlier statements, while ignoring grammar, hesitations, and factual truth.
  \emph{Fluency}, grammar and expressions, while ignoring hesitations, repetitions, and self-corrections.
\item \emph{Page 2, with the reference text.} The page-1 answers are saved and locked first. Listeners then rate \emph{content match} (missing, different, or added content, with paraphrases counted as matches), a passage-level counterpart of the content-accuracy ratings of earlier L2S listening tests~\cite{hong2022visagesyntalk}.
\end{itemize}

\paragraph{Conditions and assignment.}
\begin{itemize}\setlength{\itemsep}{0pt}
\item \emph{Long videos.} 11 conditions, namely GT and the five systems (LipVoicer, DiVISe, V2SFlow-V, ours without and with the LLM), each offline and streaming. Clips come from a pool of 358.
\item \emph{Short clips.} 6 conditions, namely GT and the five systems offline, from a pool of 412 utterances.
\item Each listener rates four clips per condition (44 long and 24 short) and never the same clip twice. Long clips are reused across listeners under different conditions, so listeners and clips are crossed, whereas each short clip is rated once.
\end{itemize}

\begin{table*}[t]
\centering
\caption{Adjusted mean rating $\pm$ half-width of the 95\% confidence interval, for each rating item, condition, and clip set (estimated marginal means of a linear mixed model, 5-point scales, 29 listeners, 11,832 ratings). Off., offline. Str., streaming. Bold and underline, highest and second-highest mean among the five systems within each clip set and mode (GT excluded). They rank point estimates and do not indicate significant differences, which Table~\ref{tab:supp-user-contrasts} tests.}
\label{tab:supp-user-emm}
\footnotesize
\setlength{\tabcolsep}{5pt}
\begin{tabular}{@{}llcccccc@{}}
\toprule
System & Set & Naturalness & Sound quality & Lip sync & Coherence & Fluency & Content match\\
\midrule
\multicolumn{8}{@{}l}{\emph{Long, S1 (presentations)}}\\
GT & -- & 4.57{\scriptsize$\,\pm$.34} & 4.62{\scriptsize$\,\pm$.31} & 4.76{\scriptsize$\,\pm$.27} & 4.69{\scriptsize$\,\pm$.35} & 4.79{\scriptsize$\,\pm$.35} & 4.45{\scriptsize$\,\pm$.34}\\
LipVoicer & Off. & 2.34{\scriptsize$\,\pm$.34} & 2.16{\scriptsize$\,\pm$.31} & 3.34{\scriptsize$\,\pm$.27} & 3.11{\scriptsize$\,\pm$.35} & 3.53{\scriptsize$\,\pm$.35} & 3.56{\scriptsize$\,\pm$.34}\\
DiVISe & Off. & 3.82{\scriptsize$\,\pm$.35} & 3.38{\scriptsize$\,\pm$.32} & 4.35{\scriptsize$\,\pm$.27} & 4.16{\scriptsize$\,\pm$.35} & 4.26{\scriptsize$\,\pm$.35} & 4.00{\scriptsize$\,\pm$.34}\\
V2SFlow-V & Off. & \underline{4.29}{\scriptsize$\,\pm$.34} & 4.25{\scriptsize$\,\pm$.31} & \underline{4.59}{\scriptsize$\,\pm$.27} & 4.40{\scriptsize$\,\pm$.35} & 4.42{\scriptsize$\,\pm$.35} & 4.08{\scriptsize$\,\pm$.34}\\
\oursrow Ours, no LLM & Off. & 4.11{\scriptsize$\,\pm$.34} & \underline{4.36}{\scriptsize$\,\pm$.32} & 4.56{\scriptsize$\,\pm$.27} & \textbf{4.55}{\scriptsize$\,\pm$.35} & \textbf{4.70}{\scriptsize$\,\pm$.35} & \textbf{4.29}{\scriptsize$\,\pm$.34}\\
\oursrow Ours, LLM & Off. & \textbf{4.39}{\scriptsize$\,\pm$.34} & \textbf{4.47}{\scriptsize$\,\pm$.31} & \textbf{4.59}{\scriptsize$\,\pm$.27} & \underline{4.46}{\scriptsize$\,\pm$.35} & \underline{4.54}{\scriptsize$\,\pm$.34} & \underline{4.22}{\scriptsize$\,\pm$.34}\\
\cmidrule{1-8}
LipVoicer & Str. & 2.47{\scriptsize$\,\pm$.34} & 1.96{\scriptsize$\,\pm$.32} & 3.58{\scriptsize$\,\pm$.27} & 3.05{\scriptsize$\,\pm$.35} & 3.39{\scriptsize$\,\pm$.35} & 3.58{\scriptsize$\,\pm$.34}\\
DiVISe & Str. & 3.79{\scriptsize$\,\pm$.35} & 3.15{\scriptsize$\,\pm$.32} & 4.38{\scriptsize$\,\pm$.27} & 4.02{\scriptsize$\,\pm$.35} & 4.18{\scriptsize$\,\pm$.35} & 3.97{\scriptsize$\,\pm$.34}\\
V2SFlow-V & Str. & \underline{4.00}{\scriptsize$\,\pm$.34} & 3.95{\scriptsize$\,\pm$.31} & \textbf{4.47}{\scriptsize$\,\pm$.27} & 4.17{\scriptsize$\,\pm$.35} & 4.34{\scriptsize$\,\pm$.35} & 4.03{\scriptsize$\,\pm$.34}\\
\oursrow Ours, no LLM & Str. & 3.95{\scriptsize$\,\pm$.35} & \underline{4.12}{\scriptsize$\,\pm$.32} & 4.34{\scriptsize$\,\pm$.27} & \underline{4.31}{\scriptsize$\,\pm$.35} & \underline{4.45}{\scriptsize$\,\pm$.35} & \textbf{4.33}{\scriptsize$\,\pm$.34}\\
\oursrow Ours, LLM & Str. & \textbf{4.28}{\scriptsize$\,\pm$.34} & \textbf{4.20}{\scriptsize$\,\pm$.32} & \underline{4.47}{\scriptsize$\,\pm$.27} & \textbf{4.43}{\scriptsize$\,\pm$.35} & \textbf{4.50}{\scriptsize$\,\pm$.35} & \underline{4.12}{\scriptsize$\,\pm$.34}\\
\midrule
\multicolumn{8}{@{}l}{\emph{Long, S2 (monologues)}}\\
GT & -- & 4.53{\scriptsize$\,\pm$.35} & 4.41{\scriptsize$\,\pm$.32} & 4.67{\scriptsize$\,\pm$.27} & 4.60{\scriptsize$\,\pm$.35} & 4.66{\scriptsize$\,\pm$.35} & 4.35{\scriptsize$\,\pm$.34}\\
LipVoicer & Off. & 2.28{\scriptsize$\,\pm$.34} & 2.02{\scriptsize$\,\pm$.31} & 3.00{\scriptsize$\,\pm$.27} & 2.85{\scriptsize$\,\pm$.35} & 3.08{\scriptsize$\,\pm$.35} & 3.40{\scriptsize$\,\pm$.34}\\
DiVISe & Off. & 3.69{\scriptsize$\,\pm$.34} & 3.03{\scriptsize$\,\pm$.31} & \textbf{4.27}{\scriptsize$\,\pm$.27} & 3.87{\scriptsize$\,\pm$.35} & \underline{4.10}{\scriptsize$\,\pm$.35} & 3.87{\scriptsize$\,\pm$.34}\\
V2SFlow-V & Off. & 3.78{\scriptsize$\,\pm$.34} & 3.62{\scriptsize$\,\pm$.31} & \underline{4.20}{\scriptsize$\,\pm$.27} & 3.75{\scriptsize$\,\pm$.35} & 4.02{\scriptsize$\,\pm$.35} & 3.84{\scriptsize$\,\pm$.34}\\
\oursrow Ours, no LLM & Off. & \textbf{3.92}{\scriptsize$\,\pm$.34} & \textbf{4.29}{\scriptsize$\,\pm$.31} & 4.15{\scriptsize$\,\pm$.27} & \underline{3.95}{\scriptsize$\,\pm$.35} & \textbf{4.25}{\scriptsize$\,\pm$.34} & \textbf{4.19}{\scriptsize$\,\pm$.34}\\
\oursrow Ours, LLM & Off. & \underline{3.79}{\scriptsize$\,\pm$.35} & \underline{4.14}{\scriptsize$\,\pm$.32} & 4.13{\scriptsize$\,\pm$.27} & \textbf{3.96}{\scriptsize$\,\pm$.35} & 4.07{\scriptsize$\,\pm$.35} & \underline{4.03}{\scriptsize$\,\pm$.34}\\
\cmidrule{1-8}
LipVoicer & Str. & 2.06{\scriptsize$\,\pm$.34} & 1.98{\scriptsize$\,\pm$.32} & 3.00{\scriptsize$\,\pm$.27} & 2.41{\scriptsize$\,\pm$.35} & 2.88{\scriptsize$\,\pm$.35} & 2.95{\scriptsize$\,\pm$.34}\\
DiVISe & Str. & \underline{3.56}{\scriptsize$\,\pm$.34} & 2.93{\scriptsize$\,\pm$.31} & \textbf{4.24}{\scriptsize$\,\pm$.27} & 3.41{\scriptsize$\,\pm$.35} & \textbf{4.10}{\scriptsize$\,\pm$.35} & 3.75{\scriptsize$\,\pm$.34}\\
V2SFlow-V & Str. & 3.46{\scriptsize$\,\pm$.35} & \underline{3.73}{\scriptsize$\,\pm$.32} & 4.16{\scriptsize$\,\pm$.27} & 3.38{\scriptsize$\,\pm$.35} & 3.85{\scriptsize$\,\pm$.35} & 3.67{\scriptsize$\,\pm$.34}\\
\oursrow Ours, no LLM & Str. & 3.52{\scriptsize$\,\pm$.34} & 3.68{\scriptsize$\,\pm$.32} & 3.90{\scriptsize$\,\pm$.27} & \underline{3.81}{\scriptsize$\,\pm$.35} & 3.72{\scriptsize$\,\pm$.35} & \textbf{3.91}{\scriptsize$\,\pm$.34}\\
\oursrow Ours, LLM & Str. & \textbf{3.83}{\scriptsize$\,\pm$.34} & \textbf{3.89}{\scriptsize$\,\pm$.31} & \underline{4.16}{\scriptsize$\,\pm$.27} & \textbf{4.00}{\scriptsize$\,\pm$.35} & \underline{4.07}{\scriptsize$\,\pm$.35} & \underline{3.89}{\scriptsize$\,\pm$.34}\\
\midrule
\multicolumn{8}{@{}l}{\emph{Long, S3 (dialogues)}}\\
GT & -- & 4.59{\scriptsize$\,\pm$.34} & 4.54{\scriptsize$\,\pm$.31} & 4.68{\scriptsize$\,\pm$.27} & 4.62{\scriptsize$\,\pm$.35} & 4.80{\scriptsize$\,\pm$.35} & 4.51{\scriptsize$\,\pm$.34}\\
LipVoicer & Off. & 1.73{\scriptsize$\,\pm$.35} & 1.56{\scriptsize$\,\pm$.32} & 2.50{\scriptsize$\,\pm$.27} & 2.12{\scriptsize$\,\pm$.35} & 2.65{\scriptsize$\,\pm$.35} & 2.95{\scriptsize$\,\pm$.34}\\
DiVISe & Off. & 2.80{\scriptsize$\,\pm$.34} & 2.00{\scriptsize$\,\pm$.31} & \underline{3.90}{\scriptsize$\,\pm$.27} & 2.96{\scriptsize$\,\pm$.35} & 3.39{\scriptsize$\,\pm$.34} & 3.70{\scriptsize$\,\pm$.34}\\
V2SFlow-V & Off. & \underline{3.16}{\scriptsize$\,\pm$.35} & 2.65{\scriptsize$\,\pm$.32} & \textbf{4.08}{\scriptsize$\,\pm$.27} & 3.33{\scriptsize$\,\pm$.35} & \underline{3.70}{\scriptsize$\,\pm$.35} & 3.52{\scriptsize$\,\pm$.34}\\
\oursrow Ours, no LLM & Off. & 3.15{\scriptsize$\,\pm$.35} & \underline{3.86}{\scriptsize$\,\pm$.32} & 3.69{\scriptsize$\,\pm$.27} & \underline{3.33}{\scriptsize$\,\pm$.35} & 3.67{\scriptsize$\,\pm$.35} & \underline{3.87}{\scriptsize$\,\pm$.34}\\
\oursrow Ours, LLM & Off. & \textbf{3.68}{\scriptsize$\,\pm$.35} & \textbf{3.95}{\scriptsize$\,\pm$.32} & 3.85{\scriptsize$\,\pm$.27} & \textbf{3.74}{\scriptsize$\,\pm$.35} & \textbf{4.11}{\scriptsize$\,\pm$.35} & \textbf{4.18}{\scriptsize$\,\pm$.34}\\
\cmidrule{1-8}
LipVoicer & Str. & 1.86{\scriptsize$\,\pm$.35} & 1.55{\scriptsize$\,\pm$.32} & 2.68{\scriptsize$\,\pm$.27} & 2.10{\scriptsize$\,\pm$.35} & 2.51{\scriptsize$\,\pm$.35} & 2.77{\scriptsize$\,\pm$.34}\\
DiVISe & Str. & 2.89{\scriptsize$\,\pm$.34} & 2.13{\scriptsize$\,\pm$.32} & \textbf{3.88}{\scriptsize$\,\pm$.27} & 3.12{\scriptsize$\,\pm$.35} & \underline{3.60}{\scriptsize$\,\pm$.35} & 3.54{\scriptsize$\,\pm$.34}\\
V2SFlow-V & Str. & 2.92{\scriptsize$\,\pm$.34} & 2.58{\scriptsize$\,\pm$.31} & 3.79{\scriptsize$\,\pm$.27} & 3.09{\scriptsize$\,\pm$.35} & 3.51{\scriptsize$\,\pm$.34} & 3.56{\scriptsize$\,\pm$.34}\\
\oursrow Ours, no LLM & Str. & \underline{3.27}{\scriptsize$\,\pm$.34} & \textbf{3.31}{\scriptsize$\,\pm$.32} & \underline{3.81}{\scriptsize$\,\pm$.27} & \underline{3.28}{\scriptsize$\,\pm$.35} & 3.58{\scriptsize$\,\pm$.35} & \underline{3.74}{\scriptsize$\,\pm$.34}\\
\oursrow Ours, LLM & Str. & \textbf{3.32}{\scriptsize$\,\pm$.35} & \underline{3.23}{\scriptsize$\,\pm$.32} & 3.73{\scriptsize$\,\pm$.27} & \textbf{3.36}{\scriptsize$\,\pm$.35} & \textbf{3.72}{\scriptsize$\,\pm$.35} & \textbf{3.81}{\scriptsize$\,\pm$.34}\\
\midrule
\multicolumn{8}{@{}l}{\emph{Short (LRS3)}}\\
GT & -- & 4.50{\scriptsize$\,\pm$.28} & 4.34{\scriptsize$\,\pm$.28} & 4.58{\scriptsize$\,\pm$.26} & 4.72{\scriptsize$\,\pm$.28} & 4.73{\scriptsize$\,\pm$.28} & 4.63{\scriptsize$\,\pm$.30}\\
LipVoicer & Off. & 3.27{\scriptsize$\,\pm$.28} & 2.93{\scriptsize$\,\pm$.28} & 3.81{\scriptsize$\,\pm$.26} & 3.69{\scriptsize$\,\pm$.28} & 3.94{\scriptsize$\,\pm$.28} & 3.27{\scriptsize$\,\pm$.30}\\
DiVISe & Off. & 3.73{\scriptsize$\,\pm$.28} & 3.25{\scriptsize$\,\pm$.28} & 4.26{\scriptsize$\,\pm$.26} & 4.01{\scriptsize$\,\pm$.28} & 4.15{\scriptsize$\,\pm$.28} & 3.58{\scriptsize$\,\pm$.30}\\
V2SFlow-V & Off. & 4.21{\scriptsize$\,\pm$.28} & 4.27{\scriptsize$\,\pm$.28} & \underline{4.43}{\scriptsize$\,\pm$.26} & 4.32{\scriptsize$\,\pm$.28} & 4.38{\scriptsize$\,\pm$.28} & 3.70{\scriptsize$\,\pm$.31}\\
\oursrow Ours, no LLM & Off. & \textbf{4.49}{\scriptsize$\,\pm$.28} & \textbf{4.51}{\scriptsize$\,\pm$.28} & \textbf{4.52}{\scriptsize$\,\pm$.26} & \underline{4.67}{\scriptsize$\,\pm$.28} & \underline{4.68}{\scriptsize$\,\pm$.28} & \textbf{3.99}{\scriptsize$\,\pm$.30}\\
\oursrow Ours, LLM & Off. & \underline{4.42}{\scriptsize$\,\pm$.28} & \underline{4.39}{\scriptsize$\,\pm$.28} & 4.41{\scriptsize$\,\pm$.26} & \textbf{4.71}{\scriptsize$\,\pm$.28} & \textbf{4.75}{\scriptsize$\,\pm$.28} & \underline{3.96}{\scriptsize$\,\pm$.30}\\
\bottomrule
\end{tabular}
\end{table*}

\paragraph{Data.} The analysis uses the 29 listeners who rated all 68 clips on all six items by 17 November 2026 (1,972 responses, 11,832 ratings). Only the final questionnaire and responses completed through the second page are used, and listeners who stopped early are excluded. This gives 116 responses per condition for both short clips (696) and long videos (1,276, about 39 per condition and setting).

\paragraph{Adjusted means.} Table~\ref{tab:supp-user-emm} gives the adjusted mean of every rating item for each condition, separately for the three settings of the long videos and for short clips. The adjusted mean is the rating expected for an average listener and an average clip. It is computed in three steps for each rating item.

\emph{Step 1, model.} One linear mixed model is fitted per pool with lme4~\cite{bates2015lme4}. For a long video, the rating that listener $r$ gives to clip $e$ of setting $s$ (S1, S2, or S3) under condition $c$ is modeled as
\begin{equation*}
y_{rec} = \mu_{cs} + u_r + v_e + w_{rc} + \varepsilon_{rec},
\end{equation*}
with independent random effects for the listener, $u_r \sim \mathcal{N}(0,\sigma_u^2)$, the clip, $v_e \sim \mathcal{N}(0,\sigma_v^2)$, and the listener-by-condition combination, $w_{rc} \sim \mathcal{N}(0,\sigma_w^2)$, and a residual $\varepsilon_{rec} \sim \mathcal{N}(0,\sigma^2)$.
\begin{itemize}\setlength{\itemsep}{0pt}
\item \emph{Fixed part.} $\mu_{cs}$ has one parameter for each of the $11 \times 3$ combinations of condition and setting ($y \sim c \times s + (1|r) + (1|e) + (1|r{:}c)$ in lme4 notation). Differences between conditions may thus vary across settings, while all long videos share one estimate of each variance. Short clips have no setting, so the fixed part is $\mu_c$ with one parameter per condition ($y \sim c + (1|r) + (1|e) + (1|r{:}c)$).
\item \emph{Random part.} Listeners and clips are crossed random effects~\cite{baayen2008mixed}, so the means generalize over clips as well as listeners~\cite{clark1973language}. The term $w_{rc}$ approximates listener-specific preferences for systems, because random slopes of condition per listener cannot be estimated from these data.
\end{itemize}

\emph{Step 2, estimation.} In matrix form, $\mathbf{y} = \mathbf{X}\boldsymbol{\beta} + \mathbf{Z}\mathbf{b} + \boldsymbol{\varepsilon}$, where $\boldsymbol{\beta}$ holds the fixed effects, $\mathbf{b}$ the random effects, and $\mathrm{Var}(\mathbf{y}) = \mathbf{V} = \mathbf{Z}\mathbf{G}\mathbf{Z}^{\top} + \sigma^2\mathbf{I}$, with $\mathbf{G}$ the diagonal matrix of $\sigma_u^2$, $\sigma_v^2$, and $\sigma_w^2$. The variances are estimated by REML~\cite{patterson1971recovery,laird1982random}, which gives $\hat{\mathbf{V}}$, and the fixed effects by generalized least squares, which gives
\begin{align*}
\hat{\boldsymbol{\beta}} &= (\mathbf{X}^{\top}\hat{\mathbf{V}}^{-1}\mathbf{X})^{-1}\mathbf{X}^{\top}\hat{\mathbf{V}}^{-1}\mathbf{y},\\
\widehat{\mathrm{Cov}}(\hat{\boldsymbol{\beta}}) &= (\mathbf{X}^{\top}\hat{\mathbf{V}}^{-1}\mathbf{X})^{-1}.
\end{align*}

\emph{Step 3, adjusted mean and interval.} The adjusted mean of condition $c$ in setting $s$ is its estimated marginal mean~\cite{searle1980population}, the model prediction with all random effects at their mean of zero, namely
\begin{equation*}
\hat{\mu}_{cs} = \mathbf{l}_{cs}^{\top}\hat{\boldsymbol{\beta}},
\qquad
\mathrm{SE}(\hat{\mu}_{cs}) = \sqrt{\mathbf{l}_{cs}^{\top}\,\widehat{\mathrm{Cov}}(\hat{\boldsymbol{\beta}})\,\mathbf{l}_{cs}},
\end{equation*}
where $\mathbf{l}_{cs}$ is the row of $\mathbf{X}$ for that condition and setting ($\mathbf{l}_c$ and $\hat{\mu}_c$ for short clips). Because the model has one parameter per cell, no averaging over other factors is involved. The 95\% interval is the Wald interval $\hat{\mu}_{cs} \pm z_{0.975}\,\mathrm{SE}(\hat{\mu}_{cs})$ with $z_{0.975}=1.96$ from the normal distribution, and Table~\ref{tab:supp-user-emm} reports $\hat{\mu}_{cs}$ and the half-width $1.96\,\mathrm{SE}(\hat{\mu}_{cs})$.

\paragraph{How to read the adjusted means.}
\begin{itemize}\setlength{\itemsep}{0pt}
\item \emph{Not raw means.} Generalized least squares weights the responses by $\hat{\mathbf{V}}^{-1}$, so a cell that happened to receive lenient listeners or easy clips is corrected with what the model learns about them from their other ratings.
\item \emph{Intervals describe single means.} Their half-widths are 0.26--0.31 points on short clips and 0.27--0.35 on long videos, without small-sample or multiple-comparison corrections. They include the listener and clip variances, which largely cancel in a difference between two conditions rated by the same listeners on the same clips. Overlapping intervals therefore do not mean that two conditions are indistinguishable, and differences are tested separately below.
\item None of the twelve fits (six items, two pools) is singular.
\end{itemize}

\paragraph{Differences between conditions.} Table~\ref{tab:supp-user-contrasts} tests C3LS against each other system within each clip set and mode, using the same models.
\begin{itemize}\setlength{\itemsep}{0pt}
\item \emph{Test.} Each difference $\hat{\mu}_{\text{C3LS},s} - \hat{\mu}_{c,s}$ takes its standard error from $\widehat{\mathrm{Cov}}(\hat{\boldsymbol{\beta}})$ and is tested with a $z$ test.
\item \emph{Multiple comparisons.} As planned before the analysis, the comparison with ours without the LLM is one family and the comparisons with the three baselines another, and $p$ values are Holm-adjusted within each family and clip set.
\item \emph{Direction.} Naturalness and sound quality are tested one-sided (C3LS higher). Lip sync is tested two-sided, because the question there is whether C3LS is rated lower.
\end{itemize}

\begin{table*}[t]
\centering
\caption{Listener ratings compared between conditions (adjusted means, 5-point scales, 29 listeners). (a)~C3LS minus each other system. C3LS is never rated significantly lower, and it is rated higher than every baseline in naturalness on S3 dialogues. Bold, Holm-adjusted one-sided $p<.05$ in favor of C3LS. Lip sync is tested two-sided, and no difference from DiVISe or V2SFlow-V reaches $p<.05$ ($p\ge.30$ after Holm). (b)~Each system minus the original audio (GT), from the fit described in the text. On LRS3 the three strongest systems are not significantly below GT, whereas on S1+S2 all three are. Bold, two-sided Holm-adjusted $p<.05$ over the 15 pairs of each set. Off., offline. Str., streaming.}
\label{tab:supp-user-contrasts}
\footnotesize
\setlength{\tabcolsep}{4pt}
\begin{tabular}{@{}llccccccccc@{}}
\multicolumn{11}{@{}l}{(a) C3LS minus each other system}\\
\toprule
& & \multicolumn{4}{c}{Naturalness} & \multicolumn{2}{c}{Lip sync} & \multicolumn{3}{c}{Sound quality}\\
\cmidrule(lr){3-6}\cmidrule(lr){7-8}\cmidrule(lr){9-11}
Clips & Set & Ours, no LLM & DiVISe & V2SFlow-V & LipVoicer & DiVISe & V2SFlow-V & DiVISe & V2SFlow-V & LipVoicer\\
\midrule
S1 & Off. & $+$0.28 & \textbf{$+$0.57} & $+$0.10 & \textbf{$+$2.05} & $+$0.24 & 0.00 & \textbf{$+$1.09} & $+$0.22 & \textbf{$+$2.31}\\
S1 & Str. & $+$0.33 & \textbf{$+$0.49} & $+$0.28 & \textbf{$+$1.81} & $+$0.09 & 0.00 & \textbf{$+$1.05} & $+$0.25 & \textbf{$+$2.24}\\
S2 & Off. & $-$0.13 & $+$0.11 & $+$0.01 & \textbf{$+$1.51} & $-$0.14 & $-$0.07 & \textbf{$+$1.11} & \textbf{$+$0.51} & \textbf{$+$2.12}\\
S2 & Str. & $+$0.32 & $+$0.28 & $+$0.37 & \textbf{$+$1.77} & $-$0.08 & $+$0.01 & \textbf{$+$0.96} & $+$0.16 & \textbf{$+$1.90}\\
S3 & Off. & \textbf{$+$0.53} & \textbf{$+$0.88} & \textbf{$+$0.52} & \textbf{$+$1.95} & $-$0.04 & $-$0.22 & \textbf{$+$1.95} & \textbf{$+$1.31} & \textbf{$+$2.39}\\
S3 & Str. & $+$0.04 & \textbf{$+$0.43} & \textbf{$+$0.39} & \textbf{$+$1.46} & $-$0.15 & $-$0.06 & \textbf{$+$1.10} & \textbf{$+$0.65} & \textbf{$+$1.68}\\
Short & Off. & $-$0.08 & \textbf{$+$0.69} & \textbf{$+$0.21} & \textbf{$+$1.15} & $+$0.15 & $-$0.02 & \textbf{$+$1.14} & $+$0.12 & \textbf{$+$1.46}\\
\bottomrule
\end{tabular}

\vspace{6pt}
\begin{tabular}{@{}lcccc@{}}
\multicolumn{5}{@{}l}{(b) Naturalness of each system minus GT, offline}\\
\midrule
System & LRS3 & S1 & S2 & S1+S2\\
\midrule
Ours, LLM & $-0.08$ & $-0.19$ & $\mathbf{-0.73}$ & $\mathbf{-0.46}$ ($p=.018$)\\
Ours, no LLM & $-0.01$ & $-0.49$ & $\mathbf{-0.63}$ & $\mathbf{-0.56}$ ($p=.002$)\\
V2SFlow-V & $-0.29$ & $-0.30$ & $\mathbf{-0.76}$ & $\mathbf{-0.53}$ ($p=.004$)\\
DiVISe & $\mathbf{-0.77}$ & $\mathbf{-0.72}$ & $\mathbf{-0.87}$ & $\mathbf{-0.79}$\\
LipVoicer & $\mathbf{-1.23}$ & $\mathbf{-2.24}$ & $\mathbf{-2.29}$ & $\mathbf{-2.26}$\\
\bottomrule
\end{tabular}
\end{table*}

\paragraph{The LLM effect in listener ratings.} Listeners rate the LLM correction higher in offline dialogues, the hardest setting for recognition. There, C3LS is rated above ours without the LLM in naturalness ($+0.53$), coherence ($+0.41$), and fluency ($+0.44$, two-sided Holm-adjusted $p\le.042$), and in content match by $+0.31$ ($p=.07$). On presentations and monologues, listeners rate the two versions alike (differences within $\pm0.35$ points, not significant). On presentations offline, both are already rated close to the original audio in coherence and fluency (within 0.25 points), which leaves little room for a difference. A single rating per one-minute clip, about 39 per condition and setting, resolves differences of roughly 0.3 points and summarizes the whole passage, whereas Fi, C, and Fl compare every word with the reference and find the LLM roughly halving the content errors in every setting (Table~\ref{tab:supp-by-setting}). The two views are complementary, in the same way as WER and the content measures are.

\paragraph{Gap to the original audio, short clips against one-minute speech.} On LRS3, no strong system is rated significantly less natural than the original audio, whereas on one-minute presentations and monologues all three are (Sec.~6.3 of the main paper). Table~\ref{tab:supp-user-contrasts}b gives the gaps. They come from a separate fit restricted to the offline conditions and to S1 and S2, because the original S3 audio also contains the partner. It uses the same model as above, Satterthwaite degrees of freedom, and two-sided tests Holm-adjusted over the 15 pairs of conditions within each set.

\begin{itemize}\setlength{\itemsep}{0pt}
\item The significant gaps come mainly from S2. On S1 alone, the three strongest systems do not differ significantly from the original audio.
\item The three strongest systems do not differ significantly from each other on either set.
\item The two sets also differ in speakers, recording conditions, and content, so the change is not attributed to length alone.
\end{itemize}

\paragraph{Content measures and listener ratings.} On one-minute clips, the content measures add to WER in explaining every rating item, whereas on S3 and on short clips they add little to naturalness (Table~\ref{tab:supp-user-explain}). WER and our measures look at content at different granularity. WER counts word mismatches as a whole, while Fi, C, and Fl separate the errors into lost or added information, incoherence, and wording. The point is therefore not that one measure is better than another, but that evaluating one-minute speech by WER alone misses part of what listeners notice. Each rating is related to the WER and the content measures of the rated clip (systems only, GT excluded).
\begin{itemize}\setlength{\itemsep}{0pt}
\item \emph{Model.} For each clip set and rating item, $y = \mathbf{x}^{\top}\boldsymbol{\beta} + u_r + v_e + \varepsilon$ with listener and clip intercepts is fitted by maximum likelihood, with the standardized measures as fixed effects.
\item \emph{Variance explained.} The marginal $R^2$ is the variance of $\mathbf{x}^{\top}\hat{\boldsymbol{\beta}}$ divided by that variance plus $\hat{\sigma}_u^2+\hat{\sigma}_v^2+\hat{\sigma}^2$.
\item \emph{Comparison.} We compare WER alone, the four content measures (Fi-loss, Fi-add, C, Fl), and both. A likelihood-ratio test asks whether one set adds to the other, and the 95\% interval of the difference resamples clips (500 resamples). The four measures are correlated, so we compare sets and do not interpret their coefficients.
\item \emph{Each rating item.} Adding the four measures to WER raises the explained variance of coherence, fluency, and content match on one-minute clips ($p\le2\times10^{-5}$, lower block), and on S1+S2 in every item ($p\le6\times10^{-4}$). On S3 they add to fluency only. Each measure alone explains its own item less than WER does (C 4.8\% and Fl 2.4\% against 11.3\% and 10.8\% on S1+S2), because C and Fl are narrower than WER by design, so the measures are informative together with WER rather than in its place.
\end{itemize}

\begin{table}[t]
\centering
\caption{Share of the variance of listener ratings explained by WER and by the content measures (marginal $R^2$ in \%, 29 listeners, systems only). Top, naturalness, with the difference content minus WER, its 95\% clip-bootstrap interval, and the likelihood-ratio $p$ of adding the content measures to WER. Bottom, the other rating items, explained by WER alone and by WER together with the four content measures, with the likelihood-ratio $p$ of adding the measures.}
\label{tab:supp-user-explain}
\footnotesize
\setlength{\tabcolsep}{3pt}
\resizebox{\columnwidth}{!}{%
\begin{tabular}{@{}lcccc@{}}
\toprule
\multicolumn{5}{@{}l}{\emph{Naturalness}}\\
Clips & WER & Content & Difference & $p$ (content beyond WER)\\
\midrule
Long, S1+S2 & 7.1 & 11.6 & $+4.5$ [$+2.1$, $+7.9$] & $<10^{-10}$\\
Long, S3 & 13.4 & 12.5 & $-0.8$ [$-4.7$, $+4.1$] & .24\\
Long, all & 13.3 & 13.7 & $+0.4$ [$-1.8$, $+3.1$] & $<10^{-8}$\\
Short (LRS3) & 6.0 & 4.3 & $-1.8$ [$-4.1$, $+1.4$] & .94\\
\midrule
\multicolumn{5}{@{}l}{\emph{Each rating item, WER alone / WER and the four measures (p of adding them)}}\\
Clips & Coherence & Fluency & Content match & \\
\midrule
Long, all & 18.7 / 20.7 ($<10^{-7}$) & 15.1 / 17.4 ($<10^{-9}$) & 12.8 / 13.9 ($<10^{-4}$) & \\
Long, S1+S2 & 11.3 / 14.5 ($<10^{-7}$) & 10.8 / 13.3 ($<10^{-6}$) & 10.7 / 11.8 (.0006) & \\
Long, S3 & 17.1 / 17.7 (.46) & 11.9 / 14.1 (.008) & 12.7 / 14.0 (.06) & \\
Short (LRS3) & 9.2 / 11.5 (.002) & 6.9 / 8.4 (.02) & 41.0 / 45.9 ($<10^{-9}$) & \\
\bottomrule
\end{tabular}}
\end{table}

\section{Experimental Setup Details}
\label{sec:supp-exp}
\paragraph{Streaming regime.} Every system runs the same windowed protocol, 6--2--1, with 2-s commits that are never revised. A window $a$--$b$--$c$ reads $a$\,s of past frames, commits the $b$-s chunk, and looks $c$\,s ahead.
\begin{itemize}\setlength{\itemsep}{0pt}
\item \emph{Why 6--2--1.} It gave a lower WER than 2--2--1 for every baseline on development clips (Table~\ref{tab:supp-baseline-window}) and for ours without the LLM on all 360 clips (Table~\ref{tab:supp-ours-window}). Without lookahead, WER rises sharply, and past context beyond 6\,s helps by at most about one point.
\item \emph{Why one common setting.} The baselines are built for short utterances, not for streaming, and tuning each of them for streaming would be open-ended and is not the point of the comparison.
\item \emph{Adaptation.} These are our windowed adaptations of released methods, not their native or optimally tuned streaming versions. Adapted baselines cannot use full-clip caches or oracle audio or text, all repeated window computation is charged to the committed output, and their sequence state resets at each window. The released LipVoicer uses HiFi-GAN rather than the DiffWave of its paper.
\end{itemize}

\paragraph{Offline regime.} Each system uses its best offline setting, as a quality reference without latency constraints. Native single-pass full-clip runs are not used.
\begin{itemize}\setlength{\itemsep}{0pt}
\item \emph{Baselines.} The window shape with the lowest WER on development clips, 10--2--1 for DiVISe and V2SFlow-V and 6--4--1 for LipVoicer, chosen with Whisper large-v3 (Table~\ref{tab:supp-baseline-window}). Ten shapes were run on 90 clips, and the best shape was then run on all 360 clips. The choice was first made with Whisper large-v3, and rescoring all 30 runs with Parakeet-TDT confirms it. V2SFlow-V and LipVoicer keep the same best shape, and DiVISe's 10--2--1 ties with 6--2--2 ($-0.01$ points, [$-0.50$, $+0.47$]). The rescoring reproduces the per-clip WER of Table~\ref{tab:main-results} for the shared 6--2--1 runs.
\item \emph{Ours.} Offline recognition (10--2--4, beam 40), one full-clip LLM correction (Table~\ref{tab:supp-ours-offline}), and synthesis with the continued LTTS teacher (epoch 175, 64 EPSS steps, guidance 1.0, 2--4--1 windows, Sec.~\ref{sec:supp-cpre}) rather than the four-step model used in streaming. 21 recognizer windows were compared with beam 5 and the two best confirmed with beam 40. 10--2--6 and 10--2--8 are within 0.1 points of 10--2--4 under beam 5 (paired differences $-0.03$ [$-0.31$, $+0.26$] and $-0.10$ [$-0.48$, $+0.31$]), so we keep the shortest lookahead. Six LLM inputs were compared on 30 clips. Window decodes alone, the simplest input with a clear gain, and window decodes with pause marks, the best on these clips, were then compared on 90 clips, where window decodes alone are best.
\end{itemize}

\paragraph{Development and evaluation clips.} The searches on development clips adapt each system to one-minute input, and Table~\ref{tab:main-results} then evaluates the chosen settings on all 360 clips. The baselines were built for short utterances, so each needs an inference scheme that suits it on long clips, and the same search gives ours its offline setting and LLM input. Development clips are random subsets of the 360 clips, and each experiment states which clips it uses. For ours, the chosen recognizer window and LLM input lie within 0.14 points of WER of the runner-up (Table~\ref{tab:supp-ours-offline}), far less than the gaps between systems, and every baseline received the same search on the same clips.
\begin{itemize}\setlength{\itemsep}{0pt}
\item \emph{Selection on development subsets.} Window shapes, the recognizer setting, the LLM input, and the LLM were chosen on subsets of 30 or 90 clips (Tables~\ref{tab:supp-baseline-window}, \ref{tab:supp-ours-offline}, \ref{tab:supp-llm-choice}, and~\ref{tab:prompt-ablation}).
\item \emph{Evaluation on all 360 clips.} Tables~\ref{tab:main-results} and~\ref{tab:supp-ours-window} report every clip, so they include the development subsets.
\item \emph{Evaluation on held-out clips.} Where a choice is confirmed or a measure is validated, the test clips are disjoint from the development clips. The two LLM inputs are confirmed on 90 clips outside the recognizer subset, 60 of which were not used for any selection (Table~\ref{tab:supp-ours-offline}b), and the content measures are developed on 30 clips and tested on 58 others (Sec.~\ref{sec:supp-mixed}).
\end{itemize}
Every search chooses among a few discrete settings, with the same procedure for ours and the baselines.

\begin{table}[t]
\centering
\caption{Window shape of the adapted baselines on 90 development clips (WER in \%, Parakeet-TDT on the generated audio, scored as in Table~\ref{tab:main-results}). Window, past context--commit--lookahead in seconds. Bold, the offline setting of Table~\ref{tab:main-results}, which has the lowest WER of each system, with DiVISe's 10--2--1 and 6--2--2 tied (paired difference $-0.01$ [$-0.50$, $+0.47$]). $^\dagger$89/90 clips (one generation failure).}
\label{tab:supp-baseline-window}
\footnotesize
\begin{tabular}{lccc}
\toprule
Window & DiVISe & V2SFlow-V & LipVoicer\\
\midrule
0--2--1 & 31.25 & 35.47 & 37.67$^\dagger$\\
2--2--0 & 28.31 & 31.70 & 32.98\\
2--2--1 & 25.77 & 27.59 & 26.86\\
4--2--1 & 24.43 & 26.68 & 24.32\\
6--1--1 & 24.24 & 26.05 & 27.69\\
6--2--0 & 25.37 & 28.97 & 29.80\\
6--2--1 & 23.54 & 25.81 & 24.18\\
6--2--2 & 22.96 & 26.17 & 24.47\\
6--4--1 & 23.55 & 25.41 & \textbf{22.48}\\
10--2--1 & \textbf{22.98} & \textbf{24.86} & 23.77$^\dagger$\\
\bottomrule
\end{tabular}
\end{table}

\begin{table}[t]
\centering
\caption{Streaming window of ours without the LLM on all 360 AVOLA-360 clips. 6--2--1 is better than 2--2--1. Against a rerun of 6--2--1 on the same GPU type as 2--2--1 (19.19), the gap is 1.33 points (95\% clip-bootstrap interval [1.01, 1.65]). WER in \% (Parakeet-TDT), reference voice as in Table~\ref{tab:main-results}. Only the recognizer window changes, and LTTS keeps its 4--2--1 span.}
\label{tab:supp-ours-window}
\footnotesize
\begin{tabular}{lc}
\toprule
Window & Ours, no LLM\\
\midrule
2--2--1 & 20.51\\
6--2--1 & 19.11\\
\bottomrule
\end{tabular}
\end{table}

\begin{table}[t]
\centering
\caption{Offline setting of ours on development clips (text WER in \%, before synthesis). (a)~Recognizer window with beam 5 on the 90 clips of Table~\ref{tab:supp-baseline-window}, then the two best with beam 40. (b)~LLM input on 30 clips, then the two best on 90 clips that do not overlap (a). Bold, the setting used in Table~\ref{tab:main-results}.}
\label{tab:supp-ours-offline}
\footnotesize
\begin{tabular}{lclc}
\toprule
\multicolumn{4}{l}{(a) Recognizer window, beam 5}\\
Window & WER & Window & WER\\
\midrule
10--2--8 & 16.82 & 20--4--4 & 17.59\\
10--2--6 & 16.90 & 10--4--4 & 17.60\\
10--2--4 & 16.92 & 10--4--2 & 17.61\\
20--2--4 & 16.96 & 10--2--1 & 17.61\\
10--1--4 & 17.03 & 6--2--2 & 17.85\\
14--2--4 & 17.12 & 6--2--1 & 17.87\\
6--2--4 & 17.13 & 20--8--4 & 18.24\\
14--4--4 & 17.15 & 30--2--1 & 18.24\\
20--2--1 & 17.29 & 10--8--4 & 18.33\\
14--2--1 & 17.43 & 10--10--4 & 18.86\\
10--6--4 & 17.55 &  & \\
\midrule
\multicolumn{4}{l}{(a) Recognizer window, beam 40}\\
\textbf{10--2--4} & \textbf{16.68} & 6--2--4 & 16.82\\
\midrule
\multicolumn{4}{l}{(b) LLM input} \\
& 30 clips & & 90 clips\\
\midrule
No LLM & 17.88 & & 17.62\\
Transcript only & 15.48 & & \\
\textbf{+ window decodes} & 13.81 & & \textbf{12.54}\\
\quad + N-best & 13.69 & & \\
\quad + low-confidence marks & 13.71 & & \\
\quad + pause marks & 13.41 & & 12.58\\
\quad + all three & 13.79 & & \\
\bottomrule
\end{tabular}
\end{table}

\begin{table}[t]
\centering
\caption{C3LS with another recognizer, offline on all 360 AVOLA-360 clips. Only the recognizer changes, and the LLM, its prompt, LTTS, and the reference voice are those of Table~\ref{tab:main-results}. Text, WER of the recognized or corrected text before synthesis. WER, Parakeet-TDT on the generated audio as in Table~\ref{tab:main-results}, overall and by setting. Both recognizers use 10--2--4 windows and beam 40. The USR2.0 rows reproduce Table~\ref{tab:main-results}.}
\label{tab:supp-vsr-swap}
\footnotesize
\setlength{\tabcolsep}{3pt}
\begin{tabular}{llcccccc}
\toprule
Recognizer & LLM & Text & WER & S1 & S2 & S3 & UTMOS\\
\midrule
USR2.0 & -- & 16.96 & 17.34 & 8.64 & 17.91 & 25.95 & 3.414\\
USR2.0 & \checkmark & 12.35 & 13.44 & 4.83 & 13.84 & 22.15 & 3.409\\
Auto-AVSR & -- & 14.47 & 15.14 & 8.31 & 16.48 & 20.84 & 3.427\\
Auto-AVSR & \checkmark & 9.87 & 10.99 & 5.08 & 11.70 & 16.44 & 3.404\\
\bottomrule
\end{tabular}
\end{table}

\paragraph{C3LS with another recognizer.} C3LS is not tied to USR2.0, and its accuracy follows the recognizer it uses (Table~\ref{tab:supp-vsr-swap}). We replace USR2.0 with Auto-AVSR~\cite{ma2023autoavsr}, the lip reader of AlignDiT, in the offline setting and keep everything else.
\begin{itemize}\setlength{\itemsep}{0pt}
\item \emph{Same pipeline, better recognizer, better output.} On AVOLA-360, Auto-AVSR reads the lips better than USR2.0, and the speech of C3LS improves by the same amount, by 2.2 points of WER without the LLM ([1.7, 2.7]) and 2.5 points with it ([1.8, 3.1]). The gap is largest on dialogues (S3, 20.8\% against 26.0\% without the LLM).
\item \emph{The LLM works with either recognizer.} It lowers WER by 3.9 points ([3.2, 4.5]) with USR2.0 and by 4.2 points ([3.3, 4.9]) with Auto-AVSR, with the same prompt and model.
\item \emph{Same selection procedure.} The window of Auto-AVSR was chosen as in Table~\ref{tab:supp-ours-offline}a on the same 90 clips, with eight shapes under beam 5 and the two best under beam 40. 10--2--8 is 0.26 points below 10--2--4 ($-0.26$ [$-0.65$, $+0.13$]), so we keep the shorter lookahead as for USR2.0, which also matches the window description in the prompt.
\item \emph{Training data.} Both recognizers are trained on video of LRS2, LRS3, VoxCeleb2, and AVSpeech, so the checks of Sec.~\ref{sec:supp-independence} cover both. They label the untranscribed part differently, Auto-AVSR with a separate ASR model and USR2.0 with its own teacher, and we do not separate the reasons for the gap.
\end{itemize}
The main results use USR2.0, chosen before this comparison, and are unchanged. Brackets are 95\% paired clip-bootstrap intervals (4,000 resamples).

\paragraph{LRS3 test.} All 1,321 utterances are processed offline, one pass per utterance.
\begin{itemize}\setlength{\itemsep}{0pt}
\item \emph{Baselines.} Native offline inference with each method's released preprocessing.
\item \emph{Ours.} USR2.0 (beam 40) on the whole utterance, one LLM correction with the top-5 hypotheses, and synthesis of the whole utterance.
\item \emph{Measures.} UTMOS, DNSMOS, and LSE are means over utterances. LSE follows the LRS protocol of Wav2Lip (no face tracking on the pre-cropped videos), so it is not comparable with AVOLA-360. Numbers in transcripts are expanded to words.
\end{itemize}

\paragraph{Reference voice of ours.} Our rows take the voice from a reference clip of another source video, chosen by voice similarity to the target speaker. The reference only sets the voice and is not what the comparison is about. The WER does not depend on which clip is used (Sec.~\ref{sec:supp-refvoice}), but a random clip often clashes with the face, for example in gender, which would make the video unnatural to listeners whatever the L2S system. The generator receives only the selected reference, while the selection uses the target's original audio as an oracle.
\begin{enumerate}\setlength{\itemsep}{0pt}
\item \emph{Candidates.} On AVOLA-360, the 827 AVOLA-short clips outside the target's source video. On LRS3, the 612 test clips of at least 2\,s outside the target's source video.
\item \emph{Shortlist.} The ten candidates whose Resemblyzer embedding is most similar to the target's original audio.
\item \emph{Choice.} The shortlisted clip with the smallest Euclidean distance between standardized per-band means and standard deviations of log-Mel features over speech frames (WebRTC VAD on LRS3, mode 3, 30-ms frames).
\end{enumerate}
Offline and streaming rows use the same 204 references on AVOLA-360, and each AVOLA-short segment uses the reference of its source clip. LRS3 uses 411 distinct references. Excluding the source video does not guarantee a different speaker, but none of the 185 targets labeled on both sides shares a speaker label with its reference, and at most four unlabeled targets may. Sec.~\ref{sec:supp-refvoice} shows that the choice of reference does not change the WER.

\paragraph{Measurement on AVOLA-360.} All systems run on the 360 clips on one H200 GPU, and each value comes from a single run. The main differences of Table~\ref{tab:main-results} are well outside clip-sampling noise (paired clip bootstrap, 4,000 resamples). Ours with the LLM against the best baseline (DiVISe) differs by WER $-9.5$ [$-10.6$, $-8.4$], Fi-loss $-12.7$ [$-13.9$, $-11.3$], and C $-4.4$ [$-5.0$, $-3.8$] offline, and by WER $-5.8$ [$-6.5$, $-5.0$], Fi-loss $-8.7$ [$-9.5$, $-7.8$], and C $-3.7$ [$-4.1$, $-3.4$] in streaming. The LLM against no LLM gives WER $-3.9$ [$-4.5$, $-3.2$] and C $-1.4$ [$-1.7$, $-0.9$] offline, and WER $-1.3$ [$-1.5$, $-1.1$] and C $-1.0$ [$-1.2$, $-0.9$] in streaming. RTF is model compute time divided by committed audio duration (mean over windows, streaming only). UTMOS, DNSMOS, and LSE are means over clips. The face cannot be tracked to the end in 19 clips, so the LSE of every system, including the baselines, is the mean over the other 341 clips. Table~\ref{tab:main-results} marks this only on some rows. GT rows score the original audio with the same measures, with S3 handled as in Sec.~\ref{sec:supp-s3}.

\paragraph{Systems not evaluated.}\label{sec:supp-not-evaluated} The main paper compares the recent L2S systems that release code and LRS3 checkpoints and generate speech from the silent video alone.
\begin{itemize}\setlength{\itemsep}{0pt}
\item \emph{No public code and checkpoints at the time of writing}~\cite{vougioukas2019video,mira2022svts,hegde2023accurate,kefalas2024pretrain,choi2023diffv2s,kim2025faces2voices,richter2025lipdiffuser,kwon2025jamflow,liang2025lightl2s,liang2026sld,lee2026lipsody,ye2026hicodit,liu2026flexlts}.
\item \emph{Checkpoints only for single speakers or isolated LRW words.} Vid2speech~\cite{ephrat2017vid2speech} and Lip2Wav~\cite{prajwal2020lip2wav}.
\item \emph{Compared in Sec.~\ref{sec:supp-other-l2s}.} AlignDiT~\cite{choi2025aligndit}, VCA-GAN~\cite{kim2021vcagan}, the multi-task system of Kim et al.~\cite{kim2023wild}, the unit-based system of Choi et al.~\cite{choi2023units}, and NaturalL2S~\cite{liang2026naturall2s} also release LRS3 checkpoints. AlignDiT is the design closest to LTTS, conditioning flow-matching synthesis on text, lip features, and a reference clip. It reads AV-HuBERT features of the lip video, whereas LTTS reads mouth landmarks and starts from F5-TTS (Sec.~\ref{sec:supp-cpre}).
\end{itemize}

\section{LLM Correction Prompts}
\label{sec:supp-prompt}
\begin{figure}[t]
  \centering
  \includegraphics[width=\columnwidth]{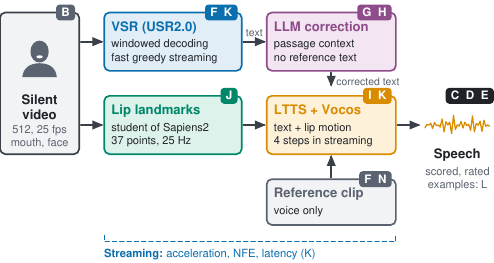}
  \caption{Where the method details of this supplement sit in C3LS (Fig.~\ref{fig:pipeline}). Each badge names the sections that detail a component. G and H cover the LLM correction, I the synthesis model, J the lip-landmark extractor, K the streaming acceleration and latency, F and N the reference voice, and C--E and L the evaluation and examples of the output.}
  \label{fig:supp-method-map}
\end{figure}
Sections G--K detail the components of C3LS, located in Fig.~\ref{fig:supp-method-map}. This section covers the LLM correction between recognition and synthesis. The LLM gains most from seeing the whole passage with the window decodes, and the choice of LLM matters little.

\paragraph{Inputs compared on AVOLA-360 (offline).} Every prompt shares the same base rules, namely typical lip-reading confusions, the output format, and no adding, summarizing, or deleting content. The variants add one kind of evidence each (results in Tables~\ref{tab:supp-ours-offline}b and~\ref{tab:prompt-ablation}).
\begin{itemize}\setlength{\itemsep}{0pt}
\item \emph{Window decodes.} The recognizer decodes windows of about 16\,s (10\,s before and 4\,s after the 2-s commit) shifted by 2\,s, so each passage is read about eight times. The prompt lists each window's full decode with its time range. This is the selected input.
\item \emph{N-best.} For each window, the 2nd--5th hypotheses as word differences from the best one, with score gaps.
\item \emph{Low-confidence marks.} Words with CTC confidence below 0.5 (about 7\% of words).
\item \emph{Pause marks.} Gaps of at least 1.5\,s between aligned words.
\end{itemize}
Thresholds were fixed on development clips before any LLM call, and paired differences use a clip bootstrap (4,000 resamples). The full prompts are in Sec.~\ref{sec:supp-prompt-texts}.

\paragraph{Choice of LLM.} Every frontier LLM removes a quarter to a third of the errors (Table~\ref{tab:supp-llm-choice}). Three of the four reach a text WER of 12.7--13.1\% from 19.34\%, Claude Opus 5.5 is about one point higher, and reasoning effort changes WER by at most 0.31 points. We use GPT-6.1-sol with low effort in both regimes. It is within 0.24 points of the best setting, low effort keeps the reasoning tokens and thus the API cost small, and the model offers the low-latency tier used in streaming (Sec.~\ref{sec:supp-method}). This comparison used an earlier version of the offline prompt with streaming transcripts as input. With the selected prompt, two of these LLMs give the same result as GPT-6.1-sol (next paragraphs).

\begin{table}[t]
\centering
\caption{Choice of LLM and reasoning effort. Text WER (\%) on 90 AVOLA-360 development clips (30 per setting) after one whole-clip correction of streaming 6--2--1 transcripts (19.34\% before correction), with an earlier version of the offline prompt. Each configuration was run once. --, not run.}
\label{tab:supp-llm-choice}
\footnotesize
\begin{tabular}{@{}lrrr@{}}
\toprule
Model & Low & Medium & High\\
\midrule
GPT-6-astra & 12.85 & 13.01 & 12.70\\
GPT-6.1-sol & 13.09 & 12.96 & 12.97\\
Claude Fable 5.2 & 12.91 & -- & 12.77\\
Claude Opus 5.5 & 14.14 & -- & 13.85\\
\bottomrule
\end{tabular}
\end{table}

\paragraph{Variability across calls.} Repeated calls change the corrected WER by less than 0.1 points (SD), far less than the gain of the LLM (Table~\ref{tab:supp-llm-repeat}). We reran the selected offline correction three times on the 30 and 90 development clips of Table~\ref{tab:supp-ours-offline}b with the same prompt, model, effort, and client. On the 90 clips, each rerun is 4.8--5.0 points below the uncorrected text, and the gap between window decodes with and without pause marks ($+0.04$ points, and $+0.06$ [$-0.15$, $+0.26$] on the 60 held-out clips) lies within this variability. The recorded 13.81\% on 30 clips is the highest of the eight calls available for these clips, namely two recorded runs and six reruns (mean 13.61\%), so Tables~\ref{tab:prompt-ablation} and~\ref{tab:supp-ours-offline} do not overstate the correction. The server-side model version cannot be pinned, and the reruns were made ten days after the recorded runs.

\paragraph{The LLM uses the window decodes, not only their agreement.} Combining the window decodes without an LLM removes little of the error (Table~\ref{tab:supp-llm-repeat}). A ROVER-style majority vote aligns each whole-window decode to the transcript, restricted to the span the window covers, and keeps the most frequent word at each position (ties keep the transcript word). It lowers WER by 0.45 points on the 90 clips and not at all on the 30 clips, and a simpler choice of the consensus segment per 2-s chunk gives the same. The decodes come from one recognizer with different context, so their errors are strongly correlated and a vote mostly returns the transcript. On the 90 clips, the LLM given the same decodes gains 1.7 points more than from the transcript alone, about three times what the best vote extracts (0.50 points), and on the 60 held-out clips 1.7 against 0.74 points, so it reads the alternatives in the light of the passage rather than counting them.

\paragraph{Other frontier LLMs with the selected prompt.} The selected prompt works as well with other frontier LLMs (Table~\ref{tab:supp-llm-repeat}). With identical inputs, GPT-6-astra and Claude Fable 5.2 reach 12.41\% and 12.78\% on the 90 clips, within or next to the run-to-run range of GPT-6.1-sol (12.54--12.79\%). Each was run once.

\paragraph{Open-weight LLM.} An open-weight 35B model corrects far less than the frontier LLM (Table~\ref{tab:supp-llm-repeat}). Qwen3.6-35B-A3B (FP8, vLLM, temperature 0, the model of our content judges) receives the same prompt and inputs. It lowers WER by 1.3--1.5 points, against 4.1--5.5 points for GPT-6.1-sol, and by 0.39 points on LRS3 (17.72\% against 15.53\% for GPT-6.1-sol). Its outputs keep the format and the content, with no added or dropped passages, but it edits about a third as many words (2.6 against 7.5 per 100 input words) and returns 20 of the 90 transcripts unchanged. Enabling its reasoning mode does not change WER. The correction stage therefore depends on the strength of the LLM.

\begin{table}[t]
\centering
\caption{What the offline correction relies on (text WER in \%, before synthesis, development clips of Table~\ref{tab:supp-ours-offline}b). Combining the window decodes without an LLM gains little, whereas every frontier LLM given them gains about 5 points. Held-out, the 60 of the 90 clips not used for any selection. GPT-6.1-sol reruns give the mean (SD) of three calls. Low reasoning effort for every frontier LLM. --, not computed.}
\label{tab:supp-llm-repeat}
\footnotesize
\setlength{\tabcolsep}{3pt}
\resizebox{\columnwidth}{!}{%
\begin{tabular}{@{}lccc@{}}
\toprule
LLM & 30 clips & 90 clips & Held-out 60\\
\midrule
No LLM & 17.88 & 17.62 & 17.48\\
\multicolumn{4}{@{}l}{\emph{Window decodes combined without an LLM}}\\
ROVER majority vote & 17.78 & 17.17 & 16.85\\
Consensus segment per chunk & 17.84 & 17.12 & 16.74\\
\multicolumn{4}{@{}l}{\emph{LLM, transcript only}}\\
GPT-6.1-sol & 15.48 & 14.27 & 13.72\\
\multicolumn{4}{@{}l}{\emph{LLM with window decodes (selected prompt)}}\\
GPT-6.1-sol, recorded & 13.81 & 12.54 & 11.99\\
\quad + pause marks & 13.41 & 12.58 & 12.06\\
GPT-6.1-sol, 3 reruns & 13.47 (0.07) & 12.71 (0.09) & 12.06--12.27\\
GPT-6-astra & 13.51 & 12.41 & --\\
Claude Fable 5.2 & 13.65 & 12.78 & --\\
Qwen3.6-35B-A3B (open weights) & 16.42 & 16.31 & 16.06\\
\quad with reasoning & 16.31 & 16.30 & 16.12\\
\bottomrule
\end{tabular}}
\end{table}

\paragraph{Prompts on LRS3.} On single utterances, the 2nd--5th hypotheses with their score gaps give the largest gain, and a task description specific to lip reading matters more than further candidates (Table~\ref{tab:supp-lrs3-prompt}).

\begin{table}[t]
\centering
\caption{LLM prompt ablation on LRS3 test (text WER before synthesis, 1,321 utterances, GPT-6.1-sol with low effort). $\Delta$, paired difference from the prompt used (95\% CI, clip bootstrap).}
\label{tab:supp-lrs3-prompt}
\resizebox{\columnwidth}{!}{%
\begin{tabular}{lcc}
\toprule
LLM input & WER $\downarrow$ & $\Delta$\\
\midrule
No LLM & 18.12 & $+2.59$ [$+2.08$, $+3.13$]\\
Task description + best hypothesis & 17.16 & $+1.63$ [$+1.20$, $+2.07$]\\
\oursrow + 2nd--5th candidates with score gaps (ours) & \textbf{15.53} & --\\
\quad without score gaps & 15.77 & $+0.24$ [$-0.02$, $+0.51$]\\
\quad with 2nd--10th candidates & 15.59 & $+0.06$ [$-0.21$, $+0.35$]\\
\quad with a generic task description & 16.36 & $+0.83$ [$+0.52$, $+1.15$]\\
\bottomrule
\end{tabular}}
\end{table}

\subsection{Prompt Texts}
\label{sec:supp-prompt-texts}
The prompts below are reproduced verbatim. Angle-bracketed fields are filled with recognizer outputs, and no prompt receives the reference transcript.

\subsubsection{Offline Prompt on AVOLA-360}
The selected prompt is the base instruction followed by the window-decode instruction. Its output is a JSON object with one string field, \texttt{text}.

\paragraph{Base instruction.}

\begingroup\footnotesize\ttfamily\raggedright
You correct the transcript produced by a visual speech recognizer (lip reading from silent video) for ONE clip of about 60 seconds of continuous, mostly spontaneous English speech by one speaker.\par
The input is the recognizer's whole transcript for the clip. It is uppercase without punctuation and may contain recognition errors.\par
Typical lip-reading errors: visually similar words (P/B/M, F/V, T/D/N, K/G look alike; vowels are ambiguous), wrong word boundaries, misspelled names, wrong or dropped short function words.\par
Return the corrected transcript of the whole clip. Do not add content that the recognizer output does not support, do not summarize, and do not drop parts of the transcript.\par
Use uppercase letters, digits, apostrophes and single spaces only. If the transcript is fine, return it unchanged.
\par\endgroup
\paragraph{Window-decode instruction.}
\begingroup\footnotesize\ttfamily\raggedright
You also receive, for each window, the recognizer's decode of the WHOLE window, labeled with the time span it covers (seconds from the clip start). A window covers about 16 seconds (10 s before its committed 2 s, the committed 2 s, and 4 s after), and consecutive windows start 2 s apart, so every part of the clip is decoded about eight times with different surrounding context. The transcript keeps, from each window, only the words of its committed 2 s. Where the window decodes disagree with the transcript or with each other, the region is uncertain and the alternative wordings are evidence. They are noisy too; the transcript remains your starting point.
\par\endgroup

\paragraph{Input.}
The transcript concatenates the committed words. Each following line gives the window index, its time span in whole seconds from the clip start, and its whole-window decode, with \texttt{(no words)} for an empty decode.

\begingroup\footnotesize\ttfamily\raggedright
TRANSCRIPT: <committed transcript>\par
\par
WHOLE-WINDOW DECODES:\par
[<index>] <left>-<right> s: <whole-window decode>
\par\endgroup

\paragraph{Ablation instructions (not used in C3LS).}
The N-best, low-confidence, and pause variants append the following instructions, in this order, to the selected prompt, and the variant with all three appends all of them.

\begingroup\footnotesize\ttfamily\raggedright
Under some windows you also receive lower-ranked beam-search alternatives of that window's decode, written only as word differences from the decode above ("A B -> C" means the alternative has C where the decode has A B; "+X" an extra word, "-X" a missing word) with the score gap (more negative = less likely). Alternatives close in score mark words the recognizer was unsure about.
\par\endgroup

\begingroup\footnotesize\ttfamily\raggedright
In the transcript, words the recognizer was unsure about are marked as [WORD?0.42], where the number is its visual confidence (0-1). Unmarked words had confidence of at least 0.5. Low confidence is a hint, not proof of an error; high-confidence words are rarely wrong. Do not copy the marks or numbers into your answer.
\par\endgroup

\begingroup\footnotesize\ttfamily\raggedright
In the transcript, marks like <no speech 22.4-25.0 s> show stretches of at least 1.5 s in which the recognizer aligned no word. The speaker may be silent or listening there; isolated short words right next to such stretches are often spurious. Do not copy the marks into your answer.
\par\endgroup

\subsubsection{Streaming Prompt}
Each call receives the recognizer's text of the current 2-s chunk and of up to five preceding chunks (10\,s), never earlier LLM outputs, and returns the current chunk only.

\begingroup\footnotesize\ttfamily\raggedright
You correct the output of a streaming visual speech recognizer (lip reading) for continuous English speech.\par
Each request gives the recognizer's text for the CURRENT 2-second chunk. The text is uppercase without punctuation.\par
Typical lip-reading errors: visually similar words (P/B/M, F/V, T/D/N look alike), wrong word boundaries, misspelled names, wrong or dropped short function words.\par
Return the corrected text of the CURRENT chunk only.\par
The chunk may start or end in the middle of a sentence or a word sequence. Do not complete the sentence and do not add content that the recognizer output does not support.\par
Use uppercase letters, apostrophes and single spaces only. If the chunk is fine, return it unchanged.\par
Set decision to KEEP if your text is identical to the input, EDIT otherwise.\par
\par
You may also receive the recognizer's raw text for the previous 10 seconds. It is already committed, may contain errors, and must not be corrected or repeated. Use it only to understand the current chunk.
\par\endgroup

The output schema requires exactly \texttt{decision} (\texttt{KEEP} or \texttt{EDIT}) and \texttt{text} (string). Past chunks are separated by \texttt{|}, an empty past chunk is \texttt{(no words)}, and no past context is \texttt{(start of speech)}.

\begingroup\footnotesize\ttfamily\raggedright
PREVIOUS 10 SECONDS (raw, committed): <past chunks>\par
CURRENT CHUNK: <current chunk>
\par\endgroup

\subsubsection{Offline Prompt on LRS3}
The prompt concatenates the two instructions below and returns a JSON object with one string field, \texttt{text}. The input is the best hypothesis of the whole utterance and beam ranks 2--5 with their score gaps.

\begingroup\footnotesize\ttfamily\raggedright
You correct the transcript produced by a visual speech recognizer (lip reading from silent video) for ONE short clip (about 1 to 6 seconds) of English speech by one speaker, cut from a recorded public talk.\par
The input is the recognizer's transcript of the whole clip, decoded in one pass. It is uppercase without punctuation and may contain recognition errors. The clip may start or end in the middle of a sentence.\par
Typical lip-reading errors: visually similar words (P/B/M, F/V, T/D/N, K/G look alike; vowels are ambiguous), wrong word boundaries, misspelled names, wrong or dropped short function words.\par
Return the corrected transcript of the whole clip. Do not add content that the recognizer output does not support, do not summarize, and do not drop parts of the transcript.\par
Use uppercase letters, digits, apostrophes and single spaces only. If the transcript is fine, return it unchanged.
\par\endgroup

\begingroup\footnotesize\ttfamily\raggedright
You also receive the recognizer's other top-scoring decodes of the same clip (beam-search alternatives, ranked, each with its score gap to the best decode; more negative = less likely). Where they disagree with the transcript, the region is uncertain and the alternative wordings are evidence. They are noisy too; the transcript remains your starting point.
\par\endgroup

\begingroup\footnotesize\ttfamily\raggedright
TRANSCRIPT: <best hypothesis>\par
\par
ALTERNATIVE DECODES:\par
[2] (<score gap>): <second hypothesis>\par
...\par
[5] (<score gap>): <fifth hypothesis>
\par\endgroup

\section{LLM Memorization on LRS3}
\label{sec:supp-memorization}
We find no sign that the LLM's gain on LRS3 comes from having read LRS3. LRS3 is cut from TED talks whose transcripts were online long before the knowledge cutoff of the LLM (GPT-6.1-sol, April 30, 2026), so the LLM might recall the words instead of inferring them. The LLM is called without tools and cannot search. Two checks on the corrected text of Table~\ref{tab:lrs3-vsr} (15.53\%) test this.

\paragraph{Upper bound.} Words that the LLM could not have taken from the recognizer explain at most 0.66 of the 2.59 points gained. For each utterance, we take the words of the LLM output that are not in the best hypothesis and call a word \emph{out-of-beam} if none of the five hypotheses shown to the LLM contains it. Of the 277 such words that are correct, 212 (77\%) come from the hypotheses and 65 are out-of-beam. Counting all 65 as errors bounds the WER at 16.19\%, still below USR2.0 alone (18.12\% in our run with the text normalization of Table~\ref{tab:lrs3}, 17.6\% as reported). Some out-of-beam words are clearly inferable from context, for example \textsc{caraceal}$\to$\textsc{carousel} and \textsc{madison was hot}$\to$\textsc{not}. The bound does not cover recall that guides the choice among hypotheses, which the next check addresses.

\paragraph{Matched control.} If having read LRS3 helped, the LLM would correct LRS3 better than comparable text it cannot have read. We compare four text sets of 1,321 utterances each, all with the word count of the LRS3 test utterance of the same index (9,890 words in total).
\begin{itemize}
\item \textbf{C}, the LRS3 test references.
\item \textbf{D}, human transcripts of 47 talks published on ted.com between May and November 2026, after the cutoff (TED-Ed animations excluded), cut into fragments.
\item \textbf{E}, new utterances written for this check by another LLM (Claude Opus 5.5), which read LRS3 trainval utterances from other talks as style examples and followed the talk grouping of C. Only 2 of 491 eligible utterances share an 8-gram with any LRS3 text, both stock phrases (\textsc{so what i want to talk about today is}).
\item \textbf{B}, short invented talk passages by the same LLM without style examples, with fictional people and places, cut at fixed word counts.
\end{itemize}
Every set receives the same synthetic recognizer errors, so that recognition difficulty is equal.
\begin{itemize}\setlength{\itemsep}{0pt}
\item Each utterance gets the same numbers of substitutions, deletions, and insertions as the best USR2.0 hypothesis of the LRS3 utterance of that index.
\item Substitutions are frequent words with the same viseme sequence (CMUdict, 14 classes), deletions favor short words, and insertions are function words. The 2nd--5th hypotheses redraw the erroneous regions with score gaps sampled from the real ones.
\item The synthetic errors match the real USR2.0 output on LRS3 (WER 18.03\% against 18.12\%, exact best hypothesis 52.3\% against 52.3\%, exact among the top 5 67.8\% against 68.6\%).
\end{itemize}
All sets are corrected by the same LLM, effort, and prompt, once per utterance.

\begin{table}[t]
\centering
\caption{LLM correction with identical synthetic recognizer errors on four text sets (1,321 utterances each, WER 18.0\% before correction). LRS3 is not corrected better than text the LLM cannot have read. Online, published before the LLM's knowledge cutoff. Common, \% of words with Zipf frequency $\geq 5$. Types, distinct words. Removed, \% of errors removed. Exact, \% of wrong utterances made exact. OOB, \% of added out-of-beam words that are correct.}
\label{tab:supp-memorization}
\setlength{\tabcolsep}{3.5pt}
\resizebox{\columnwidth}{!}{%
\begin{tabular}{llccccccc}
\toprule
& Text & Online & Common & Types & WER & Removed & Exact & OOB\\
\midrule
C & LRS3 test & Yes & 84.6 & 2001 & 9.36 & 48.2 & 46.4 & 59.4\\
D & ted.com 2026 & No & 79.8 & 2260 & 11.28 & 37.5 & 38.4 & 50.3\\
E & LRS3-style & No & 82.8 & 1696 & \textbf{7.71} & \textbf{57.2} & \textbf{51.6} & \textbf{67.1}\\
B & Invented & No & 78.1 & 2057 & 10.86 & 39.8 & 39.5 & 51.9\\
\bottomrule
\end{tabular}}
\end{table}

\paragraph{Result.} Text the LLM cannot have read is corrected at least as well as LRS3 when it follows the LRS3 distribution (Table~\ref{tab:supp-memorization}).
\begin{itemize}\setlength{\itemsep}{0pt}
\item The LLM removes 9.0 points more of the errors in E than in C ([4.7, 13.5], bootstrap over talks, 2,000 resamples), and its out-of-beam words in E are more often correct.
\item It removes 10.7 points fewer in D than in C ([6.5, 15.1]), but D, like B, has fewer common words and more distinct words than C.
\end{itemize}
The newly published talks (D) alone would suggest an advantage for LRS3, but text that follows the LRS3 distribution without being readable by the LLM (E) is corrected even better, so the advantage tracks the text distribution rather than whether the LLM could have read the text. We cannot exclude a small recall effect.

\paragraph{Limitations.} E is somewhat easier than C, with fewer distinct words and more utterances starting with \textsc{and} or \textsc{so} (31\% against 21\%), so this gap could hide a small recall effect. The errors are synthetic and easier to correct than real recognizer errors (the LLM removes 48\% of them on C, against 14\% of the real errors on LRS3), so only the differences between the sets can be interpreted. D covers only 47 talks, and each LLM call was made once. The E utterances will be released with the code, and D only as the list of talks and the cutting script, because the transcripts belong to TED.

\section{LTTS, the Lip and Text-to-Speech Model, and Its Training}
\label{sec:supp-cpre}%
LTTS (lip and text-to-speech, Fig.~\ref{fig:supp-method-map}) is F5-TTS extended with a lip-motion input and trained on LRS3. This section gives its architecture, objective, data, and training, and the runs that led to it. All runs use a single seed. The few-step models derived from it are compared in Sec.~\ref{sec:supp-nfe}.

\paragraph{Training stages.}
\begin{enumerate}\setlength{\itemsep}{0pt}
\item \emph{Initialization.} All 364 reusable tensors of F5-TTS v1 Base~\cite{chen2025f5tts} (337.1M parameters) are loaded, and the lip encoder and the fusion module are newly initialized.
\item \emph{Curriculum run, 150 epochs.} Lip motion is ramped in with text on (planned for 300 epochs, stopped after its joint text-and-lip phase).
\item \emph{Teacher run, 150 epochs.} The epoch-150 weights are fine-tuned with random modality masks and a new optimizer. The \emph{teacher} is the epoch with the lowest lip-only validation loss, epoch 146.
\end{enumerate}
Continuing the teacher run to epoch 175 with identical settings gives the \emph{continued teacher}. It synthesizes the offline results of Table~\ref{tab:main-results} and is the ``Teacher'' of Fig.~\ref{fig:supp-nfe}, whose training budget matches that of the Reflow models. The four-step model used in streaming is distilled from the epoch-146 teacher (Sec.~\ref{sec:supp-nfe}).

\paragraph{Architecture.} The model has 355.1M parameters (DiT 331.6M, text embedding 5.5M, motion encoder 1.7M, fusion 16.3M), and at initialization it behaves exactly like F5-TTS.
\begin{itemize}\setlength{\itemsep}{0pt}
\item \emph{Backbone.} The DiT of F5-TTS v1 Base (width 1024, 22 layers, 16 heads) predicts the velocity from the noisy Mel spectrogram, the reference Mel (audio prompt), and the condition features.
\item \emph{Text.} The F5 text embedding (character tokens to 512 dimensions, four ConvNeXt layers). As in F5-TTS, text is not aligned to frames.
\item \emph{Lip motion.} At 25\,Hz, the 32 mouth points ($x$, $y$) pass through a depthwise convolution, an MLP to 512 dimensions, and two masked temporal convolution blocks.
\item \emph{Fusion.} Two bidirectional attention blocks (512 dimensions, 8 heads) attend over all text and lip tokens. Lip tokens carry sinusoidal positions from their time stamps, both modalities carry a modality embedding, and all output projections start at zero.
\item \emph{Readout.} A residual MLP along the token axis maps the fused tokens to Mel positions, so lip tokens reach Mel frames through attention and this learned readout rather than by interpolation. At initialization it copies the F5 text features and adds no lip contribution.
\end{itemize}

\paragraph{Objective.} As in F5-TTS, the model is trained with conditional flow matching on a linear path ($\sigma=0$). With the target Mel $x_1$, Gaussian noise $x_0$, and $t\sim U(0,1)$, it regresses the velocity $x_1-x_0$ at $(1-t)x_0+tx_1$. A contiguous span of 70--100\% of each segment, at a random position, is generated, and the rest is given as the clean audio prompt. The mean squared error is averaged over valid frames inside the span.

\paragraph{Conditioning.}
\begin{itemize}\setlength{\itemsep}{0pt}
\item \emph{Teacher run.} One condition is drawn per update for all GPUs, namely joint (text and lip), lip only, or text only, with probabilities 0.4, 0.4, and 0.2. Classifier-free-guidance dropout then removes both modalities and the audio prompt in 20\% of updates, and the audio prompt alone in 30\% of the others. The effective rates are 32\% joint, 32\% lip only, 16\% text only, and 20\% unconditional. The encoder of a masked modality receives no update.
\item \emph{Curriculum run.} The lip gate rises linearly from 0 to 1 over epochs 1--50 with text on, and both modalities are on in epochs 51--150. Lip motion is dropped in 20\% and the audio prompt in 30\% of steps.
\end{itemize}

\paragraph{Data.}
\begin{itemize}\setlength{\itemsep}{0pt}
\item \emph{Segments.} LRS3~\cite{afouras2018lrs3} pretrain and trainval utterances, split at word boundaries into segments of at most 30\,s. 159,102 training segments (437.4\,h, 5,089 videos, median 7.7\,s) and 1,200 validation segments (1.15\,h, 913 videos, median 3.0\,s). All validation videos also occur in training, so the validation loss does not measure generalization to unseen speakers. LRS3 test is not used.
\item \emph{Audio target.} The 100-bin, 24-kHz log-Mel spectrogram of F5-TTS, with the empty high band filled as described below. No loudness normalization is applied.
\item \emph{Text.} The transcript restricted to words fully inside the segment, in sentence case, tokenized with the F5-TTS vocabulary (2,545 tokens).
\item \emph{Lip motion.} The 32 mouth keypoints (16 outer, 16 inner) of Sapiens2-0.4B~\cite{khirodkar2026sapiens2} at 25\,Hz, aligned per utterance to the median position of five eye and nose anchors by a similarity transform and scaled by the inter-eye distance. Frames are not smoothed or interpolated, and undetected frames are marked invalid (99.3\% of frames are valid in a sample of 1,000 utterances).
\end{itemize}

\paragraph{High-band filling.} LRS3 audio is sampled at 16\,kHz, so Mel bins 88--99 (8--12\,kHz) are empty, which puts the Vocos~\cite{siuzdak2024vocos} input out of distribution. On loading, bin $88+k-1$ ($k=1,\dots,12$) is raised to $\max(\text{value}, b-0.12k)$, where $b$ is the mean of bins 84--87 of the same frame. Lower bins are unchanged, and generated spectrograms are not modified. Over 151,819 clips, this lowers the L1 error of Vocos resynthesis from 0.240 to 0.131 (effect on speech in Table~\ref{tab:supp-highband}).

\paragraph{Training configuration.} Table~\ref{tab:supp-ltts-config} lists the settings. Validation runs at the end of every epoch on the 1,200 validation segments with fixed seeds. In the teacher run it uses no dropout and reports lip only, joint, and text only, and checkpoints are selected on lip only because that is the main use at inference. In the curriculum run, validation applies the training-time drops, so its values are not comparable with those of the teacher run.

\begin{table}[t]
\centering
\caption{Training configuration of the curriculum run and the teacher run.}
\label{tab:supp-ltts-config}
\footnotesize
\setlength{\tabcolsep}{3pt}
\begin{tabular}{@{}lll@{}}
\toprule
 & Curriculum run & Teacher run\\
\midrule
Initialization & F5-TTS v1 Base & curriculum run, ep.\ 150\\
Conditioning & lip ramp, then joint & random modality mask\\
Learning rate & $7.5\times10^{-5}$ & $2.5\times10^{-5}$\\
Epochs (updates) & 150/300 planned (28,161) & 150 (28,161)\\
Wall-clock time & 12.2\,h & 11.6\,h\\
\midrule
Optimizer & \multicolumn{2}{l}{AdamW (weight decay 0.01)}\\
Schedule & \multicolumn{2}{l}{310-update linear warm-up, then constant}\\
EMA / gradient clip & \multicolumn{2}{l}{none / 1.0}\\
Batch per GPU & \multicolumn{2}{l}{$\le$102,400 padded Mel frames, $\le$2,048 segments}\\
Hardware & \multicolumn{2}{l}{8$\times$H200, bf16, FlashAttention}\\
\bottomrule
\end{tabular}
\end{table}

\begin{figure}[t]
  \centering
  \includegraphics[width=\columnwidth]{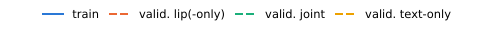}\\
  \includegraphics[width=0.49\columnwidth]{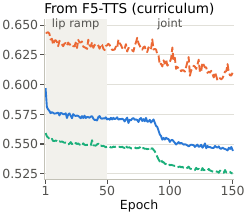}\hfill
  \includegraphics[width=0.49\columnwidth]{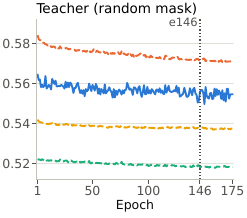}
  \caption{Per-epoch losses of LTTS. Left, curriculum run from F5-TTS (shaded, lip ramp), whose validation applies training-time drops and reports lip only and the epoch's curriculum condition (joint after epoch 50). Right, teacher run with random modality masks, epochs 1--150 and the continuation to 175 with identical settings, validated without drops. Dotted line, the selected teacher (epoch 146). Training loss is the epoch mean under the sampled conditions. The two panels are not comparable in value.}
  \label{fig:supp-ltts-loss}
\end{figure}

\paragraph{Losses.} The teacher uses the lip input and depends on its content. On the validation segments, its lip-only loss (0.5649) is 0.0290 lower than without any condition and 0.0502 lower than with lip motion shuffled across segments. This evaluation uses other settings than the epoch-end validation, so its absolute values differ. Fig.~\ref{fig:supp-ltts-loss} shows the per-epoch losses.
\begin{itemize}\setlength{\itemsep}{0pt}
\item \emph{Curriculum run.} The training loss falls from 0.596 at epoch 1 to 0.545 at epoch 150.
\item \emph{Teacher run.} The lip-only validation loss falls slowly from 0.584 to its minimum of 0.5714 at epoch 146 (0.5723 at epoch 150). The continuation reaches 0.5706 at epoch 166 and 0.5711 at epoch 175. The joint and text-only losses change little (0.522 to 0.518 and 0.542 to 0.538 over 175 epochs).
\end{itemize}

\paragraph{Lip-motion ablation.} The lip motion decides when the words are spoken (Table~\ref{tab:supp-lipabl}). We regenerate 60 AVOLA-360 clips (20 per setting, seed 20261122, among the 341 clips with LSE) offline from the same LLM-corrected text, reference clip, and noise, under three lip conditions.
\begin{itemize}\setlength{\itemsep}{0pt}
\item \emph{Own lip motion} is C3LS as evaluated. With the continued teacher it reproduces the audio of Table~\ref{tab:main-results} bit for bit.
\item \emph{Text only} masks the lip input as in training, where 16\% of the teacher's updates were text only.
\item \emph{Other clip's lip motion} gives the motion of a different clip, which tests whether the content of the motion matters.
\end{itemize}
\begin{itemize}\setlength{\itemsep}{0pt}
\item \emph{Without lip motion, synchronization is lost.} LSE-C falls from 7.43 to 0.53 for the continued teacher, and less of the speech falls inside the target's speaking intervals (0.85 against 0.96 of the energy).
\item \emph{Wrong lip motion moves the speech to the wrong times.} The speech follows the donor clip, its share inside the target's intervals drops to near the chance level of 0.77, and WER is worse than with no lip motion at all.
\item \emph{The content also suffers without correct timing.} WER doubles for the continued teacher (12.0\% to 24.4\%) and triples for the four-step model. Part of this rise comes from the windowed synthesis, which keeps the middle 4\,s of each 7-s window, so words placed at the wrong time are cut or repeated at window boundaries.
\end{itemize}
The four-step model was trained with the same random modality masks according to its configuration, but we could not verify from the logged configuration alone how the masks entered the Reflow loss. Each condition was run once.

\begin{table}[t]
\centering
\caption{Lip-motion ablation of LTTS (60 AVOLA-360 clips, offline, same text, reference, and noise). Without the clip's own lip motion, synchronization is lost and WER rises. Continued teacher, the epoch-175 LTTS of Table~\ref{tab:main-results} offline (64 steps). Four-step, the Reflow + Adversarial model. In-speech, share of generated energy inside the target's speaking intervals (0.77 if spread evenly).}
\label{tab:supp-lipabl}
\footnotesize
\setlength{\tabcolsep}{3pt}
\resizebox{\columnwidth}{!}{%
\begin{tabular}{@{}llccccc@{}}
\toprule
Model & Lip input & WER $\downarrow$ & LSE-D $\downarrow$ & LSE-C $\uparrow$ & UTMOS $\uparrow$ & In-speech\\
\midrule
Continued teacher & own & \textbf{12.01} & 7.41 & 7.43 & \textbf{3.36} & 0.956\\
 & none (text only) & 24.42 & 14.28 & 0.53 & 3.02 & 0.853\\
 & other clip & 54.39 & 14.98 & 0.45 & 2.70 & 0.770\\
\midrule
Four-step & own & 12.45 & \textbf{7.38} & \textbf{7.47} & 2.97 & \textbf{0.966}\\
 & none (text only) & 39.95 & 13.71 & 0.49 & 1.39 & 0.857\\
 & other clip & 60.58 & 14.67 & 0.43 & 1.54 & 0.781\\
\bottomrule
\end{tabular}}
\end{table}

\paragraph{Earlier runs.} Table~\ref{tab:supp-ltts-runs} lists the runs that preceded the teacher. The teacher recipe was first run without the high-band filling, where it also selected epoch 146. Extending that run toward 1,000 epochs gave its lowest validation loss at epoch 323 and then diverged (stopped at epoch 336). Runs without the filling have different Mel targets, so their losses are not comparable with those of filled runs.

\begin{table}[t]
\centering
\caption{LTTS training runs (single seed). Best validation loss and its epoch as recorded by each run. Fill, high-band filling of the Mel target. Only rows with the same Mel target and validation condition are comparable.}
\label{tab:supp-ltts-runs}
\footnotesize
\setlength{\tabcolsep}{2.5pt}
\begin{tabular}{@{}lcccc@{}}
\toprule
Run & Fill & Init. & Epochs & Best val.\ (ep.)\\
\midrule
Short curriculum (10/10/10) & -- & F5 & 30 & 0.57567 (30)\\
Curriculum & -- & F5 & 300 & 0.57689 (297)\\
\quad + random mask & -- & ep.\ 150 & 150 & 0.58029 (146)\\
\quad\quad extended toward 1,000 & -- & ep.\ 150 & 186$^\dagger$ & 0.57632 (323)\\
Curriculum & \checkmark & F5 & 150 of 300 & 0.60338 (138)\\
\quad + random mask (teacher) & \checkmark & ep.\ 150 & 150 & 0.57140 (146)\\
\quad\quad continuation & \checkmark & ep.\ 150 & 175 & 0.57060 (166)\\
\bottomrule
\end{tabular}\\[2pt]
{\scriptsize $^\dagger$Epochs 151--336 of the random-mask schedule, diverged after epoch 329.}
\end{table}

\paragraph{Effect of the high-band filling on speech.} The filling raises UTMOS by about 1.1 and slightly lowers WER, both for vocoder resynthesis and for the trained model (Table~\ref{tab:supp-highband}).
\begin{itemize}\setlength{\itemsep}{0pt}
\item \emph{Resynthesis (a).} Mel spectrograms of the same clips, computed with the training code without and with the filling, are converted by the same Vocos. With the filling, UTMOS rises by 1.16 [1.14, 1.18] on LRS3 test (higher for 99.9\% of clips) but stays 0.27--0.30 below the original audio. The audio is also closer to the original below 8\,kHz, most of all in 0--2\,kHz (Mel L1 0.203 to 0.150, multi-resolution STFT loss 0.957 to 0.799, log-spectral distance 7.67 to 7.37\,dB, better for 99.9--100\% of clips).
\item \emph{Trained model (b).} The teacher and the run with the same recipe but without the filling (both epoch 146) generate LRS3 test with 32 steps, EPSS, CFG 1, and identical noise. The filled model scores 1.10--1.13 higher UTMOS and 0.50--1.08 points lower WER, although its Mel is slightly farther from the target in the shared 0--8\,kHz bins (L1 +0.006 to +0.013).
\end{itemize}
Two limits apply. All four measures resample to 16\,kHz, so the filled band itself is not scored. The model-level UTMOS gain also equals the resynthesis gain (+1.16), so it may mostly reflect how Vocos responds to the filled band rather than a better model. Applying the filling to the output of the unfilled model before Vocos would separate the two, which we have not run. Part (b) uses one seed and one sampling setting, and the two models were trained with different code versions.

\begin{table*}[t]
\centering
\caption{Effect of the high-band filling on speech, filled minus unfilled (95\% CIs where recorded). (a)~Vocos resynthesis of Mel spectrograms of the same clips (LRS3 test, 1,321 clips, and the LTTS validation set, 1,200). (b)~LTTS with and without the filling (epoch 146, NFE 32, CFG 1) on LRS3 test, with the clip's own first 25\% (1,321 clips) or the same speaker's previous clip (1,179) as audio prompt. All measures operate at 16\,kHz.}
\label{tab:supp-highband}
\small
\setlength{\tabcolsep}{8pt}
\begin{tabular}{@{}lcccc@{}}
\toprule
 & \multicolumn{2}{c}{(a) Vocos resynthesis} & \multicolumn{2}{c}{(b) TTS model}\\
\cmidrule(lr){2-3}\cmidrule(lr){4-5}
 & Test & Valid. & Own prompt & Prev.\ clip\\
\midrule
UTMOS & $+1.16$ [1.14, 1.18] & $+1.11$ & $+1.10$ [1.08, 1.12] & $+1.13$\\
DNSMOS OVRL & $+0.27$ & $+0.27$ & $+0.22$ & $+0.23$\\
Parakeet-TDT WER (pt) & $-0.31$ [$-0.62$, 0.02] & $-0.31$ & $-0.50$ [$-0.83$, $-0.19$] & $-1.08$ [$-1.63$, $-0.54$]\\
Mel L1, 0--8\,kHz & $-0.053$ & -- & $+0.006$ & $+0.013$\\
\midrule
UTMOS, filled & 3.31 & 3.24 & 3.59 & 3.72\\
UTMOS, unfilled & 2.14 & 2.12 & 2.49 & 2.59\\
UTMOS, original & 3.57 & 3.54 & -- & --\\
\bottomrule
\end{tabular}
\end{table*}

\section{Distilled Lip-Landmark Extractor}
\label{sec:supp-lipdit}
The lip motion that conditions LTTS comes from a small student model distilled from Sapiens2~\cite{khirodkar2026sapiens2} (Fig.~\ref{fig:supp-method-map}). LTTS is trained on Sapiens2 landmarks (Sec.~\ref{sec:supp-cpre}), but Sapiens2 is far too slow for inference. The selected student passes every accuracy criterion fixed in advance and runs at 3,346 frames/s. This section explains why Sapiens2 is the teacher, which students we tried, and how the selected one is used.

\paragraph{Why Sapiens2 landmarks.} Sapiens2 has the lowest temporal jitter of three extractors compared before training LTTS, at the highest cost (Table~\ref{tab:supp-lip-extractor}, 120 clips, 11,002 frames). We also trained the curriculum run with eight other landmark sets in place of Sapiens2 (Table~\ref{tab:supp-lip-provider}). Four of them (RTMPose and PIPNet WFLW-98, MediaPipe blendshapes, SPIGA-98) reach lower validation losses than Sapiens2 over the same epochs, and four reach higher ones. These runs were stopped at epochs 83--97 with one seed, and we did not evaluate their speech, so they do not show that another landmark set would give better speech.

\begin{table}[t]
\centering
\caption{Lip-motion extractors on 120 clips (11,002 frames). Sapiens2 has the lowest jitter but runs at 1.27 frames/s.}
\label{tab:supp-lip-extractor}
\footnotesize
\setlength{\tabcolsep}{3pt}
\begin{tabular}{@{}lccccc@{}}
\toprule
Extractor & FPS & Failure & Jitter p95 & Motion/jitter & Scale err.\\
\midrule
Sapiens2-0.4B~\cite{khirodkar2026sapiens2} & 1.27 & 0.200\% & \textbf{0.0469} & 1.25 & 0.0145\\
MediaPipe~\cite{lugaresi2019mediapipe} & 56.0 & 2.754\% & 0.0828 & 1.13 & 0.0528\\
3DDFA-V2~\cite{guo2020towards} & 79.4 & 0\% & 0.7360 & 1.04 & 0.0199\\
\bottomrule
\end{tabular}
\end{table}

\begin{table}[t]
\centering
\caption{Curriculum runs of LTTS with other landmark sets. Best validation loss up to the stopping epoch, and the difference from Sapiens2 over the same epochs (negative, lower than Sapiens2). Single seed, stopped before completion.}
\label{tab:supp-lip-provider}
\footnotesize
\setlength{\tabcolsep}{3pt}
\begin{tabular}{@{}lccc@{}}
\toprule
Landmarks & Stopped (ep.) & Best val.\ (ep.) & $-$ Sapiens2\\
\midrule
FAN-68 & 97 & 0.62698 (76) & $+0.0118$\\
InsightFace-106 & 97 & 0.62701 (66) & $+0.0118$\\
MediaPipe-478 & 96 & 0.62727 (81) & $+0.0121$\\
MediaPipe blendshapes-52 & 95 & 0.60676 (89) & $-0.0085$\\
OpenSeeFace-66 & 95 & 0.62668 (81) & $+0.0115$\\
PIPNet WFLW-98 & 89 & 0.61862 (84) & $-0.0088$\\
RTMPose WFLW-98 & 89 & 0.60780 (89) & $-0.0196$\\
SPIGA-98 & 83 & 0.62454 (80) & $-0.0029$\\
\midrule
Sapiens2 (reference) & 150 & 0.60338 (138) & --\\
\bottomrule
\end{tabular}
\end{table}

\paragraph{Teacher and target.} The teacher is the 0.4B Sapiens2 pose model (308 keypoints at 1024$\times$768) on person boxes from a DETR detector. It had the lowest failure rate of the 0.4B, 0.8B, and 1B models on 30 clips (0.709\% against 1.451\% and 13.475\%). It runs at 4.89 frames/s on four RTX A6000 GPUs, which would take about 92 days for LRS3, and running it on every fifth or tenth frame with optical-flow tracking in between failed on 38\% and 56\% of frames. The students regress 37 of its keypoints, the 32 mouth points and 5 eye and nose anchors. All errors below are measured on the mouth points after the similarity transform to the anchors, which is what LTTS receives.

\paragraph{Acceptance criteria.} The criteria were fixed before training, on 60 LRS3 test clips (5,434 frames) used only after model selection.
\begin{itemize}\setlength{\itemsep}{0pt}
\item 95th-percentile point error $\le$0.20 and 99th percentile $\le$0.40 (normalized units), with mean error $\le$0.08 as an auxiliary criterion.
\item Correlation of frame-to-frame mouth motion with the teacher $\ge$0.85.
\item Jitter (RMS frame-to-frame change in non-speech intervals) at most 1.2 times that of the teacher.
\item Model-only processing of LRS3 within 15\,h on four H200 GPUs.
\end{itemize}

\paragraph{Students.} Only a clip-level video transformer passes every criterion (Table~\ref{tab:supp-lipdit}, in the order tried).
\begin{itemize}\setlength{\itemsep}{0pt}
\item \emph{Frame-level models fail on the tail and on motion.} A MobileNetV3-Small regressing coordinates (1.6M parameters, 48 training clips) is close to a constant predictor (mean error 0.726 against 0.781 for the training mean). Heatmaps with HRNet-W32 (29.3M) reduce the mean error by 72\%, and more teacher data (1,800 clips, 2.0\,h) lowers it to 0.070. The 99th percentile, motion correlation, and jitter still fail. A wider HRNet-W48 meets the 99th percentile but fails the 95th, and temporal blocks with a frame-difference loss fix neither motion nor jitter.
\item \emph{The video transformer passes} (about 49M parameters). A video encoder (3D-convolution stem, 12 layers of divided space--time attention, width 384) reads 128-pixel face crops normalized to a canonical pose, 37 point queries read the encoder by cross-attention, and a 6-layer point transformer outputs the coordinates. It is trained on 31,344 LRS3 trainval clips (2.66M frames) with a masked L1 loss on the points and on their frame-to-frame differences (40k steps, batch of 32 windows of 32 frames, AdamW at $3\times10^{-4}$, EMA 0.999, one H200). Data and input changed together with the architecture, so the gain cannot be attributed to the architecture alone.
\item \emph{Generative variants fail the 99th percentile.} Diffusion Forcing and Rectified Flow versions of the same network stay above 0.73, also with up to 64 steps, a Heun solver, an ensemble of 8, or other seeds. The teacher is nearly deterministic, so a generative student brings no benefit.
\end{itemize}

\begin{table*}[t]
\centering
\caption{Lip-landmark students on 60 fixed LRS3 test clips. Only the regression video transformer passes every criterion. Error of the normalized mouth points (mean, 95th and 99th percentiles), motion correlation and jitter relative to the teacher, and model-only speed (A6000 for the first five rows, H200 for the rest). Bold, passes the criterion. --, not recorded.}
\label{tab:supp-lipdit}
\small
\setlength{\tabcolsep}{6pt}
\begin{tabular}{@{}lccccccr@{}}
\toprule
Student & Training clips & Mean & p95 & p99 & Motion corr. & Jitter & frames/s\\
\midrule
MobileNetV3-S, coordinates & 48 & 0.726 & 2.265 & -- & 0.314 & 1.33$\times$ & 14,451\\
HRNet-W32, heatmaps & 48 & 0.205 & 1.073 & -- & 0.599 & 1.69$\times$ & 612\\
\quad + more teacher data & 1,800 & \textbf{0.070} & \textbf{0.144} & 0.541 & 0.698 & 1.40$\times$ & 615\\
\quad\quad HRNet-W48 & 1,800 & \textbf{0.074} & 0.203 & \textbf{0.332} & 0.682 & 1.44$\times$ & 420\\
\quad\quad + temporal blocks & 1,800 & \textbf{0.068} & \textbf{0.148} & 0.559 & 0.690 & 1.38$\times$ & 630\\
\midrule
Video DiT, regression (used) & 31,344 & \textbf{0.060} & \textbf{0.179} & \textbf{0.352} & \textbf{0.868} & \textbf{0.78}$\times$ & 3,346\\
\quad Diffusion Forcing, 4 steps & 31,344 & \textbf{0.080} & \textbf{0.190} & 0.997 & \textbf{0.865} & \textbf{0.84}$\times$ & 2,740\\
\quad Rectified Flow, 4 steps & 31,344 & 0.081 & \textbf{0.162} & 1.075 & \textbf{0.872} & \textbf{0.82}$\times$ & 2,697\\
\quad Rectified Flow, 64 steps & 31,344 & \textbf{0.074} & \textbf{0.170} & 0.731 & \textbf{0.854} & \textbf{0.84}$\times$ & 590\\
\midrule
\multicolumn{8}{@{}l}{Criterion: mean $\le$0.08 (auxiliary), p95 $\le$0.20, p99 $\le$0.40, motion $\ge$0.85, jitter $\le$1.20$\times$}\\
\bottomrule
\end{tabular}
\end{table*}

\begin{figure}[t]
  \centering
  \includegraphics[width=0.62\columnwidth]{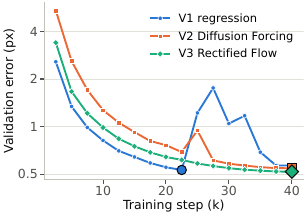}
  \caption{Validation error of the video-transformer students (crop pixels, log scale, EMA weights, 128 clips). Large markers, selected checkpoints. The regression student (V1, used in C3LS) is taken at step 22,500, before the instability after step 24k.}
  \label{fig:supp-lipdit-val}
\end{figure}

\paragraph{Selected student.} The selected student follows the teacher within about 0.6 pixels in the 128-pixel crop, also on one-minute AVOLA-360 videos.
\begin{itemize}\setlength{\itemsep}{0pt}
\item \emph{Checkpoint.} Step 22,500, before the validation error rose sharply after about 24k steps (Fig.~\ref{fig:supp-lipdit-val}).
\item \emph{Inference.} 32-frame windows with half overlap, blended with triangular weights. The extractor takes a real-time factor of about 0.043 on an RTX A6000, excluding the canonical face crop.
\item \emph{Accuracy.} The 37 points deviate from the teacher by 0.54 pixels on average on the 60 fixed clips. On 53 one-minute AVOLA-360 videos processed end to end, they deviate by 0.61 pixels (0.60, 0.65, and 0.61 for S1--S3), and the mouth opening follows the teacher with a median correlation of 0.990.
\item \emph{Tail on LRS3.} On all 1,321 LRS3 test clips, the normalized error has a heavy tail (mean 0.125, median 0.046, 99th percentile 0.93), although crop-space errors stay small (mean 0.59 pixels). We suspect that the anchor normalization breaks on some low-quality clips, which have not been identified.
\end{itemize}

\paragraph{Mismatch with LTTS training.} LTTS is trained on Sapiens2 landmarks and receives student landmarks at inference. We have not compared LTTS outputs (WER, quality, or synchronization) with the two as input, so the effect of this mismatch on the speech is not measured.

\section{Method, Acceleration, and Latency Details}
\label{sec:supp-method}
This section covers what makes C3LS run in real time (Fig.~\ref{fig:supp-method-map}). Recognition becomes 37 times cheaper with a lower overall WER (the gain comes from dialogues), synthesis needs only four steps, and 99.87\% of streaming windows finish within their 2-s period.

\paragraph{Streaming rules.} Previously committed text and audio are never revised, and only the current chunk may change before it is emitted. The LLM never receives the reference transcript or later recognizer text. The current recognizer hypothesis uses the declared visual window including the 1-s lookahead, so conditioning on past text alone does not make the whole visual pipeline strictly causal. Text and lip motion are separate conditions of LTTS, so that the text decides what is said and the motion when it is said.

\paragraph{Recognizer acceleration.}
\label{sec:supp-accel}
Our streaming recognizer has a lower WER than the default decoding of USR2.0 at 1/37 of its RTF (Table~\ref{tab:supp-vsr-speed}, all 360 clips, 2--2--1 windows). By default (beam 40, joint attention and CTC scores), USR2.0 needs 5.6\,s per 2-s window, 99\% of it in the autoregressive beam search.
\begin{enumerate}\setlength{\itemsep}{0pt}
\item \emph{Exact speed-ups.} The cross-attention keys and values of the visual features are computed once per window instead of at every step, beam scores and indices move between GPU and CPU in batches, and the search stops at the official end detection instead of the maximum length. All 1,321 LRS3 test hypotheses stay identical, and recognition becomes 3.58$\times$ faster.
\item \emph{Greedy decoding.} The streaming recognizer decodes greedily without CTC scores (compiled). Narrowing the beam alone raises the WER of S3 dialogues, mainly through insertions while the target is silent and the partner speaks (6.9\% to 19.2\% of reference words at beam 1).
\item \emph{Skipping blank chunks.} The recognizer commits empty text when its visual CTC output is blank on every frame of the chunk, which uses only the video. This removes most insertions (4.0\%).
\end{enumerate}
The offline recognizer keeps beam 40. For synthesis in streaming, LTTS is distilled to four sampling steps (next paragraph), whereas offline synthesis uses the continued teacher with 64 steps (Sec.~\ref{sec:supp-exp}). In streaming, LTTS generates its own 4--2--1 span conditioned on the text committed so far, the current chunk, and the lookahead words.

\begin{table}[t]
\centering
\caption{Recognizer acceleration on AVOLA-360 (360 clips, 2--2--1 windows, one RTX A6000, FP32). The last row is both faster and more accurate than the default. WER (\%) of the committed text, and RTF of the recognizer alone, excluding initialization and compilation. Each row adds to the previous one, and indented rows replace only the beam.}
\label{tab:supp-vsr-speed}
\footnotesize
\setlength{\tabcolsep}{2.5pt}
\begin{tabular}{@{}lccccc@{}}
\toprule
Decoding & S1 & S2 & S3 & All & RTF\\
\midrule
Default (beam 40, attention + CTC) & 12.60 & 21.66 & 30.79 & 21.50 & 3.046\\
+ K/V cache, batching, end detection & 12.60 & 21.66 & 30.79 & 21.50 & 0.676\\
\quad beam 5 & 12.62 & 21.67 & 36.19 & 23.17 & 0.145\\
\quad beam 1 & 12.88 & 22.40 & 43.42 & 25.75 & 0.104\\
Greedy, no CTC score, compiled & 12.89 & 22.43 & 44.96 & 26.24 & 0.094\\
+ skip blank-CTC chunks (ours) & 12.89 & 22.39 & 28.23 & 21.07 & 0.083\\
\bottomrule
\end{tabular}
\end{table}

\begin{figure}[t]
  \centering
  \includegraphics[width=\columnwidth]{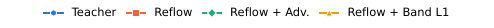}\\
  \includegraphics[width=0.49\columnwidth]{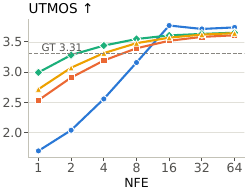}\hfill
  \includegraphics[width=0.49\columnwidth]{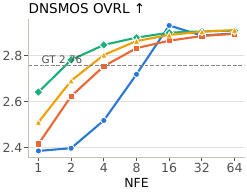}\\[2pt]
  \includegraphics[width=0.49\columnwidth]{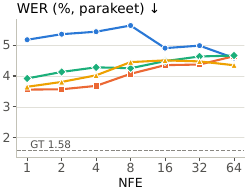}\hfill
  \includegraphics[width=0.49\columnwidth]{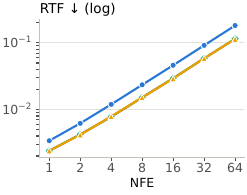}\\[2pt]
  \includegraphics[width=0.49\columnwidth]{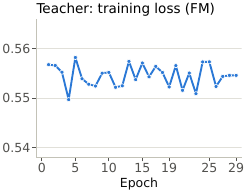}\hfill
  \includegraphics[width=0.49\columnwidth]{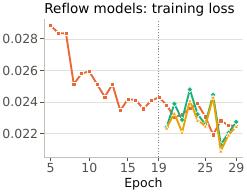}
  \caption{LTTS against the number of function evaluations (NFE, log scale) on LRS3 test. Reflow + Adversarial is best up to eight steps. Top rows, UTMOS, DNSMOS OVRL, WER (Parakeet-TDT), and RTF on 1,179 clips whose speaker reference is the same speaker's previous clip. All models share the starting checkpoint and training budget. Teacher uses guidance 1.0 and the EPSS schedule, and the Reflow models no guidance and uniform steps. Dashed lines, the ground-truth Mel spectrogram resynthesized by the same Vocos. The three Reflow models have nearly identical RTF, so their lines overlap. Bottom row, training loss over the matched 29 epochs after the shared teacher checkpoint (epoch 0). Left, the teacher's flow-matching loss. Right, the Reflow loss of Reflow and of the two models that branch from it at epoch 19 (dotted line), shown from epoch 5 (epochs 1--4 are off scale).}
  \label{fig:supp-nfe}
\end{figure}

\paragraph{Number of function evaluations.}
\label{sec:supp-nfe}
At the four steps used by C3LS in streaming, Reflow with an adversarial loss gives the best quality, 0.880 UTMOS above the teacher at the same step count (Fig.~\ref{fig:supp-nfe}). The comparison uses the 1,179 LRS3 test clips whose speaker reference is the same speaker's previous clip, and every setting succeeds on all of them.

\paragraph{Few-step models.} All start from the teacher (epoch 146) and add the same budget of 29 epochs.
\begin{itemize}\setlength{\itemsep}{0pt}
\item \emph{Teacher} continues flow-matching training.
\item \emph{Reflow} trains with online Reflow.
\item \emph{Reflow + Adversarial} runs 19 epochs of Reflow and then 10 epochs with an added adversarial loss.
\item \emph{Reflow + Band L1} (ablation) replaces the adversarial term with a band-weighted L1 regression of the same quantity, the student's one-step output against the teacher's 32-step output, with the same Mel bands, band weights, and adaptive weighting.
\end{itemize}

\paragraph{Few-step results.}
\begin{itemize}\setlength{\itemsep}{0pt}
\item \emph{Quality.} From one to eight steps, Reflow + Adversarial has the highest UTMOS (2.996 at NFE 1 and 3.439 at NFE 4, against 2.539 and 3.193 for Reflow and 1.702 and 2.559 for Teacher). The teacher is best only from NFE 16 (3.771 against 3.608), so at four steps Reflow + Adversarial is 0.332 below the teacher's best score.
\item \emph{The adversarial term matters.} Reflow + Band L1 lies between Reflow and Reflow + Adversarial at every step count (3.316 at NFE 4), so it recovers about half of the adversarial gain.
\item \emph{Content.} WER stays between 3.6\% and 5.6\% in all settings (1.6\% for the resynthesized ground truth), and both Reflow models have a lower WER than the teacher from 1 to 32 steps. Reflow + Band L1 has 3.65--4.50\% (4.02\% at NFE 4).
\end{itemize}

\paragraph{Few-step caveats.} The sampling settings are each model's own and are not matched. The teacher uses classifier-free guidance 1.0 and the EPSS schedule, and the Reflow models use no guidance and uniform steps. With the schedules swapped at NFE 16, UTMOS is 3.532 for Teacher, 3.588 for Reflow, 3.635 for Reflow + Adversarial, and 3.625 for Reflow + Band L1, so the ordering at 16 steps depends on the schedule. The dashed reference is the ground-truth Mel spectrogram resynthesized by the same Vocos (UTMOS 3.31, as in Table~\ref{tab:supp-highband}a), which scores below the original audio (3.57). Several settings exceed even the original audio, which does not mean that the speech is more natural than the original, because UTMOS is a learned estimate.

\paragraph{Few-step training losses.} The Reflow loss does not separate the three Reflow models, although their UTMOS differs (bottom row of Fig.~\ref{fig:supp-nfe}). The teacher's flow-matching loss stays nearly flat (training 0.550--0.558, validation 0.5706--0.5724). The Reflow loss drops within the first few epochs (validation 0.199 before training, 0.026 at epoch 10, 0.023 at epoch 29), and the two branches end close to Reflow (0.0228 and 0.0226 against 0.0229). The two losses are different objectives, so the panels are not comparable in scale.

\paragraph{Latency accounting.} The delays are computed from the measured processing time of each window.
\begin{itemize}\setlength{\itemsep}{0pt}
\item \emph{Notation.} For window $t$, $e_t=2t$\,s is the end of its committed interval, $a_t=e_t+\ell$ the arrival of its last required frame (lookahead $\ell=1$\,s for 6--2--1), $q_t$ its processing time, and $f_t$ the completion of its audio.
\item \emph{Completion.} With sequential processing, $f_t=\max(a_t,f_{t-1})+q_t$, so a slow window also delays the following windows of the same clip.
\item \emph{Delays.} The arrival-relative delay is $d_t^{\rm arrival}=f_t-a_t$, the interval-relative delay is $d_t^{\rm interval}=f_t-e_t=\ell+d_t^{\rm arrival}$, and the time to first audio is $f_1$, from the start of the video.
\end{itemize}
RTF divides the total processing time by the output duration and excludes waits for incoming frames, so an RTF below one does not by itself show uninterrupted real-time output, whereas the delay tail does. Audio completion is not device playback, and the precomputed visual standardization and model initialization are not included.

\begin{figure}[t]
  \centering
  \includegraphics[width=\columnwidth]{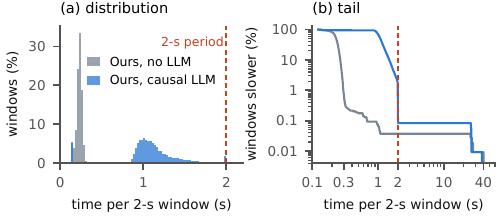}
  \caption{Processing time per 2-s window of C3LS in streaming on AVOLA-360 (6--2--1, 10,800 windows per system, one H200 GPU). Almost every window finishes within the 2-s period. (a)~Distribution up to 2.2\,s, with slower windows in the last bin. (b)~Share of windows slower than a given time (log scales). Dashed, the 2-s period. The plateau beyond 2\,s consists of isolated recognizer stalls of 25--40\,s.}
  \label{fig:supp-latency}
\end{figure}

\paragraph{Real-time operation.}
\label{sec:supp-latency}
C3LS keeps pace with the video in 356 of the 360 clips without the LLM and in 347 with it (Fig.~\ref{fig:supp-latency}, Table~\ref{tab:supp-latency}). The output keeps pace when each window finishes within the 2-s period after which the next one arrives. We logged the processing time of every 2-s window (recognition, waiting for the LLM, and synthesis) in 6--2--1 runs with a fixed reference voice, 360 clips $\times$ 30 windows, each clip processed in order on one H200 GPU. Table~\ref{tab:main-results} reuses the RTF of the causal LLM from these runs. Its RTF for ours without the LLM (0.130) comes from a run with a fixed reference voice like these runs, which give 0.119 here, and the reference voice does not change the computation.
\begin{itemize}\setlength{\itemsep}{0pt}
\item \emph{Window time.} The median is 0.23\,s without the LLM and 1.08\,s with it, and 99\% of windows finish within 0.30\,s and 1.99\,s. In total, 99.96\% and 99.87\% of windows finish within 2\,s.
\item \emph{Delay.} The median arrival-relative delay is 0.23\,s and 1.09\,s (interval-relative 1.23\,s and 2.09\,s), and the first audio is complete 3.16\,s and 4.05\,s after the video starts (at most 3.30\,s and 5.00\,s).
\item \emph{Tail.} Because a slow window delays the following ones, 61 (0.56\%) and 166 (1.54\%) windows complete more than 2\,s after their last frame, all in the 4 and 13 clips that contain a window over 2\,s.
\end{itemize}
The slow windows are of two kinds. Most are isolated recognizer stalls of 25--40\,s in a few S3 windows (4 without the LLM, 9 with it). In a later reproduction on an RTX A6000, an unusually long decode failed a guard on the cached compiled graph and triggered a recompilation, taking 38.2\,s of a 38.6\,s decode, which is one mechanism for the stalls but not necessarily the cause of every one. The other five slow windows of the LLM run exceed the period by at most 0.02\,s. Among the baselines, LipVoicer cannot keep pace (RTF 13.0), so its streaming scores are obtained without enforcing the deadline.

\paragraph{Latency of the hosted LLM.} The LLM takes most of the processing time (mean window 1.13\,s against 0.24\,s without it), and its response time depends on server load and the network. It is a hosted service (GPT-6.1-sol, Ultrafast tier). Each window therefore waits for the LLM only until a deadline (2\,s minus the time already spent and the expected synthesis time) and otherwise commits the raw VSR text. This happened in 195 of the 10,210 windows sent to the LLM (1.9\%, windows with empty VSR text are not sent). The measurement reflects the service on the day of the run (2026-11-12), and the share of late replies can differ at other times.

\begin{table}[t]
\centering
\caption{Processing time and delay per 2-s window on AVOLA-360 (360 clips $\times$ 30 windows, one H200 GPU). RTF, total processing time over output duration. Delay (arrival-relative) and time to first audio are computed from the measured window times as in the latency accounting of Sec.~\ref{sec:supp-method}. The interval-relative delay is 1\,s longer.}
\label{tab:supp-latency}
\footnotesize
\setlength{\tabcolsep}{3pt}
\begin{tabular}{@{}lcc@{}}
\toprule
 & Ours, no LLM & Ours, causal LLM\\
\midrule
RTF & 0.119 & 0.564\\
Window time p50 / p95 / p99 (s) & 0.23 / 0.28 / 0.30 & 1.08 / 1.67 / 1.99\\
Windows over 2\,s & 4 (0.04\%) & 14 (0.13\%)\\
\quad recognizer stalls (25--40\,s) & 4 & 9\\
Delay p50 / p99 / max (s) & 0.23 / 0.31 / 40.2 & 1.09 / 13.7 / 38.1\\
Windows with delay over 2\,s & 61 (0.56\%) & 166 (1.54\%)\\
First audio p50 / max (s) & 3.16 / 3.30 & 4.05 / 5.00\\
Clips with all windows within 2\,s & 356 / 360 & 347 / 360\\
Late LLM reply (raw text used) & -- & 195 / 10,210 (1.9\%)\\
\bottomrule
\end{tabular}
\end{table}

\section{Output Examples}
\label{sec:supp-examples}
Tables~\ref{tab:supp-examples-s1}--\ref{tab:supp-examples-s3} show what every system says on one clip per setting, as read back by the ASR of the evaluation. The baselines turn names and rare words into unrelated words and drop or invent phrases, whereas ours keeps the passage and the LLM repairs most of the remaining word errors from context.

\paragraph{Selection.} The examples are typical rather than favorable. For each setting, we take the clip whose WER for ours with the LLM (offline) is closest to the median of the 120 clips of that setting. Within the clip, we take the excerpt of 25--40 reference words, made of whole sentences, whose WER is closest to the clip WER, summed over six rows (the five systems offline and ours with the causal LLM in streaming). When no such span exists (S3-056), every 30-word window is a candidate. None of the three clips appears in Table~\ref{tab:supp-real-errors}.

\paragraph{What the examples show.}
\begin{itemize}\setlength{\itemsep}{0pt}
\item \emph{Baselines lose names and rare words.} \emph{Visionaries} becomes \emph{vegetarians}, \emph{James Baldwin a clear eyed} becomes \emph{James Bonwood ugly grass}, and \emph{beagle dachshund} becomes \emph{beetle} or \emph{it's you} (S1-002, S3-056).
\item \emph{Baselines invent phrases at the end of a sentence.} \emph{Until further notice} becomes \emph{so if you notice} or \emph{and so for you know it} (S2-061).
\item \emph{The LLM repairs errors that context resolves.} \emph{Spunk truth} becomes \emph{spoke truth}, \emph{Baldwin our clear} becomes \emph{Baldwin a clear}, and \emph{an appealed} becomes \emph{beagle} (S1-002, S3-056).
\item \emph{Remaining errors of ours are rare names.} \emph{LMO} becomes \emph{Elmo} and \emph{dachshund} becomes \emph{dak shund}, which the LLM cannot infer from the passage (S2-061, S3-056).
\item \emph{Streaming keeps most of the offline quality.} Ours with the causal LLM makes a few more errors than offline but stays well ahead of every baseline in both regimes.
\end{itemize}

\begin{table*}[t]
\centering
\caption{Outputs on S1-002 (S1 presentation), whose WER for ours with the LLM offline is the median of its setting (3.7\%). The excerpt starts the clip, and every generated output misses its first word. WER (\%) and the Fi-loss and C scores are for the whole clip. Bold, a substituted or inserted word. $\emptyset$, a deleted reference word.}
\label{tab:supp-examples-s1}
\scriptsize
\setlength{\tabcolsep}{4pt}
\renewcommand{\arraystretch}{1.12}
\begin{tabular}{@{}lrrrp{0.70\textwidth}@{}}
\toprule
System & WER & Fi-loss & C & Output read back by the ASR\\
\midrule
\multicolumn{5}{@{}l}{\emph{Reference}}\\
& & & & I stand on the shoulders of black leaders who spoke truth to power visionaries like James Baldwin a clear eyed social critic who told the stories of disenfranchised African Americans\\
\midrule
\multicolumn{5}{@{}l}{\emph{Offline}}\\
LipVoicer & 20.1 & 11.6 & 0.00 & $\emptyset$ stand on the shoulders of black leaders who spoke truth to power visionaries like James Baldwin a \textbf{solar} eyed social critic who told the stories of disenfranchised African Americans\\
DiVISe & 19.4 & 17.4 & 9.23 & $\emptyset$ stand on the \textbf{shows} of black \textbf{teeters} who spoke truth to power visionaries like James $\emptyset$ \textbf{Bonwood} \textbf{ugly} \textbf{grass} social critic who told the stories of disenfranchised African Americans\\
V2SFlow-V & 26.1 & 21.7 & 12.41 & $\emptyset$ stand on the shoulders of black \textbf{theaters} who spoke truth to power \textbf{vegetarians} like James $\emptyset$ \textbf{Bongwent} \textbf{ugly} \textbf{crass} social critic who told the stories of disenfranchised African Americans\\
\oursrow Ours, no LLM & 9.7 & 5.8 & 3.73 & $\emptyset$ stand on the shoulders of black leaders who \textbf{spunk} truth to power visionaries like James Baldwin \textbf{our} clear eyed social critic who told the stories of disenfranchised African Americans\\
\oursrow Ours, LLM & 3.7 & 1.4 & 0.00 & $\emptyset$ stand on the shoulders of black leaders who spoke truth to power visionaries like James Baldwin a clear eyed social critic who told the stories of disenfranchised African Americans\\
\midrule
\multicolumn{5}{@{}l}{\emph{Streaming (6--2--1)}}\\
LipVoicer & 12.7 & 7.2 & 3.10 & $\emptyset$ stand on the shoulders of black leaders who spoke truth to power visionaries like James Baldwin a clear eyed social critic who told the stories of disenfranchised \textbf{Afro} Americans\\
DiVISe & 21.6 & 15.9 & 7.46 & $\emptyset$ stand on the \textbf{shows} of black \textbf{teeters} who spoke truth to power visionaries like James $\emptyset$ $\emptyset$ \textbf{Bonwood} \textbf{ugly} social critic who told the stories of disenfranchised African Americans\\
V2SFlow-V & 23.1 & 15.9 & 11.94 & $\emptyset$ stand on the shoulders of black \textbf{theaters} who spoke truth to power \textbf{vegetarians} like James $\emptyset$ \textbf{Bonwent} \textbf{ugly} \textbf{grass} social critic who told the stories of disenfranchised African Americans\\
\oursrow Ours, no LLM & 11.9 & 8.7 & 4.48 & $\emptyset$ stand on the shoulders of black leaders who \textbf{spunk} truth to power visionaries like James \textbf{Bondwood} \textbf{our} clear eyed social critic who told the stories of disenfranchised African Americans\\
\oursrow Ours, causal LLM & 8.2 & 4.3 & 3.73 & $\emptyset$ stand on the shoulders of black leaders who spoke truth to power visionaries like James Baldwin a clear eyed social critic who told the stories of disenfranchised African Americans\\
\midrule
GT audio & 0.0 & 0.0 & 0.00 & I stand on the shoulders of black leaders who spoke truth to power visionaries like James Baldwin a clear eyed social critic who told the stories of disenfranchised African Americans\\
\bottomrule
\end{tabular}
\end{table*}

\begin{table*}[t]
\centering
\caption{Outputs on S2-061 (S2 monologue), whose WER for ours with the LLM offline is the median of its setting (11.0\%). WER (\%) and the Fi-loss and C scores are for the whole clip. Bold, a substituted or inserted word. $\emptyset$, a deleted reference word.}
\label{tab:supp-examples-s2}
\scriptsize
\setlength{\tabcolsep}{4pt}
\renewcommand{\arraystretch}{1.12}
\begin{tabular}{@{}lrrrp{0.70\textwidth}@{}}
\toprule
System & WER & Fi-loss & C & Output read back by the ASR\\
\midrule
\multicolumn{5}{@{}l}{\emph{Reference}}\\
& & & & this means that businesses in Canada that primarily offer food and drink are not able to offer jobs to foreign workers through the LMO labor market opinion process until further notice\\
\midrule
\multicolumn{5}{@{}l}{\emph{Offline}}\\
LipVoicer & 27.4 & 21.7 & 3.76 & $\emptyset$ \textbf{meetings} that \textbf{business} in Canada that primarily offer food and drink are not able to offer jobs to foreign workers through the \textbf{lamo} labor market opinion process \textbf{so} \textbf{if} \textbf{you} notice\\
DiVISe & 35.6 & 31.9 & 4.23 & $\emptyset$ \textbf{because} \textbf{the} \textbf{business} in Canada that primarily offer $\emptyset$ \textbf{forest} \textbf{trade} are not able to offer jobs \textbf{or} foreign workers through the LMO labor market \textbf{billion} process \textbf{and} \textbf{so} \textbf{if}\\
V2SFlow-V & 35.6 & 27.5 & 7.97 & this \textbf{is} \textbf{because} businesses in Canada that primarily offer $\emptyset$ $\emptyset$ \textbf{foodistry} are not able to offer jobs \textbf{of} foreign workers through the LMO labor market opinion process \textbf{and} \textbf{so} \textbf{for} \textbf{you} \textbf{rois}\\
\oursrow Ours, no LLM & 13.0 & 4.3 & 1.43 & this means $\emptyset$ businesses in Canada that primarily offer food and drink are not able to offer jobs to foreign workers through the \textbf{Alamo} labor market opinion process until further notice\\
\oursrow Ours, LLM & 11.0 & 1.4 & 0.00 & this means $\emptyset$ businesses in Canada that primarily offer food and drink are not able to offer jobs to foreign workers through the \textbf{Elmo} labor market opinion process until further notice\\
\midrule
\multicolumn{5}{@{}l}{\emph{Streaming (6--2--1)}}\\
LipVoicer & 21.9 & 18.8 & 8.82 & $\emptyset$ \textbf{meetings} that $\emptyset$ $\emptyset$ \textbf{business} that primarily offer food and drink are not able to offer jobs to foreign workers through the \textbf{almond} \textbf{label} market opinion process until further notice\\
DiVISe & 33.6 & 31.9 & 6.57 & $\emptyset$ \textbf{because} \textbf{their} \textbf{business} in Canada \textbf{they} primarily offer $\emptyset$ \textbf{forest} \textbf{trade} are not able to offer jobs \textbf{or} foreign workers through the LMO labor market \textbf{building} process \textbf{and} \textbf{so} \textbf{if} \textbf{you} notice\\
V2SFlow-V & 37.7 & 21.7 & 7.97 & $\emptyset$ $\emptyset$ \textbf{because} businesses in Canada that primarily offer food \textbf{a} \textbf{streak} are not able to offer jobs \textbf{of} foreign workers through the \textbf{LM} \textbf{loan} labor market \textbf{banning} process \textbf{and} \textbf{so} \textbf{for} \textbf{you} \textbf{know} \textbf{it}\\
\oursrow Ours, no LLM & 15.8 & 5.8 & 0.00 & this means $\emptyset$ businesses in Canada that primarily offer food and drink are not able to offer jobs \textbf{for} foreign workers through the LMO labor market opinion process until further notice\\
\oursrow Ours, causal LLM & 14.4 & 4.3 & 1.43 & this means $\emptyset$ businesses in Canada that primarily offer food and drink are not able to offer jobs \textbf{for} foreign workers through the \textbf{Elmo} labor market opinion process until further notice\\
\midrule
GT audio & 0.0 & 0.0 & 0.00 & this means that businesses in Canada that primarily offer food and drink are not able to offer jobs to foreign workers through the LMO labor market opinion process until further notice\\
\bottomrule
\end{tabular}
\end{table*}

\begin{table*}[t]
\centering
\caption{Outputs on S3-056 (S3 dialogue), whose WER for ours with the LLM offline is the median of its setting (21.5\%). The excerpt is a 30-word window that ends mid-sentence, and the backchannel \emph{yeah yeah yeah} is missed even by the ASR of the original audio. WER (\%) and the Fi-loss and C scores are for the whole clip. Bold, a substituted or inserted word. $\emptyset$, a deleted reference word.}
\label{tab:supp-examples-s3}
\scriptsize
\setlength{\tabcolsep}{4pt}
\renewcommand{\arraystretch}{1.12}
\begin{tabular}{@{}lrrrp{0.70\textwidth}@{}}
\toprule
System & WER & Fi-loss & C & Output read back by the ASR\\
\midrule
\multicolumn{5}{@{}l}{\emph{Reference}}\\
& & & & beagle dachshund so it was like a beagle but the body was longer Western Mass yeah yeah yeah probably sitting in the yard in the fall which is literally the\\
\midrule
\multicolumn{5}{@{}l}{\emph{Offline}}\\
LipVoicer & 34.0 & 32.8 & 6.62 & $\emptyset$ \textbf{beetle} so it was like a \textbf{beetle} but \textbf{the} \textbf{body} \textbf{with} the body was longer \textbf{a} Western Mass $\emptyset$ $\emptyset$ $\emptyset$ probably sitting in the yard in the fall which is literally the\\
DiVISe & 35.4 & 25.9 & 5.22 & \textbf{it's} \textbf{you} so it was $\emptyset$ $\emptyset$ $\emptyset$ \textbf{unabeakable} the body was longer Western Mass $\emptyset$ $\emptyset$ $\emptyset$ probably $\emptyset$ \textbf{seeing} the yard in the fall which is literally the\\
V2SFlow-V & 40.3 & 25.9 & 10.00 & $\emptyset$ $\emptyset$ \textbf{peel} \textbf{de} \textbf{highness} \textbf{Hugh} \textbf{so} \textbf{was} \textbf{indepecable} the body was longer Western Mass $\emptyset$ $\emptyset$ $\emptyset$ probably \textbf{seeing} in the \textbf{area} in the fall which is literally the\\
\oursrow Ours, no LLM & 34.0 & 17.2 & 6.35 & \textbf{an} \textbf{appealed} \textbf{toxic} it was $\emptyset$ $\emptyset$ \textbf{inappealed} but the body was longer Western Mass $\emptyset$ $\emptyset$ $\emptyset$ probably sitting in the yard in the fall which is literally the\\
\oursrow Ours, LLM & 21.5 & 5.2 & 1.57 & beagle \textbf{dak} \textbf{shund} it was $\emptyset$ a beagle but the body was longer Western Mass $\emptyset$ $\emptyset$ $\emptyset$ probably sitting in the yard in the fall which is literally the\\
\midrule
\multicolumn{5}{@{}l}{\emph{Streaming (6--2--1)}}\\
LipVoicer & 45.1 & 37.9 & 5.69 & \textbf{you} \textbf{do} so it was like a \textbf{beetle} but the body was longer $\emptyset$ $\emptyset$ \textbf{longer} \textbf{west} \textbf{Mass} probably $\emptyset$ in the yard in the fall which is \textbf{really} the\\
DiVISe & 35.4 & 25.9 & 7.52 & \textbf{it's} \textbf{you} so it was $\emptyset$ $\emptyset$ \textbf{into} \textbf{beekable} the body was longer Western Mass $\emptyset$ $\emptyset$ $\emptyset$ probably $\emptyset$ \textbf{seeing} the \textbf{air} in the fall which is literally the\\
V2SFlow-V & 40.3 & 25.9 & 10.48 & $\emptyset$ $\emptyset$ $\emptyset$ \textbf{Beale} \textbf{donus} \textbf{Hugh} \textbf{so} \textbf{is} \textbf{inappeable} the body was longer $\emptyset$ \textbf{you} \textbf{know} \textbf{Western} \textbf{Mass} probably $\emptyset$ \textbf{seeing} the \textbf{air} in the \textbf{fold} which is literally the\\
\oursrow Ours, no LLM & 23.6 & 12.1 & 4.58 & beagle \textbf{dock} \textbf{steel} so it was like a \textbf{peel} but the body was longer \textbf{a} Western Mass $\emptyset$ $\emptyset$ $\emptyset$ probably $\emptyset$ in the \textbf{area} \textbf{of} the fall which is literally the\\
\oursrow Ours, causal LLM & 22.2 & 10.3 & 3.82 & beagle \textbf{dock} \textbf{steel} so it was like a beagle but the body was longer \textbf{a} Western Mass $\emptyset$ $\emptyset$ $\emptyset$ probably $\emptyset$ in the \textbf{area} \textbf{of} the fall which is literally the\\
\midrule
GT audio & 13.9 & 0.0 & 0.00 & beagle dachshund so it was like a beagle but the body was longer Western Mass $\emptyset$ $\emptyset$ $\emptyset$ probably sitting in the yard in the fall which is literally the\\
\bottomrule
\end{tabular}
\end{table*}

\section{Comparison with L2S Systems Not in the Main Paper}
\label{sec:supp-other-l2s}
\begin{table*}[t]
\centering
\caption{Designs of the nine L2S systems. A reads the lips into text that conditions or guides the synthesis, B maps features of the pretrained AV-HuBERT encoder to speech, and C maps video to speech without large-scale pretraining. RTF, streaming (6--2--1) on one H200 GPU (Tables~\ref{tab:main-results} and~\ref{tab:supp-other-avola}). Above one, a system cannot run the streaming regime in real time.}
\label{tab:supp-families}
\resizebox{\textwidth}{!}{%
\begin{tabular}{llllllr}
\toprule
Group & System & Text from the lips & Visual input to synthesis & Generator & Voice from & RTF\\
\midrule
A & LipVoicer~\cite{yemini2023lipvoicer} & lip reader, guides via ASR & mouth video & diffusion, Mel & face image & 13.043\\
A & AlignDiT~\cite{choi2025aligndit} & Auto-AVSR, conditions & AV-HuBERT features & flow matching (DiT), Mel & reference clip & 1.502\\
A & Ours & VSR and LLM, conditions & lip landmarks & flow matching (LTTS), Mel & reference clip & 0.564\\
\midrule
B & DiVISe~\cite{liu2025divise} & -- & AV-HuBERT features & Mel regression & video & 0.018\\
B & V2SFlow-V~\cite{v2sflow2024} & -- & AV-HuBERT features & units and pitch, rectified flow & video & 0.194\\
B & NaturalL2S~\cite{liang2026naturall2s} & -- & AV-HuBERT features & DDSP and HiFi-GAN & -- & 0.022\\
B & Choi et al.~\cite{choi2023units} & -- & AV-HuBERT features & units and Mel & reference clip & 0.024\\
\midrule
C & Kim et al.~\cite{kim2023wild} & training loss only & own encoder & Mel, Griffin-Lim & reference clip & 0.118\\
C & VCA-GAN~\cite{kim2021vcagan} & -- & own encoder & GAN, Mel, Griffin-Lim & -- & 0.136\\
\bottomrule
\end{tabular}}
\end{table*}

\begin{figure*}[t]
\centering
\includegraphics[width=\textwidth]{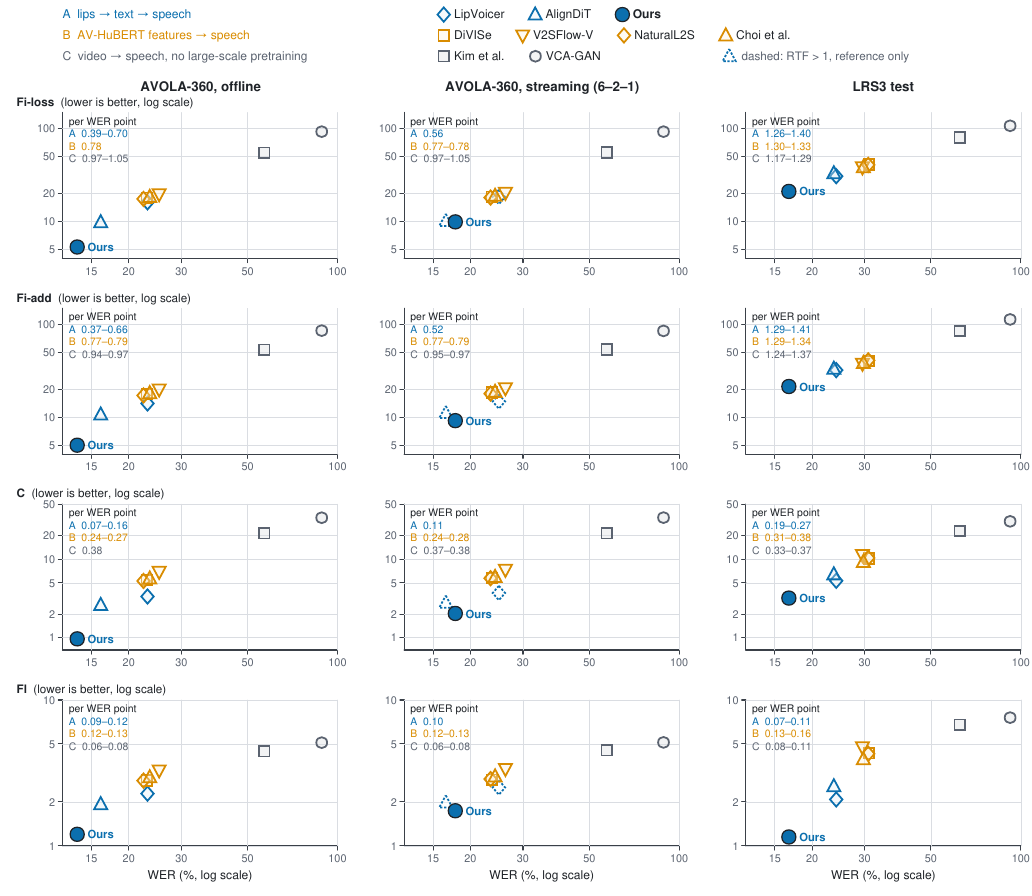}
\caption{Content errors by system design. Rows, Fi-loss, Fi-add, C, and Fl against WER, on log scales so that all three groups fit. Columns, AVOLA-360 offline, AVOLA-360 in streaming (6--2--1), and LRS3 test. Colour gives the group of Table~\ref{tab:supp-families} and shape the system. The four B systems overlap because they reach nearly the same values. Each panel gives the measure per WER point for each group. In streaming, LipVoicer and AlignDiT run slower than real time (RTF above one) and are drawn dashed for reference, outside the ranges. Values from Tables~\ref{tab:main-results}, \ref{tab:lrs3}, \ref{tab:supp-other-avola}, and~\ref{tab:supp-other-lrs3}.}
\label{fig:supp-families}
\end{figure*}

\providecommand{\nrt}[1]{\textcolor{gray}{#1}}%
\begin{table*}[t]
\centering
\caption{Other L2S systems on AVOLA-360 (360 one-minute clips). Measures and regimes as in Table~\ref{tab:main-results}, from which the rows of ours are copied. Window, the setting of each system, where Offline uses its best development shape (Table~\ref{tab:supp-other-window}). RTF, streaming on one H200 GPU with the runner of Table~\ref{tab:main-results}. All values of the five other systems come from the same H200 run. Grey, AlignDiT runs slower than real time (RTF above one) and misses the 2-s deadline in 95\% of its windows, so its streaming row does not meet the streaming regime and is shown for reference only. $^\ddagger$341/360 clips (face not tracked).}
\label{tab:supp-other-avola}
\resizebox{\textwidth}{!}{%
\begin{tabular}{lllccccccccccc}
\toprule
& & & \multicolumn{2}{c}{Intelligibility} & \multicolumn{2}{c}{Audio} & \multicolumn{2}{c}{Lip sync} & \multicolumn{4}{c}{Content (errors)} & \\
\cmidrule(lr){4-5}\cmidrule(lr){6-7}\cmidrule(lr){8-9}\cmidrule(lr){10-13}
Regime & System & Window & WER $\downarrow$ & CER $\downarrow$ & UTMOS $\uparrow$ & DNSMOS $\uparrow$ & LSE-D $\downarrow$ & LSE-C $\uparrow$ & Fi-loss $\downarrow$ & Fi-add $\downarrow$ & C $\downarrow$ & Fl $\downarrow$ & RTF $\downarrow$\\
\midrule
\nrt{6--2--1} & \nrt{AlignDiT~\cite{choi2025aligndit}} & \nrt{6--2--1} & \nrt{16.54} & \nrt{11.02} & \nrt{2.996} & \nrt{3.302} & \nrt{7.473$^\ddagger$} & \nrt{7.453$^\ddagger$} & \nrt{10.1} & \nrt{11.1} & \nrt{2.79} & \nrt{1.98} & \nrt{1.502}\\
6--2--1 & NaturalL2S~\cite{liang2026naturall2s} & 6--2--1 & 23.36 & 15.57 & 2.578 & 3.109 & 6.984$^\ddagger$ & 7.765$^\ddagger$ & 18.1 & 18.0 & 5.72 & 2.87 & 0.022\\
6--2--1 & Choi et al.~\cite{choi2023units} & 6--2--1 & 24.19 & 16.14 & 2.179 & 2.967 & 6.966$^\ddagger$ & 7.668$^\ddagger$ & 18.9 & 18.8 & 5.94 & 2.99 & 0.024\\
6--2--1 & Kim et al.~\cite{kim2023wild} & 6--2--1 & 57.24 & 41.00 & 1.243 & 2.409 & 8.164$^\ddagger$ & 5.901$^\ddagger$ & 55.5 & 54.1 & 21.42 & 4.53 & 0.118\\
6--2--1 & VCA-GAN~\cite{kim2021vcagan} & 6--2--1 & 88.63 & 70.19 & 1.277 & 2.366 & 8.773$^\ddagger$ & 4.998$^\ddagger$ & 93.2 & 85.6 & 33.75 & 5.12 & 0.136\\
\oursrow 6--2--1 & Ours, causal LLM & 6--2--1 & 17.80 & 12.40 & 2.853 & 3.232 & 7.585$^\ddagger$ & 7.137$^\ddagger$ & 9.9 & 9.2 & 2.04 & 1.74 & 0.564\\
\midrule
Offline & AlignDiT & 6--2--2 & 16.11 & 10.67 & 3.022 & 3.306 & 7.425$^\ddagger$ & 7.491$^\ddagger$ & 9.8 & 10.7 & 2.61 & 1.93 & --\\
Offline & NaturalL2S & 10--2--1 & 22.41 & 14.85 & 2.674 & 3.110 & 6.949$^\ddagger$ & 7.805$^\ddagger$ & 17.5 & 17.2 & 5.28 & 2.80 & --\\
Offline & Choi et al. & 10--2--1 & 23.51 & 15.67 & 2.186 & 2.972 & 6.982$^\ddagger$ & 7.655$^\ddagger$ & 18.4 & 18.2 & 5.67 & 2.95 & --\\
Offline & Kim et al. & 6--2--2 & 56.82 & 40.57 & 1.243 & 2.390 & 8.363$^\ddagger$ & 5.671$^\ddagger$ & 55.0 & 53.5 & 21.38 & 4.46 & --\\
Offline & VCA-GAN & 6--4--1 & 88.54 & 70.16 & 1.276 & 2.337 & 8.782$^\ddagger$ & 4.990$^\ddagger$ & 93.2 & 86.2 & 33.64 & 5.10 & --\\
\oursrow Offline & Ours, LLM & 10--2--4 & 13.44 & 9.38 & 3.409 & 3.312 & 7.596$^\ddagger$ & 7.142$^\ddagger$ & 5.3 & 5.0 & 0.97 & 1.20 & --\\
\bottomrule
\end{tabular}}
\end{table*}

\begin{table*}[t]
\centering
\caption{Other L2S systems on LRS3 test (1,321 utterances, offline). Measures as in Table~\ref{tab:lrs3}, from which the rows of ours are copied.}
\label{tab:supp-other-lrs3}
\footnotesize
\begin{tabular}{lcccccccccc}
\toprule
System & WER $\downarrow$ & CER $\downarrow$ & UTMOS $\uparrow$ & DNSMOS $\uparrow$ & LSE-D $\downarrow$ & LSE-C $\uparrow$ & Fi-loss $\downarrow$ & Fi-add $\downarrow$ & C $\downarrow$ & Fl $\downarrow$\\
\midrule
AlignDiT~\cite{choi2025aligndit} & 23.65 & 16.97 & 3.779 & 2.737 & 6.979 & 7.664 & 33.1 & 33.4 & 6.40 & 2.56\\
NaturalL2S~\cite{liang2026naturall2s} & 30.84 & 21.99 & 3.650 & 2.763 & 6.478 & 8.142 & 40.8 & 41.2 & 10.35 & 4.28\\
Choi et al.~\cite{choi2023units} & 29.70 & 20.70 & 2.761 & 2.490 & 6.582 & 8.031 & 38.5 & 38.5 & 9.22 & 3.92\\
Kim et al.~\cite{kim2023wild} & 62.47 & 46.24 & 1.278 & 1.939 & 8.336 & 5.798 & 80.7 & 85.3 & 22.84 & 6.75\\
VCA-GAN~\cite{kim2021vcagan} & 92.07 & 70.62 & 1.303 & 1.858 & 8.625 & 5.533 & 107.8 & 113.8 & 30.23 & 7.57\\
\oursrow Ours, LLM & 16.72 & 11.70 & 3.728 & 2.793 & 7.223 & 7.381 & 21.1 & 21.5 & 3.20 & 1.15\\
\bottomrule
\end{tabular}
\end{table*}

\begin{table}[t]
\centering
\caption{Window shape of the other L2S systems on the 90 development clips (WER in \%, Parakeet-TDT on the generated audio, scored as in Table~\ref{tab:main-results}). Bold, the offline setting of Table~\ref{tab:supp-other-avola}. It has the lowest WER for every system except VCA-GAN, whose best shape 6--1--1 ties with it ($-0.33$ [$-1.05$, $+0.38$]) and whose every shape lies at 87--89\%.}
\label{tab:supp-other-window}
\footnotesize
\setlength{\tabcolsep}{2.5pt}
\begin{tabular}{lccccc}
\toprule
Window & AlignDiT & NaturalL2S & Choi et al. & Kim et al. & VCA-GAN\\
\midrule
0--2--1 & 25.05 & 34.70 & 31.25 & 63.83 & 88.06\\
2--2--0 & 23.76 & 30.47 & 28.68 & 60.33 & 88.96\\
2--2--1 & 17.70 & 25.86 & 25.63 & 57.53 & 87.92\\
4--2--1 & 16.09 & 23.75 & 24.40 & 56.38 & 87.98\\
6--1--1 & 16.49 & 23.69 & 24.22 & 56.15 & 87.38\\
6--2--0 & 20.47 & 26.54 & 26.26 & 58.37 & 88.93\\
6--2--1 & 15.73 & 22.75 & 23.73 & 56.01 & 88.03\\
6--2--2 & \textbf{15.32} & 22.33 & 23.97 & \textbf{55.73} & 87.76\\
6--4--1 & 15.42 & 22.75 & 23.74 & 58.84 & \textbf{87.71}\\
10--2--1 & 15.73 & \textbf{22.29} & \textbf{23.07} & 63.62 & 88.01\\
\bottomrule
\end{tabular}
\end{table}

This section compares C3LS with five L2S systems that release LRS3 checkpoints but are not in the main comparison (Sec.~\ref{sec:supp-not-evaluated}), under the same protocol (Tables~\ref{tab:supp-other-avola} and~\ref{tab:supp-other-lrs3}), and asks what the nine systems together say about the design of C3LS.

\paragraph{Ours is best offline, on LRS3, and in streaming content.} Ours with the LLM has the lowest WER and the fewest errors on all four content measures of all nine systems offline (WER 13.44\% against 16.11\% for AlignDiT, the best other system) and on LRS3 (16.72\% against 23.65\%). In streaming, it has the fewest content errors of the systems that run in real time.

\paragraph{AlignDiT has a lower streaming WER but does not run in real time.} In streaming, AlignDiT reaches a lower WER than ours with the causal LLM (16.54\% against 17.80\%, paired difference $1.26$ [$0.60$, $1.92$] points), but ours makes fewer content errors, with paired differences of $-1.90$ [$-2.47$, $-1.35$] in Fi-add, $-0.75$ [$-0.99$, $-0.53$] in C, and $-0.24$ [$-0.33$, $-0.15$] in Fl at the same Fi-loss ($-0.20$ [$-0.72$, $+0.33$]). On the same H200 GPU as Table~\ref{tab:main-results}, AlignDiT runs at RTF 1.50 and takes a median of 3.07\,s per 2-s window, and 95\% of its windows (10{,}261 of 10{,}800) miss the 2-s deadline, whereas ours runs at RTF 0.56. Like LipVoicer in Table~\ref{tab:main-results}, the streaming row of AlignDiT is therefore obtained without the deadline that ours meets, and Table~\ref{tab:supp-other-avola} shows it in grey. We compare every system as released, without distilling it, so this runtime is a limitation of AlignDiT for streaming use rather than of the comparison.

\paragraph{Part of the WER gap comes from the lip reader.} The accuracy of C3LS depends on its recognizer, and on AVOLA-360 Auto-AVSR, the lip reader of AlignDiT, reads the lips better than USR2.0 (Table~\ref{tab:supp-vsr-swap}). With Auto-AVSR, ours without the LLM is already below AlignDiT offline (15.14\% against 16.11\%), and with the LLM it reaches 10.99\%. The WER of AlignDiT thus partly reflects its lip reader rather than its synthesis.

\paragraph{At the speed of ours, AlignDiT loses either sound or content.} For a comparison at equal speed, we reduce the compute of AlignDiT to about the RTF of ours (0.6) with fewer synthesis steps and a narrower beam of its lip reader, on the same H200 runner, all 360 clips, and 6--2--1 windows (Table~\ref{tab:supp-aligndit-speed}). Both settings reach RTF 0.57 and give up one of the two.
\begin{itemize}\setlength{\itemsep}{0pt}
\item \emph{8 steps, beam 5.} WER stays at that of ours (17.81\% against 17.80\%), but UTMOS falls from 3.00 to 1.71 and DNSMOS from 3.30 to 2.71, and lip sync worsens (LSE-C 7.45 to 6.17).
\item \emph{12 steps, beam 1.} UTMOS falls less, to 2.40, but WER rises to 19.67\%, 1.9 points above ours, because the narrow beam misreads more words.
\item \emph{Ours.} At RTF 0.56, ours keeps both, with UTMOS 2.85 and WER 17.80\%.
\end{itemize}
Synthesis takes most of the time of AlignDiT (about 0.05\,s per step per 2-s window), so speed can only be bought with steps once the beam is narrow. In a sweep of 24 combinations of steps and beam on 30 of the clips, UTMOS holds at 3.0 down to RTF 0.81 (16 steps, beam 5), falls to 2.51 at RTF 0.66 and 2.25 at 0.62, and stays below 1.7 for every combination at RTF 0.6 or below. LTTS thus meets the streaming budget without giving up sound or content, which is what separates it from AlignDiT rather than the WER of the full-cost setting.

\begin{table}[t]
\centering
\caption{AlignDiT reduced to the RTF of ours (streaming, 6--2--1, all 360 AVOLA-360 clips, one H200 GPU, scored as in Table~\ref{tab:supp-other-avola}). Steps, synthesis steps (32 and 8 uniform, 12 EPSS). Beam, beam of the Auto-AVSR lip reader. Only these two change from the released recipe. Grey, the released recipe, which does not meet the streaming regime (RTF above one). $^\ddagger$341/360 clips (face not tracked).}
\label{tab:supp-aligndit-speed}
\setlength{\tabcolsep}{3pt}
\resizebox{\columnwidth}{!}{%
\begin{tabular}{lccccccc}
\toprule
System & Steps & Beam & RTF $\downarrow$ & WER $\downarrow$ & UTMOS $\uparrow$ & DNSMOS $\uparrow$ & LSE-C $\uparrow$\\
\midrule
\nrt{AlignDiT} & \nrt{32} & \nrt{40} & \nrt{1.502} & \nrt{16.54} & \nrt{2.996} & \nrt{3.302} & \nrt{7.453$^\ddagger$}\\
AlignDiT & 8 & 5 & 0.572 & 17.81 & 1.711 & 2.714 & 6.168$^\ddagger$\\
AlignDiT & 12 & 1 & 0.572 & 19.67 & 2.404 & 3.215 & 7.248$^\ddagger$\\
\oursrow Ours, causal LLM & 4 & -- & 0.564 & 17.80 & 2.853 & 3.232 & 7.137$^\ddagger$\\
\bottomrule
\end{tabular}}
\end{table}

\paragraph{Why AlignDiT is reported here.} AlignDiT is the design closest to LTTS, and the first configuration of LTTS followed it, so we first planned it as an ablation of LTTS. We then also ran it as a complete L2S pipeline with its recommended Auto-AVSR lip reader. This makes it a cascade of recognition and synthesis like C3LS, but one that reads each window independently and has no passage-level correction. VCA-GAN, Kim et al., Choi et al., and NaturalL2S complete the set of released LRS3 checkpoints.

\paragraph{What the nine systems say about the design of C3LS.} We group the systems by how they reach speech (Table~\ref{tab:supp-families}) and compare them offline on AVOLA-360, where every system runs under the same conditions, and on LRS3 (Fig.~\ref{fig:supp-families}). In streaming, only the systems below RTF one meet the regime, so LipVoicer and AlignDiT serve as reference there.
\begin{itemize}\setlength{\itemsep}{0pt}
\item \emph{Text as the interface makes the best use of recognition and synthesis.} The groups rank C, B, A on every measure, on long and short video. Mapping video directly to speech without pretraining (C) gives the most errors. Building on AV-HuBERT features (B) brings WER, Fi-loss, Fi-add, and C to 0.25--0.51 of the better C system and Fl to 0.58--0.74, offline and in streaming on AVOLA-360 and on LRS3. Reading the lips into text first (A) then gives fewer content errors than every B system on all four measures in both data sets, and a lower WER except for LipVoicer on AVOLA-360, which lies within the B range (23.1\% against 22.4--25.3\%). Passing explicit text thus appears to let a lip reader trained for recognition and a generator trained to speak text each do what it is good at, rather than learning both inside one mapping from video to speech. C3LS passes only text from its recognizer to LTTS.
\item \emph{Text keeps the remaining errors easy to follow.} C per WER point is 0.07--0.16 for A and 0.24--0.27 for B offline on AVOLA-360, and 0.19--0.27 against 0.31--0.38 on LRS3, and Fl separates the groups as well, most clearly on LRS3. Fi-loss and Fi-add do so on AVOLA-360 but not on LRS3, so the gap lies mainly in how easy the errors are to follow. LipVoicer and AlignDiT use no LLM, so this does not come from the LLM. Recognized text likely turns a misread word into another real word, whereas direct synthesis leaves garbled spans, as in the rule-based count of Table~\ref{tab:supp-real-errors}b (DiVISe 9.4 and V2SFlow-V 11.4 against LipVoicer 6.5 per 1,000 reference words). Listeners nevertheless rate LipVoicer the least coherent (Table~\ref{tab:supp-user-emm}), likely because its low sound quality makes the content hard to follow.
\item \emph{Passage-level correction is what uses the long context.} Moving from 6--2--1 to the best offline window improves the other eight systems by 0.09--1.80 points (median 0.63), including 0.43 for AlignDiT, which reads each window independently. Without the LLM, ours is behind AlignDiT offline (17.34\% against 16.11\%), and the passage-level LLM correction takes it to 13.44\%. Text as the interface is what makes this correction possible.
\item \emph{Lip conditioning keeps the text in sync.} B reaches LSE-C 7.63--7.81 and LSE-D 6.93--7.24 offline, beyond the original audio (7.34 and 7.49), because mapping video frames to speech keeps their timing, whereas speech generated from text must be re-timed to the lips. AlignDiT and LTTS, which condition the synthesis on lip features or landmarks, stay close to the original audio (LSE-C 7.49 and 7.14), while LipVoicer reaches 6.58. Without the lip motion, LTTS loses synchronization altogether (Table~\ref{tab:supp-lipabl}). Since B already exceeds the original audio, LSE no longer separates these systems.
\item \emph{Within B, the content is the same and the sound is not.} B lies at 22.4--25.3\% WER and C 5.3--6.9 offline, whatever its generator, while UTMOS spans 2.19--2.93, so the visual encoder sets the content and the generator the sound.
\item \emph{Text helps least in conversation.} Offline, against the best B system in each setting, AlignDiT has 36\% lower WER on presentations and 18\% on dialogues, ours 63\% and 25\%, and LipVoicer goes from 5\% lower to 17\% higher. From presentations to dialogues, WER grows 2.0--2.3 times for B and 2.8--4.6 times for A, in line with the smaller LLM gain on dialogues in streaming (Table~\ref{tab:supp-by-setting}).
\end{itemize}
Each group has only two to four systems, and A also uses lip readers trained on more data than the end-to-end systems (Sec.~\ref{sec:supp-independence}), so these trends do not separate the design from the recognizer and are consistent patterns rather than controlled comparisons.

\paragraph{Protocol.} The five systems take at most the silent video and a reference clip, the same inputs as ours, and run under the protocol of the main baselines (Sec.~\ref{sec:supp-exp}).
\begin{itemize}\setlength{\itemsep}{0pt}
\item Every system receives the same 96$\times$96 mouth crops, and the windows are stitched by the video clock without padding or cross-fading.
\item Systems that condition on a speaker receive the same reference clip as ours. No target audio, text, or speaker embedding enters generation.
\item The offline setting is the best of ten window shapes on the same 90 development clips. It was chosen with Whisper large-v3, and rescoring with Parakeet-TDT keeps it for every system except VCA-GAN, where it ties with the new best shape (Table~\ref{tab:supp-other-window}).
\item All measures are computed as in Tables~\ref{tab:main-results} and~\ref{tab:lrs3}.
\end{itemize}

\paragraph{Adaptations.}
\begin{itemize}\setlength{\itemsep}{0pt}
\item \emph{Kim et al.\ and Choi et al.} compute the speaker embedding from the target audio in their papers, and here from the reference clip with the same preprocessing. On LRS3, Choi et al.\ reach a WER of 29.70\%, close to the 29.8\% of their paper.
\item \emph{AlignDiT} uses the official recipe with the Auto-AVSR lip reader, and the transcript of the reference clip replaces the ASR transcript of the reference audio.
\item \emph{VCA-GAN} expects an 80-pixel lip crop, so it receives the central 85 pixels of the 96-pixel crop, which covers the same region.
\end{itemize}

\section{Voice Control with the Reference Clip}
\label{sec:supp-refvoice}
\begin{table*}[t]
\centering
\caption{Speaking the same text with 20 different reference voices (ours without the LLM, offline). The voice follows the reference while the WER stays at that of the spoken text. WER in \% (Parakeet-TDT). SECS, Resemblyzer cosine similarity between the output and the reference clip it was given. ID, share of outputs whose most similar reference among the 20 is the given one (chance 5\%). Matched reference, the reference of Table~\ref{tab:main-results}, chosen with the target's original audio. Interval, 95\% clip bootstrap. Bottom rows, SECS between natural clips (the 20 reference clips for different speakers, two AVOLA-short clips of one video for the same speaker).}
\label{tab:supp-refvoice}
\footnotesize
\begin{tabular}{@{}lcccccc@{}}
\toprule
 & \multicolumn{3}{c}{One minute (60 clips)} & \multicolumn{3}{c}{AVOLA-short (425 segments)}\\
\cmidrule(lr){2-4}\cmidrule(l){5-7}
 & WER & SECS & ID & WER & SECS & ID\\
\midrule
Spoken text (USR2.0 transcript) & 16.59 & -- & -- & 17.28 & -- & --\\
Matched reference & 16.64 & 0.925 & -- & 17.25 & 0.854 & --\\
20 references, mean & 16.80 & 0.920 & 100\% & 17.41 & 0.849 & 99.0\%\\
\quad range over references & 16.43--17.61 & & & 16.94--18.08 & & \\
\quad standard deviation over references & 0.29 & & & 0.32 & & \\
\quad difference from matched reference & +0.16 [$-$0.11, +0.44] & & & +0.16 [$-$0.25, +0.56] & & \\
\quad same gender as the target & 16.78 & 0.920 & & 17.38 & 0.849 & \\
\quad other gender & 16.82 & 0.920 & & 17.44 & 0.850 & \\
Output vs.\ the other 19 references & -- & 0.618 & -- & -- & 0.564 & --\\
\midrule
\multicolumn{7}{@{}l}{\emph{Reference values: SECS between natural clips}}\\
Different speakers, all pairs (190) & \multicolumn{6}{c}{0.590}\\
\quad male--male (45) & \multicolumn{6}{c}{0.639}\\
\quad female--female (45) & \multicolumn{6}{c}{0.604}\\
\quad female--male (100) & \multicolumn{6}{c}{0.561}\\
Same speaker, two clips of one video (1,355) & \multicolumn{6}{c}{0.831}\\
\bottomrule
\end{tabular}
\end{table*}

C3LS passes only text from recognition to synthesis, so the text decides what is said and the reference clip given to LTTS decides the voice. We test this by speaking the same text with 20 different reference voices. The output takes the voice of each reference, and its WER stays at the level of the text it speaks, also when the reference speaker is of the other gender (Table~\ref{tab:supp-refvoice}).

\paragraph{Setup.}
\begin{itemize}\setlength{\itemsep}{0pt}
\item \emph{System.} Ours without the LLM, offline, so the spoken text is the USR2.0 transcript and is identical for every reference. All other settings follow Table~\ref{tab:main-results}.
\item \emph{Targets.} 60 AVOLA-360 clips, 10 per setting and gender at evenly spaced quantiles of the recognizer's WER, and the 425 AVOLA-short segments of Table~\ref{tab:length}.
\item \emph{References.} 20 AVOLA-short clips of 4--6\,s from 10 female and 10 male speakers across the three settings. No target is paired with a reference from its own source video. Gender is the majority vote of an open wav2vec~2.0 age-and-gender classifier (\texttt{audeering/}\allowbreak\texttt{wav2vec2-large-}\allowbreak\texttt{robust-24-ft-age-gender}) over the AVOLA-short clips of each video.
\item \emph{Measures.} WER with Parakeet-TDT as in the main tables, and SECS as in Sec.~\ref{sec:supp-eval}.
\end{itemize}

\paragraph{The voice follows the reference.} The SECS between an output and its reference is 0.920 for one-minute clips and 0.849 for short segments, whereas the same outputs score 0.618 and 0.564 against the other 19 references. These values exceed the SECS between two natural clips of the same speaker (0.831), while natural clips of different speakers score 0.590. When each output is assigned to the most similar of the 20 references, the given reference is chosen for 100\% of one-minute outputs and 99.0\% of short outputs, against 5\% by chance.

\paragraph{The content does not change with the voice.} Across the 20 references, WER ranges over 16.43--17.61\% on one-minute clips and 16.94--18.08\% on short segments, with standard deviations of 0.29 and 0.32 points between references. The mean over the 20 references differs from the matched reference of the main tables by only +0.16 points on both sets, and neither 95\% interval excludes zero (clip bootstrap). Both stay close to the WER of the spoken text itself (16.59\% and 17.28\%), so the WER of our output is set by the text rather than by the voice.

\paragraph{Same and other gender.} References of the other gender give the same WER and the same similarity to the reference as references of the same gender, so ours can speak a passage in a voice of either gender without changing what is said.

\paragraph{Existing systems.} DiVISe and V2SFlow-V take no reference voice, because they infer the voice from the video. LipVoicer takes a separate face image, so we replaced it with the face of another speaker for 16 AVOLA-short targets and 10 of the reference speakers. Its outputs were closest to that speaker's voice in 8.2\% of cases, near the chance level of 10\%, whereas ours reached 99.4\% on the same targets and references. Changing the face therefore does not set the voice of LipVoicer. None of the evaluated systems offers the control that the reference clip gives ours.

\section{Example of Speaker Activity in S3}
\label{sec:supp-s3-activity}
\begin{figure}[t]
\centering
\includegraphics[width=\columnwidth]{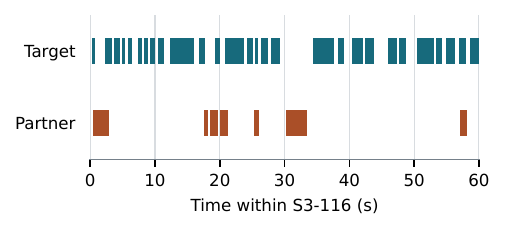}
\caption{Official speech activity of the target and the partner in S3-116 (Seamless Interaction recording V00\_S1121\_I00000236, source time 50.655--110.655\,s, shifted to start at 0). The target trace is exactly the mask used to score the original audio (28 intervals, 35.809\,s in total), and the partner has seven intervals (10.116\,s). These are the official per-speaker estimates, not independently verified speech boundaries, and overlaps are kept.}
\label{fig:supp-s3-activity}
\end{figure}

Fig.~\ref{fig:supp-s3-activity} shows, for one S3 clip, the official speech-activity metadata that separate the target from the conversation partner when the original audio is scored (Sec.~\ref{sec:supp-s3}). A pause of the target need not be silence in the recording. For example, the target has no activity from 29.359 to 34.451\,s, while the partner speaks from 30.227 to 33.391\,s. Conversely, a gap in these annotations does not by itself establish acoustic silence.

\section{Results by Speaking Setting}
\label{sec:supp-by-setting}
\begin{table}[t]
\centering
\caption{Table~\ref{tab:main-results} split by setting (S1 presentation, S2 monologue, S3 dialogue, 120 clips each), with the other systems of Sec.~\ref{sec:supp-other-l2s} offline. WER in \% (Parakeet-TDT), Fi-l (Fi-loss) in \%, and C score. Pooled over the three settings, the values of the first two blocks equal those of Table~\ref{tab:main-results}. The other systems run on one H200 GPU (Table~\ref{tab:supp-other-avola}), and their letter gives the group of Table~\ref{tab:supp-families}.}
\label{tab:supp-by-setting}
\footnotesize
\setlength{\tabcolsep}{3pt}
\resizebox{\columnwidth}{!}{%
\begin{tabular}{@{}lccccccccc@{}}
\toprule
 & \multicolumn{3}{c}{S1} & \multicolumn{3}{c}{S2} & \multicolumn{3}{c}{S3}\\
\cmidrule(lr){2-4}\cmidrule(lr){5-7}\cmidrule(l){8-10}
System & WER & Fi-l & C & WER & Fi-l & C & WER & Fi-l & C\\
\midrule
\multicolumn{10}{@{}l}{\emph{Offline}}\\
LipVoicer & 12.41 & 9.5 & 2.37 & 23.32 & 17.4 & 3.93 & 34.36 & 21.6 & 3.75\\
DiVISe & 14.10 & 10.4 & 4.30 & 25.56 & 20.9 & 6.56 & 29.42 & 22.6 & 5.40\\
V2SFlow-V & 16.26 & 12.3 & 5.29 & 27.82 & 22.7 & 8.24 & 31.89 & 24.0 & 7.17\\
\oursrow Ours, no LLM & 8.64 & 5.3 & 1.74 & 17.91 & 11.1 & 2.88 & 25.95 & 11.8 & 2.36\\
\oursrow Ours, LLM & 4.83 & 2.1 & 0.62 & 13.84 & 6.8 & 1.38 & 22.15 & 7.1 & 0.92\\
\midrule
\multicolumn{10}{@{}l}{\emph{Streaming (6--2--1)}}\\
LipVoicer & 13.78 & 10.3 & 2.75 & 25.32 & 20.1 & 4.27 & 36.38 & 24.7 & 4.12\\
DiVISe & 14.81 & 10.8 & 4.59 & 26.26 & 21.1 & 7.01 & 29.72 & 23.6 & 5.69\\
V2SFlow-V & 17.16 & 13.1 & 5.61 & 28.93 & 23.9 & 8.77 & 32.60 & 24.2 & 7.59\\
\oursrow Ours, no LLM & 9.69 & 6.6 & 2.33 & 20.68 & 13.8 & 3.85 & 27.30 & 15.0 & 2.96\\
\oursrow Ours, causal LLM & 7.61 & 4.0 & 1.01 & 19.36 & 11.9 & 2.76 & 26.82 & 13.8 & 2.33\\
\midrule
GT audio & 1.63 & 0.4 & 0.11 & 3.19 & 0.6 & 0.08 & 6.06 & 0.8 & 0.04\\
\midrule
\multicolumn{10}{@{}l}{\emph{Other systems, offline (Sec.~\ref{sec:supp-other-l2s})}}\\
AlignDiT (A) & 8.34 & 5.5 & 1.94 & 16.39 & 11.6 & 3.08 & 24.06 & 12.3 & 2.83\\
NaturalL2S (B) & 13.10 & 9.9 & 3.86 & 24.85 & 20.7 & 6.54 & 29.45 & 21.8 & 5.44\\
Choi et al. (B) & 14.42 & 10.7 & 4.40 & 26.70 & 22.1 & 6.90 & 29.42 & 22.4 & 5.69\\
Kim et al. (C) & 45.41 & 42.5 & 20.60 & 58.89 & 57.1 & 21.52 & 66.53 & 65.5 & 22.03\\
VCA-GAN (C) & 86.81 & 90.2 & 39.02 & 88.02 & 93.2 & 32.73 & 90.99 & 96.1 & 29.16\\
\bottomrule
\end{tabular}}
\end{table}
The three settings stress L2S in different ways (Table~\ref{tab:supp-by-setting}).
\begin{itemize}\setlength{\itemsep}{0pt}
\item \emph{Difficulty rises from presentations to dialogues for every system.} Offline, ours with the LLM reaches 4.83\%, 13.84\%, and 22.15\% WER on S1, S2, and S3, and the baselines 12--16\%, 23--28\%, and 29--34\%.
\item \emph{In dialogues, WER rises but content errors do not.} From S2 to S3, the WER of ours with the LLM rises by 8.3 points offline, while its Fi-loss stays about the same (6.8 and 7.1) and its C is lower (1.38 and 0.92). Every system except Kim et al.\ has a lower C on S3 than on S2. Much of the extra WER in dialogues therefore lies in errors that our measures judge harmless to the content, a distinction WER cannot make (Sec.~\ref{sec:supp-mixed}).
\item \emph{The ranking of the baselines changes with the setting.} LipVoicer has the lowest WER of the three baselines on S1 and S2 but the highest on S3 (34.36\% against 29.42\% for DiVISe offline). A benchmark with one setting would rank them differently.
\item \emph{The LLM helps least in streaming dialogues.} Offline, it lowers WER by about 4 points in every setting and roughly halves C. In streaming with 10\,s of past text, the WER gain shrinks from 2.1 points on S1 to 1.3 on S2 and 0.5 on S3, while C still falls in every setting (by 57\%, 28\%, and 21\%). The streaming gain thus keeps 55\% of the offline gain on presentations, 32\% on monologues, and only 13\% on dialogues. In a dialogue, the target speaks in short turns separated by the partner, whose words the system never sees, so the 10\,s of past target text hold little of the topic, and the words that disambiguate a turn often come later in the conversation. The offline gain on S3, where the LLM sees the whole passage, suggests that correcting dialogues needs this longer context and information from further ahead than the 1-s lookahead of streaming.
\item \emph{Listeners notice the settings too.} The gap to the original audio comes mainly from S2 (Table~\ref{tab:supp-user-contrasts}b), C3LS gains most over the baselines in S3 dialogues (Table~\ref{tab:supp-user-contrasts}a), and our content measures add to WER in explaining naturalness on S1+S2 but not on S3 (Table~\ref{tab:supp-user-explain}).
\end{itemize}

\end{document}